\pdfoutput=1
\documentclass{article}
\pdfinfoomitdate=1 \pdftrailerid{} \pdfsuppressptexinfo=-1
\usepackage{iclr2027_conference,times}
\usepackage{amsmath,amssymb}
\usepackage{booktabs}
\usepackage{multirow}
\usepackage{graphicx}
\usepackage{tikz}
\usetikzlibrary{arrows.meta,positioning,calc,decorations.pathreplacing}
\usepackage{microtype}
\usepackage{enumitem}
\usepackage{algorithm}
\usepackage{algpseudocode}
\usepackage[hidelinks]{hyperref}
\hypersetup{pdftitle={KNIT: Recovering the Passage That Top-k Truncation Cuts},pdfauthor={Zongye Lyu, Yu Liu, Lizhen Qu}}
\usepackage{url}

\newcommand{\ci}[2]{{\footnotesize[$#1$, $#2$]}}
\newcommand{\stk}[2]{\begin{tabular}[t]{@{}c@{}}#1\\[-1pt]#2\end{tabular}}

\title{KNIT: Recovering the Passage\\That Top-$k$ Truncation Cuts}

\author{Zongye Lyu, Yu Liu, Lizhen Qu\\
Department of Data Science and AI, Faculty of Information Technology\\
Monash University, Melbourne, VIC 3800, Australia\\
\texttt{zlyu0027@student.monash.edu}, \texttt{\{yu.liu1,lizhen.qu\}@monash.edu}}

\iclrfinalcopy

\begin{document}
\maketitle
\lhead{}
\suppressfloats[t]

\begin{abstract}
Retrieval-augmented generation (RAG) passes the top $k$ passages of a retrieval pipeline to the LLM that answers. For a multi-hop question, the evidence is complete only when the top $k$ holds every passage of the question's evidence chain. But top-$k$ selection scores each passage on its own, by how well it matches the question. The passage that completes a chain is often linked to the others only through a bridge entity the question never names, so it ranks low and falls outside the top $k$. We introduce KNIT, a training-free layer that selects the top $k$ as a set. KNIT keeps the pipeline's relevance scores and adds links between passages that share an entity, read from a graph built once per corpus. A graph stage selects $2k$ linked passages that together cover the question, and one LLM call keeps $k$ of them. We apply one configuration, fixed on MuSiQue, to five published retrieval pipelines on five corpora. We measure chain completion: the share of questions whose top 5 holds the whole chain. KNIT raises it on all 25 pipeline--corpus pairs, significantly on 23. On the three Wikipedia corpora, the average gain is 10.6 to 13.7 points. KNIT improves even PropRAG, the strongest pipeline on Wikipedia, which already reads such a graph during retrieval. KNIT's gains carry over to question answering on Wikipedia: a 72B reader answers significantly more questions from KNIT's passages on 13 of the 15 Wikipedia pairs. On MuSiQue, our analysis shows that the graph stage's gain comes from the entity links rather than from diversity.
\end{abstract}

\section{Introduction}

\label{sec:intro}
Retrieval-augmented generation answers a question with a language model, the \emph{reader}, given a few passages retrieved from a large corpus. A retrieval pipeline retrieves candidate passages for the question, often reranks them, and passes the top $k$ of its final ranking to the reader. Pipelines differ in how they rank, from a lexical index to a graph over the corpus, but every pipeline we study ends the same way: it keeps the $k$ passages whose own scores are highest. The budget $k$ is small, because every passage costs the reader context and compute, so this \emph{top-$k$ selection}, or truncation, decides which evidence the reader sees. For a multi-hop question, whose answer is spread over several passages, the evidence is complete only when the top $k$ holds the whole chain, and completeness is a property of the set, not of any one passage. It matters for the answer. On the three Wikipedia corpora we study, a 72B reader given a pipeline's own top five answers 26 to 44 points more often when the chain is complete than when it is not, on 14 of the 15 pipeline--corpus pairs (Section~\ref{sec:downstream}).

\begin{figure}[t]
\centering
\includegraphics[width=\textwidth]{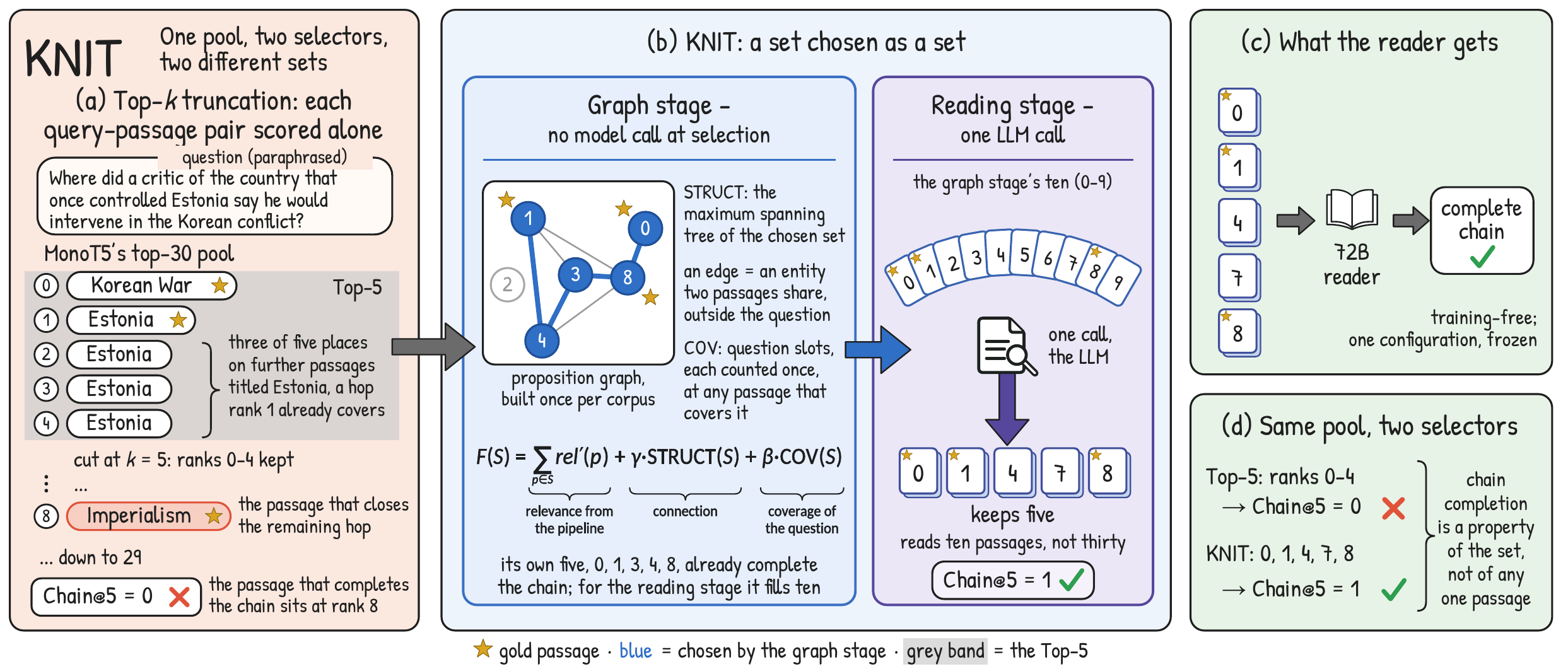}
\caption{\small \textbf{One pool, two selectors, two different sets.} MonoT5's top-30 pool for one MuSiQue question (Appendix~\ref{app:instance}). Chain@5 is 1 when every gold passage is among the five selected, else 0. The pipeline's five cut the passage that closes the chain, at rank 8 (ranks count from 0). The graph stage alone already keeps it and completes the chain, and so does KNIT. In (b), thick links form the spanning tree that the connection term scores.}
\label{fig:overview}
\end{figure}

This top-$k$ selection has a blind spot. The passage that completes a chain is often the one a per-passage score likes least, because it is linked to the others only through a \emph{bridge entity}, the answer of an earlier hop, which the question never names. Figure~\ref{fig:overview} shows an example from MuSiQue, paraphrased: \emph{Where did a critic of the country that once controlled Estonia say he would intervene in the Korean conflict?} Its gold passages are titled \emph{Korean War}, \emph{Estonia} and \emph{Imperialism}. The pipeline is a dense retriever followed by the monoT5 reranker. It keeps the first two, but it spends its other three places on further \emph{Estonia} passages, a hop it has already covered, and it cuts \emph{Imperialism}, the passage that closes the chain, at rank 8. We call such a passage a \emph{dependent hop}: the hop it answers refers to a bridge entity. Pipelines tend to rank dependent hops last. On MuSiQue, they make up $57.3\%$ of all gold passages, but a dependent hop is the lowest-ranked gold passage on 64 to 87\% of questions, depending on the pipeline (Appendix~\ref{app:reading}). However good a per-passage score is, it cannot see what makes such a passage worth keeping, namely its link to the passages already chosen.

Existing remedies do not use that link to select the top $k$ as a set. A pointwise reranker, like this pipeline's monoT5, scores each passage against the question alone, so it cannot see that \emph{Imperialism} completes the chain. Diversity selection, such as maximal marginal relevance~\citep{carbonell-1998-mmr}, penalises passages similar to those already chosen, which targets the redundant \emph{Estonia} passages, but it reads similarity, not links, so nothing in it rewards \emph{Imperialism} for completing the chain. Graph-based methods such as HippoRAG~2~\citep{gutierrez-2025-hipporag2}, PropRAG~\citep{wang-2025-proprag} and GraphER~\citep{grapher-2026} do read entity links, but each turns them into one score per passage and keeps the $k$ passages that score highest. Recent work trains set-level objectives~\citep{lee-2025-setr,setce-2026,optiset-2026} or builds set-aware selectors~\citep{schlatt-2025-set-encoder,smartrag-2024}. To our knowledge, however, no one has measured whether a released selector or reranker, installed at the top $k$ of a strong pipeline it was not trained with, still completes more chains; we measure five off-the-shelf reranking models, Set-Encoder among them, in Section~\ref{sec:reversal}.

We ask a simple question: \emph{given the candidates a pipeline already retrieves and the scores it already assigns, which $k$ passages should it hand its reader?} We find that what a selector reads, that is, what it takes as input, decides whether it keeps such a passage. The pipeline's scores alone often cut the chain; on MuSiQue, adding similarity gains little, and off-the-shelf reranking models, which ignore the pipeline's scores and read no links, lower the strongest pipeline. We therefore introduce KNIT, a training-free layer that keeps the pipeline's scores, adds the links, and selects the top $k$ as a set rather than each passage on its own. KNIT works in two stages (Figure~\ref{fig:overview}b). First, the \emph{graph stage} reads a \emph{proposition graph}, an index built once per corpus that links two passages when statements extracted from them share an entity. From the pipeline's top 30 candidates, it greedily builds a set of relevant passages that are linked to one another and together cover the question. Second, the \emph{reading stage} makes one LLM call: the graph stage selects $2k$ passages instead of $k$, and the LLM keeps the $k$ that together answer the question, because only reading their text tells which passages hold the answer.

We fix one configuration on MuSiQue and evaluate it unchanged on five published pipelines, from BM25 to the graph-indexed PropRAG, and on five corpora: three from Wikipedia, one of news and one of science facts, QASC. We measure chain completion, \emph{Chain@$k$}, the share of questions whose gold passages are all among the $k$ selected, and we compare KNIT with the pipeline's own top $k$, its \emph{Top-$k$}. At $k = 5$, KNIT improves Chain@5 on all 25 pipeline--corpus pairs, significantly on 23, and its mean gain is significant on every corpus; on MuSiQue, the graph stage's gain also holds at $k = 3$ and $k = 10$. KNIT even improves PropRAG, the strongest pipeline on Wikipedia, on all five corpora, significantly on the three Wikipedia corpora and on news, and a 72B reader answers significantly more questions from KNIT's passages on 13 of the 15 Wikipedia pairs. Our contributions are threefold:
\begin{itemize}[leftmargin=1.2em,itemsep=1pt,topsep=2pt,parsep=0pt]
\item \textbf{Set selection at the top $k$.} KNIT, a training-free, two-stage layer, keeps the pipeline's scores, adds entity links from a graph built once per corpus, and selects the top $k$ as a set (Section~\ref{sec:method}).
\item \textbf{One configuration for every pipeline, the strongest included.} With one frozen configuration, KNIT improves every pair we test, 23 of 25 significantly, and on 13 of the 15 Wikipedia pairs the gain reaches the reader. Off-the-shelf reranking models, which see the candidates without the pipeline's scores, instead lower the strongest pipeline on MuSiQue (Section~\ref{sec:results}).
\item \textbf{Why, and where, it works.} We show that the graph stage chooses as a set, which no fixed per-passage score can do, that on MuSiQue its gain comes from the entity links rather than from diversity, and that the links help where shared entities mark the hops of a chain, as on MuSiQue and QASC, but not on news (Sections~\ref{sec:analysis} and~\ref{sec:boundary}).
\end{itemize}

\section{KNIT: selecting the top $k$ as a set}

\label{sec:method}
A chain of evidence is complete only when all its passages are chosen, so KNIT scores whole sets rather than single passages. Because a chain's passages are often joined only through entities the question never names, KNIT links passages through the entities they share and rewards a set that these links tie together. The input is the \emph{candidate pool} $P$: the pipeline's $N$ highest-ranked passages, with their relevance scores. A top-$k$ selector reads both and returns $k$ passages for the reader. KNIT does so in two stages (Figure~\ref{fig:overview}b).

\subsection{The graph stage} \label{sec:selector}
We score a set $S \subseteq P$ by three terms:
\begin{equation}
F(S) \;=\; \textstyle\sum_{p \in S} \mathrm{rel}'(p) \;+\; \gamma\,\mathrm{STRUCT}(S) \;+\;
\beta\,\mathrm{COV}(S).
\label{eq:obj}
\end{equation}

In words, \emph{relevance} is the pipeline's own score for each passage, \emph{connection} rewards a set whose passages are tied together through entities the question does not name, and \emph{coverage} rewards a set whose passages together cover the question's words, each counted once.

\emph{The proposition graph} holds each passage's extracted statements and the entities they name, one graph per corpus. On PropRAG, the graph stage reads PropRAG's own graph~\citep{wang-2025-proprag} on Wikipedia; on the four pipelines without a graph, and on every pipeline on news and on QASC, it reads one that we extract with Qwen2.5-14B-Instruct, one call per passage. At selection time, the graph is read with no model call, and entities are matched through their aliases.

\emph{Relevance.} $\mathrm{rel}'(p)$ is the pipeline's score for $p$, min--max normalised within the pool, plus a small bonus $\lambda$ when the words of $p$'s title all appear in the question.

\emph{Connection.} Two passages are linked when their propositions share an entity. We first remove the question's entities and their aliases, so every link runs through an entity outside the question, a candidate bridge entity. A link's weight is the inverse document frequency (IDF) of the rarest such entity, so links through rare entities weigh more. $\mathrm{STRUCT}(S)$ measures how strongly the chosen passages hang together: it is the weight of the maximum spanning tree of $S$, the heaviest links that join every passage of $S$ without a loop (the thick links of Figure~\ref{fig:overview}b), scaled to at most 1 for a set of five, and $\gamma\,\mathrm{STRUCT}(S)$ is the \emph{connection term}.

\emph{Coverage.} Here the question's words are those that are not stopwords. With $H_{\ell p}$ the IDF of word $\ell$ if passage $p$'s propositions contain it and zero otherwise, $\mathrm{COV}(S) = \sum_{\ell} \max_{p \in S} H_{\ell p}$, so each word counts once, at any passage that covers it. $H$ is normalised so that coverage is on the scale of the relevance sum, and $\beta\,\mathrm{COV}(S)$ is the \emph{coverage term}.

\emph{An example.} On the question of Figure~\ref{fig:overview}, the graph stage at a budget of five trades the \emph{Estonia} passage at rank 2 for the passage at rank 8. It gives up some relevance but gains more in connection and coverage together, so the set that completes the chain scores higher.

\emph{Search.} The graph stage builds its set greedily, adding one passage at a time until it reaches its budget. Each step adds the candidate with the highest sum of three parts: its relevance, $\gamma$ times its strongest link to the passages already chosen, and $\beta$ times the coverage of the set with it added. There are two \emph{search routes}: one starts from the pair of passages that scores highest on the same three parts, the other from the best linked path of two to four passages. It keeps the set with the larger $F$, the only place where the spanning tree in $F$ enters. Within the steps, connection is weighed by the strongest link alone. Appendix~\ref{app:impl} gives each term in full and the search as Algorithm~\ref{alg:knit}.

\textbf{One configuration, frozen:} $\gamma = 2.5$, $\beta = 0.5$, $\lambda = 0.2$, $N = 30$ and $k = 5$, with coverage over all of the question's words. The budget $k$ is an input, not a constant; Section~\ref{sec:transport} varies both $k$ and $N$.

\subsection{The reading stage} \label{sec:reading}
The reading stage is one call of an LLM, Qwen2.5-32B-Instruct. When it follows, the graph stage selects ten passages instead of five, with nothing else changed, and the LLM keeps the five of them that together answer the question. The LLM thus reads ten passages that the graph stage has already brought together, whereas a reranker handed the whole pool reads thirty. For another target $k$, the graph stage would select $2k$, but we tested the two-stage form only at $k = 5$.

\textbf{Cost.} KNIT trains nothing. Per question, it spends one LLM call, which on MuSiQue takes about 1{,}800 prompt tokens and four seconds. The graph stage calls no model and takes tens of milliseconds on one CPU. The proposition graph is built once per corpus, at one 14B call per passage, and on Wikipedia PropRAG has already paid that cost. KNIT also costs less per question than the 30-passage reranker of Table~\ref{tab:selectors}, which reads all thirty candidates in its call and in return completes more chains on three corpora (Section~\ref{sec:reversal}). On MuSiQue that call takes about seven seconds a question, against KNIT's four. Counting the graph, KNIT's total cost falls below the reranker's after 2{,}300 to 7{,}400 questions on our corpora, fewer questions than each corpus holds passages (Appendix~\ref{app:impl}). Appendices~\ref{app:impl}, \ref{app:plugins} and~\ref{app:reading} give the measurements.

\begin{table}[t]
\centering
\caption{\small\textbf{The names this paper uses.} At $k = 5$, every selector but the Top-10 returns five of the same thirty candidates.}
\label{tab:selectors}
\small
\begin{tabular}{@{}p{0.25\linewidth}p{0.70\linewidth}@{}}
\toprule
Name & What it is \\
\midrule
Chain@$k$ & 1 if every gold passage of a question is among the $k$ selected, else 0; reported as a percentage of questions, at $k = 5$ unless stated \\
Dependent hop & a gold passage whose hop refers to a bridge entity, the answer of an earlier hop \\
\midrule
Top-5, Top-10 & the pipeline's own top five and top ten \\
Graph stage alone & the graph stage at a budget of five: the top 30 with their scores and the proposition graph, no model call \\
KNIT & the graph stage selects ten passages, and one LLM call keeps five \\
The call on the Top-10 & the same LLM call, handed the pipeline's own top ten \\
30-passage reranker & the same LLM, handed the whole top 30 in one call \\
Plug-ins & Provence and Set-Encoder, used as rerankers in place of the pipeline's ranking; they see the candidates without the pipeline's scores \\
Rerankers & bge-reranker-v2-m3, Qwen3-Reranker-0.6B and RankZephyr-7B, installed the same way; RankZephyr is handed the pipeline's ranked list \\
\bottomrule
\end{tabular}
\end{table}

\section{Experimental set-up}

\label{sec:setup}
\textbf{Datasets and metric.} We evaluate on five corpora. MuSiQue~\citep{trivedi-2022-musique}, 2WikiMultihopQA~\citep{ho-2020-2wikimultihopqa} and HotpotQA~\citep{yang-2018-hotpotqa} are built on Wikipedia, MultiHop-RAG~\citep{tang-2024-multihoprag} on news (question counts in Table~\ref{tab:matrix}), and QASC~\citep{khot-2020-qasc} on grade-school science, where each question is composed from two one-sentence facts and the passages are QASC's annotated facts. We report Chain@$k$ in points, as a percentage of questions, at $k = 5$, the budget of the chain-level measurement of \citet{lau-2026-catrag}. MuSiQue's gold sets run to four passages, so at $k = 3$ only $83.4\%$ of its questions can be completed at all. Section~\ref{sec:transport} also reports the graph stage at $k = 3$ and $k = 10$.\footnote{Every gain here is paired within our implementation, and absolute values are compared only within it and within one corpus. Our absolute levels are higher than those \citet{lau-2026-catrag} report for the same pipelines; for PropRAG the gap lies in retrieval, not in the metric (Appendix~\ref{app:instrument}).} Gold is matched exactly against each corpus's units: its own passages on Wikipedia, 100-word chunks that we cut on news, and the facts on QASC.

\textbf{Tuning and held-out data.} We split MuSiQue's questions in half by a hash of the question id, within each hop count and independently of any result. The \emph{tuning half} chose the configuration and the reading stage's form; the \emph{held-out half} serves as a test set, except that for PropRAG it also helped choose $(\gamma, \beta, N)$ (Appendix~\ref{app:selection}). The four other corpora took no part in tuning. MuSiQue numbers pool both halves unless marked otherwise.

\textbf{Statistical testing.} Every comparison is paired per question. For one pipeline--corpus pair, we use the exact McNemar test~\citep{mcnemar-1947-correlated} with Tango's score interval for a difference of paired proportions~\citep{tango-1998-equivalence}, and we call a difference \emph{significant} when the test gives $p < 0.05$ and the 95\% interval excludes zero, without family-wise correction. For a quantity pooled over pipelines, we use a question-level cluster bootstrap under five seeds, call it significant when its 95\% interval excludes zero, and report the widest of the five seeds' intervals unless a table states otherwise.

\textbf{Pipelines.} We install KNIT on five published pipelines, weakest first on MuSiQue: BM25~\citep{robertson-2009-bm25}; \emph{Hybrid}, BM25 and the dense encoder NV-Embed-v2~\citep{lee-2025-nvembed} fused by reciprocal rank~\citep{cormack-2009-rrf}; \emph{MonoT5}, monoT5~\citep{nogueira-2020-monot5} reranking the encoder's top fifty; \emph{Dense}, the encoder alone; and PropRAG~\citep{wang-2025-proprag}. Some MuSiQue analyses add five pipelines that we built from a released proposition index and PropRAG, for ten in all (Appendix~\ref{app:inhouse}).

\textbf{Baselines.} Besides the pipeline's own Top-5, we compare KNIT with five off-the-shelf reranking models, each used in place of the pipeline's ranking. Two are plug-ins: Provence~\citep{chirkova-2025-provence}, a context pruner whose reranking head scores each query--passage pair alone, and Set-Encoder~\citep{schlatt-2025-set-encoder}, a set-aware cross-encoder that attends across the candidates, which we evaluate over eleven seeded draws. Three are rerankers~\citep{chen-2024-m3embedding,zhang-2025-qwen3-embedding,pradeep-2023-rankzephyr}: bge-reranker-v2-m3, Qwen3-Reranker-0.6B and the listwise RankZephyr-7B. Table~\ref{tab:selectors} lists every name. We also compare three classical diversity selectors, MMR~\citep{carbonell-1998-mmr}, DPPs~\citep{kulesza-2012-dpp,chen-2018-greedy-map} and facility location~\citep{lin-2011-submodular}, each with its constant chosen per pipeline on the tuning half (Appendix~\ref{app:comparators}).

\textbf{Readers.} Our main reader is Qwen2.5-72B-Instruct under greedy decoding; on MuSiQue, the 7B model of the same family and two readers from other families serve as checks (Appendix~\ref{app:downstream}). We score them by SQuAD exact match on Wikipedia and by each benchmark's own accuracy rule elsewhere.

\section{Results}

\label{sec:results}
We first report KNIT on every pipeline and corpus (Section~\ref{sec:transport}), on the strongest pipeline (Section~\ref{sec:strongest}) and at the reader (Section~\ref{sec:downstream}). We then compare it with selectors that read something else (Section~\ref{sec:reversal}).

\subsection{Main results}
\label{sec:transport}
\begin{table}[t]
\centering
\caption{\small\textbf{One frozen configuration improves every pipeline--corpus pair.} Each entry gives Chain@5 for the pipeline's own top five (Top-5), then for KNIT on the same pool and budget, then the paired gain. Bold marks a significant gain (23 of 25). The last row gives a 72B reader's score given the five passages, averaged over the five pipelines, under the Top-5 and then under KNIT, with the gain: exact match (EM) on the Wikipedia corpora, and on news and QASC the benchmark's own accuracy (Acc.). MuSiQue's column uses all 1{,}000 questions, including the half that chose the configuration.}
\label{tab:matrix}
\scriptsize
\renewcommand{\ci}[2]{{[$#1$, $#2$]}}
\setlength{\tabcolsep}{3pt}
\resizebox{\ifdim\width>\linewidth\linewidth\else\width\fi}{!}{\begin{tabular}{l l l l l l}
\toprule
Pipeline & \stk{MuSiQue}{$n = 1{,}000$} & \stk{2WikiMultihopQA}{$n = 1{,}000$} & \stk{HotpotQA}{$n = 1{,}000$} & \stk{MultiHop-RAG, news}{$n = 2{,}255$} & \stk{QASC, science}{$n = 926$} \\
\midrule
BM25 & $10.3{\to}19.9 \;\mathbf{+9.6}$ & $32.8{\to}44.1 \;\mathbf{+11.3}$ & $49.6{\to}79.0 \;\mathbf{+29.4}$ & $11.8{\to}17.1 \;\mathbf{+5.2}$ & $13.7{\to}21.0 \;\mathbf{+7.2}$ \\
Hybrid & $20.7{\to}36.1 \;\mathbf{+15.4}$ & $41.4{\to}56.4 \;\mathbf{+15.0}$ & $73.9{\to}88.9 \;\mathbf{+15.0}$ & $13.6{\to}19.6 \;\mathbf{+6.1}$ & $23.7{\to}28.6 \;\mathbf{+5.0}$ \\
MonoT5 & $24.9{\to}40.0 \;\mathbf{+15.1}$ & $44.2{\to}57.0 \;\mathbf{+12.8}$ & $74.5{\to}91.6 \;\mathbf{+17.1}$ & $11.5{\to}15.9 \;\mathbf{+4.3}$ & $27.1{\to}32.8 \;\mathbf{+5.7}$ \\
Dense & $38.2{\to}46.9 \;\mathbf{+8.7}$ & $51.1{\to}62.4 \;\mathbf{+11.3}$ & $89.4{\to}94.6 \;\mathbf{+5.2}$ & $10.1{\to}16.5 \;\mathbf{+6.5}$ & $31.7{\to}32.9 \;{+1.2}$ \\
PropRAG & $53.9{\to}58.1 \;\mathbf{+4.2}$ & $83.1{\to}92.1 \;\mathbf{+9.0}$ & $94.9{\to}96.6 \;\mathbf{+1.7}$ & $11.6{\to}17.5 \;\mathbf{+5.9}$ & $28.0{\to}29.5 \;{+1.5}$ \\
\midrule
KNIT, mean gain & \stk{$+10.60$}{\ci{+9.30}{+11.90}} & \stk{$+11.88$}{\ci{+10.74}{+13.06}} & \stk{$+13.68$}{\ci{+12.46}{+14.92}} & \stk{$+5.60$}{\ci{+4.91}{+6.29}} & \stk{$+4.13$}{\ci{+2.76}{+5.49}} \\
\quad graph stage alone & \stk{$+6.92$}{\ci{+5.86}{+8.00}} & \stk{$+5.96$}{\ci{+5.10}{+6.86}} & \stk{$+7.14$}{\ci{+6.10}{+8.20}} & \stk{$+0.76$}{\ci{+0.28}{+1.25}} & \stk{$+2.70$}{\ci{+1.68}{+3.76}} \\
\quad reading stage adds & \stk{$+3.68$}{\ci{+2.66}{+4.70}} & \stk{$+5.92$}{\ci{+5.10}{+6.78}} & \stk{$+6.54$}{\ci{+5.60}{+7.50}} & \stk{$+4.83$}{\ci{+4.23}{+5.45}} & \stk{$+1.43$}{\ci{+0.22}{+2.61}} \\
\cmidrule(lr){1-6}
\quad 72B reader, mean & \stk{EM $28.3{\to}33.6 \;{+5.30}$}{\ci{+4.20}{+6.42}} & \stk{EM $45.3{\to}49.7 \;{+4.34}$}{\ci{+3.20}{+5.52}} & \stk{EM $56.4{\to}60.8 \;{+4.42}$}{\ci{+3.40}{+5.46}} & \stk{Acc.\ $77.3{\to}78.1 \;{+0.84}$}{\ci{+0.30}{+1.39}} & \stk{Acc.\ $90.1{\to}89.8 \;{-0.30}$}{\ci{-1.04}{+0.41}} \\
\midrule
\multicolumn{6}{@{}p{0.975\linewidth}@{}}{On MuSiQue's held-out half (500 questions), KNIT is significantly above the Top-5 on all five pipelines: mean $+9.60$, PropRAG $+5.0$ \ci{+1.42}{+8.69}. For PropRAG that half also helped choose $(\gamma, \beta, N)$, so it is only partly held out. The graph stage alone is significantly above the Top-5 on four of the five pipelines, mean $+6.72$, PropRAG $+3.0$ \ci{+0.15}{+5.99} with $p = 0.053$. Gains are computed before rounding.} \\
\bottomrule
\end{tabular}}
\end{table}

Table~\ref{tab:matrix} shows that KNIT improves Chain@5 on all 25 pipeline--corpus pairs, and the improvement is significant on 23 of them. The two exceptions are Dense and PropRAG on QASC, the two strongest pipelines there. On the three Wikipedia corpora, KNIT improves the five pipelines by 10.6 to 13.7 points on average, and the graph stage alone accounts for about 6 to 7 of these points.

\textbf{The gains in chain completion hold beyond the tuning data.} The four other corpora took no part in tuning, yet on the two other Wikipedia corpora KNIT gains at least as much as on MuSiQue. On MuSiQue's held-out half, which for PropRAG is only partly held out, it still improves all five pipelines significantly (Table~\ref{tab:matrix}'s note). On the 1{,}417 MuSiQue development questions not used elsewhere in this paper, with a corpus built from their own paragraphs as for the main experiments, KNIT again improves all five pipelines significantly, by $+10.28$ points on average (Appendix~\ref{app:transport-fresh}). PropRAG ships no extraction for this corpus, so here, as on news and QASC, it reads the graph we extract, and it gains $+7.6$. MuSiQue composes its questions from single-hop ones, so most of the 1{,}417 share a single-hop sub-question with our 1{,}000. On the 303 that share none, KNIT still improves four of the five pipelines significantly, but not PropRAG. The graph stage's gain on MuSiQue is also robust to the choices we made. Its mean gain is at least $+5.42$ points at each of the 108 configurations we ranked when choosing the frozen one, although PropRAG alone falls to or below its Top-5 at 20 of them (Appendix~\ref{app:selection}). It stays significant on every pairing of pipeline and graph we tried, and a pool of fifty moves its chain completion by less than two points on every pipeline (Appendices~\ref{app:impl} and~\ref{app:theorem}). Outside MuSiQue, as $\gamma$ varies from 2.0 to 3.5, its gain stays flat on 2WikiMultihopQA and QASC (Appendix~\ref{app:selection}). On HotpotQA it loses 1.4 of its seven points at $\gamma = 3.5$, and on news, where links rarely mark hops, it is no longer significant above the frozen value.

\textbf{The graph stage's gains hold at other budgets.} Pooled over ten MuSiQue pipelines, the graph stage's gain over each pipeline's own top $k$ is $+5.72$, $+6.10$ and $+4.48$ points at $k = 3$, $5$ and $10$, each significant, and it vanishes only at $k = 30$, the whole pool (Appendix~\ref{app:budget}).

Counts of significant pipelines need one qualification: Hybrid, MonoT5 and Dense share a first stage, the encoder's ranking, so their gains are correlated and are not independent evidence. A joint sign test of whether the graph stage gains on every one of the five published pipelines does not reach significance ($p = 0.055$), but a sign-flip test of the mean gain that keeps this correlation (Appendix~\ref{app:instrument}) still finds the five-pipeline mean significant on MuSiQue, for KNIT and for the graph stage alone.

\subsection{KNIT improves even the strongest pipeline}
\label{sec:strongest}
PropRAG is the strongest pipeline on all three Wikipedia corpora: it completes the most chains, and it already reads a proposition graph during retrieval. KNIT still improves it on all five corpora, significantly on the three Wikipedia corpora and on news (Table~\ref{tab:matrix}). For PropRAG, the out-of-sample evidence is on 2WikiMultihopQA and HotpotQA, which took no part in tuning: $+9.0$ and $+1.7$. On MuSiQue, PropRAG's held-out half also helped choose the configuration, so that cell is not independently established (Appendix~\ref{app:transport}). On the three Wikipedia corpora, neither plug-in nor the 30-passage reranker completes more chains on PropRAG than KNIT.

\subsection{The gains carry over to question answering on Wikipedia}
\label{sec:downstream}
At the 72B reader, KNIT improves exact match significantly on 13 of the 15 Wikipedia pairs, including all five MuSiQue pipelines. The two exceptions are PropRAG on 2WikiMultihopQA and HotpotQA, where its chain gain does not reach the reader. The exact-match gain is smaller than the chain gain because the reader had already answered some of the questions whose chain KNIT completes, and still misses others. A complete chain nonetheless goes with a correct answer on Wikipedia: under the Top-5, the reader answers 26 to 44 points more often when the chain is complete than when it is not, on 14 of the 15 pairs. On MuSiQue, the gain is also significant on all five pipelines with a 7B reader and with readers from two other model families.

\textbf{On MuSiQue, the gain reaches the reader on PropRAG too.} Although PropRAG is where the graph stage gains least (Figure~\ref{fig:mechanism}c), at the 72B reader KNIT raises its exact match significantly, by $+3.90$ points over its Top-5 with both halves pooled. On the held-out half alone, which for PropRAG also helped choose $(\gamma, \beta, N)$, the gain is $+3.40$ [$+0.45$, $+6.49$], still significant. On that half, the gain stays significant on three of the five pipelines.

\textbf{Five passages from KNIT beat PropRAG's top ten.} On MuSiQue, the reader answers significantly more questions from KNIT's five passages than from PropRAG's own top ten, by 3.6 exact-match points, while that top ten does not significantly beat PropRAG's Top-5.

\textbf{On news and QASC, the reader gains little because it already answers most questions without a complete chain.} On news, a complete chain does not predict a correct answer: the reader answers questions with an incomplete chain at least as often as those with a complete one. On QASC, the reader answers 87.80\% of the questions with no facts at all, and every retrieved set sits only 1.4 to 2.8 points above that floor (Appendices~\ref{app:transport}, \ref{app:downstream} and~\ref{app:nonwiki}).

\subsection{Comparison with other selectors}
\label{sec:reversal}
\begin{table}[t]
\centering
\caption{\small\textbf{On MuSiQue, every selector here that replaces the pipeline's ranking lowers the strongest pipeline, PropRAG; KNIT raises it.} Chain@5 ($n = 1{,}000$) of each selector on the same top 30 of each pipeline, pipelines ordered by their own Top-5. The five reranking models replace the pipeline's ranking and see the pool without its scores (RankZephyr is handed it in rank order). Set-Encoder is the median of eleven seeded draws. Bold: the best selector on each pipeline.}
\scriptsize
\setlength{\tabcolsep}{5pt}
\begin{tabular}{l rrrrr}
\toprule
Selector & BM25 & Hybrid & MonoT5 & Dense & PropRAG \\
\midrule
Pipeline's own Top-5 & 10.3 & 20.7 & 24.9 & 38.2 & 53.9 \\
\addlinespace[1pt]
\multicolumn{6}{@{}l}{\emph{Off-the-shelf reranking models, in place of the ranking}} \\
Provence & 20.0 & 26.9 & 26.0 & 27.3 & 28.7 \\
Set-Encoder & 19.2 & 23.3 & 24.3 & 24.3 & 24.7 \\
bge-reranker-v2-m3 & 21.2 & 33.5 & 31.3 & 33.0 & 34.4 \\
Qwen3-Reranker-0.6B & 20.8 & 30.2 & 29.8 & 30.3 & 31.7 \\
RankZephyr-7B & 16.7 & 26.3 & 25.4 & 32.5 & 38.8 \\
\midrule
\multicolumn{6}{@{}l}{\emph{KNIT's LLM over the whole pool}} \\
30-passage reranker & \textbf{21.8} & \textbf{40.4} & \textbf{40.5} & 43.2 & 49.0 \\
\midrule
\multicolumn{6}{@{}l}{\emph{Ours: the pipeline's scores and the entity links}} \\
Graph stage alone & 16.3 & 29.1 & 34.2 & 45.7 & 57.3 \\
KNIT & 19.9 & 36.1 & 40.0 & \textbf{46.9} & \textbf{58.1} \\
\bottomrule
\end{tabular}

\label{tab:compare}
\end{table}

\textbf{Off-the-shelf reranking models lower the strongest pipeline.} We use the five off-the-shelf models of Section~\ref{sec:setup} to rerank each pipeline's top 30 candidates in place of its own ranking, so that they see the candidates without the pipeline's scores, and Table~\ref{tab:compare} compares them with KNIT on MuSiQue. Four of the five complete about the same share of chains whatever pipeline feeds them, so they improve the weakest pipeline but lower the strongest. The fifth, RankZephyr, is handed the pipeline's ranked list and varies more. All five fall below PropRAG's Top-5, the two plug-ins significantly and by more than 25 points, whereas KNIT improves PropRAG. Without a test, even the graph stage alone, which calls no model, completes more chains on Dense and PropRAG than any of these models. We also ran the two plug-ins with the pipeline's score added to their own: they then lose less than half as much on Dense and PropRAG, but they still lower PropRAG significantly. At the reader, the two plug-ins lower PropRAG's exact match by 7.90 and 10.70 points, while KNIT raises it by 3.90 (Appendix~\ref{app:downstream}).

Of the five models, only the two plug-ins ran beyond MuSiQue, on all four other corpora. They also lower PropRAG on the other two Wikipedia corpora and every pipeline on news. On QASC, however, every pipeline's own Top-5 completes fewer chains than either plug-in, and there the plug-ins help: both improve three or four pipelines significantly and lower none. Without a test, both plug-ins also complete more chains than KNIT on QASC's BM25, Hybrid and PropRAG, and Set-Encoder's median draw does so on all five QASC pipelines (Appendix~\ref{app:plugins}).

\textbf{The 30-passage reranker leads on three corpora, and its lead closes when the graph stage hands KNIT's call more passages.} We also ask KNIT's LLM to pick five of the thirty candidates in one call, a zero-shot listwise reranker~\citep{sun-2023-rankgpt} that we call the \emph{30-passage reranker}. It uses $2.3$ to $3.0$ times KNIT's prompt tokens. Averaged over the five pipelines, it ties KNIT on QASC and on MuSiQue's held-out half and is significantly ahead by 1.38 to 2.86 points on the other three corpora (Appendix~\ref{app:listwise}). On MuSiQue it leads on the three weaker pipelines, but it too falls below PropRAG's Top-5, while KNIT leads on Dense and PropRAG (Table~\ref{tab:compare}). On each corpus's strongest pipeline the reranker never beats KNIT significantly, and KNIT is significantly ahead on two of them, MuSiQue's PropRAG and QASC's Dense. The reranker's lead on 2WikiMultihopQA, HotpotQA and news comes from reading deeper. When the graph stage hands KNIT's call 15 passages instead of ten, the reranker's five-pipeline mean stays significantly ahead only on 2WikiMultihopQA; with 20 passages, it is significantly ahead on none of the three (Appendix~\ref{app:listwise}). Both lengths use about half to three quarters of the reranker's prompt tokens. They are not free, however: on MuSiQue, PropRAG completes fewer chains with them than with KNIT's ten, 3.4 points fewer at 15 passages and 5.0 at 20.

\section{Analysis: why KNIT gains}

\label{sec:analysis}
\begin{figure}[t]
\centering
\includegraphics[width=\textwidth]{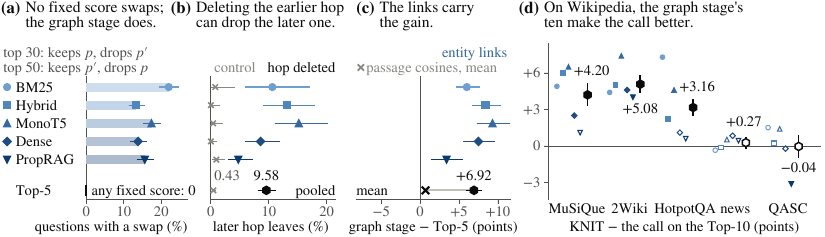}
\caption{\small \textbf{On MuSiQue, the graph stage chooses as a set, and its gain comes from the links.} (a) $n = 1{,}000$: questions whose top-30 and top-50 selections swap two passages (Appendix~\ref{app:theorem}). (b) Questions where the graph stage selects both hops of a chain: how often the later hop leaves when the earlier one, or a rank-matched non-gold passage (control), is deleted (Appendix~\ref{app:signal}). (c) $n = 1{,}000$: the graph stage's gain over the Top-5 on the entity links, per pipeline, and its five-pipeline mean on passage cosines (Appendices~\ref{app:selection} and~\ref{app:signal}). (d) Every question of each corpus: KNIT minus the same call handed the Top-10 (Appendix~\ref{app:reading}). Hexagons pool the pipelines; a filled mark is significant.}
\label{fig:mechanism}
\end{figure}

What does KNIT bring back, and which part does the work? Figure~\ref{fig:mechanism} summarizes our answer: the graph stage chooses as a set, and its gain comes from the links. We run every analysis in this section on MuSiQue unless we name another corpus.

\textbf{The graph stage brings back the hops a per-passage score buries.} Of the gold passages it lifts from outside the top $k$, $68.4\%$ are dependent hops, against $48.9\%$ of the pool's gold (Appendix~\ref{app:reading}).

\textbf{No fixed per-passage score reproduces the graph stage's choices.}\label{sec:levels}\label{sec:deletion} A fixed per-passage score gives each passage one number, so of two passages it always prefers the same one, whatever else is in the pool. The graph stage does not: handed a pipeline's top thirty and then its top fifty, which still contain two passages $p$ and $p'$, it can keep $p$ and leave out $p'$ in the first pool and do the reverse in the second, which no fixed per-passage score could do. On $13.3$ to $22.0\%$ of questions, depending on the pipeline, the graph stage makes such a swap (Figure~\ref{fig:mechanism}a), and on each of them no fixed per-passage score, however good, can reproduce its choices. This share is a lower bound, since comparing more pools could only find more swaps.\footnote{With two nested pools, as here, the test is exact: some fixed per-passage score reproduces a selector's choices on both pools if and only if the selector makes no such swap (Theorem~1 and Corollary~1, Appendix~\ref{app:theorem}). Theorem~1 is the characterisation of choice rules by \citet{chambers-yenmez-2018-responsive}; its fixed-cardinality statement appears first in \citet{eliaz-richter-rubinstein-2011-finalists}. Corollaries~1 and~2, on what two nested pools and one pool can reveal, are not in those sources.} The graph stage can swap because its choice depends on the whole pool: its connection and coverage terms score passages together, its terms are normalised within the pool, and one of its two search routes stops after a fixed number of node sets (Appendix~\ref{app:impl}).

\textbf{Deleting the earlier hop can drop the later one.} Under a fixed per-passage score, deleting one passage from the pool removes no other from the selection. We delete the earlier hop of a chain that the graph stage has selected and find that the later hop drops out too on $9.58\%$ of such questions, against $0.43\%$ when a rank-matched non-gold passage is deleted instead; the difference excludes zero on all five pipelines (Figure~\ref{fig:mechanism}b). The drop-out grows with the weight of the entity link between the two hops, and setting the connection weight $\gamma$ to zero removes nearly all of it (Appendix~\ref{app:signal}).

\textbf{The links carry the gain.}\label{sec:mechanism} To test what carries the gain, we replace the entity links by \emph{passage cosines}, the cosine similarity of the passages' embeddings, and keep everything else fixed. The graph stage then loses nearly all of its mean gain over the five pipelines, $6.22$ of $6.92$ points, significantly on each pipeline (Figure~\ref{fig:mechanism}c). Rewarding diversity instead gains little. Pooled over the held-out halves of ten MuSiQue pipelines, MMR, DPPs and facility location gain at most $1.32$ points, even at their own per-pipeline best; with each of three passage similarities, all three stay significantly below the graph stage (Appendix~\ref{app:comparators}). Cohesion, our variant of MMR that rewards similarity to the passages already chosen instead of penalising it, reads the same entity links as the graph stage but has no coverage term. Tuned per pipeline, it comes closest: with five tuning settings each, it is not significantly behind the graph stage (Appendix~\ref{app:comparators}). We also hand cohesion's ten passages to KNIT's LLM call, on all five corpora. With one constant for every pipeline, as KNIT has, the result trails KNIT significantly on three corpora; with a constant tuned for each pipeline, on two.

\textbf{Each term is needed; two of the rules are not.} Run on all 25 pairs at the frozen configuration, removing coverage significantly lowers the graph stage's five-pipeline gain on every corpus. Removing connection significantly lowers it on every corpus but news, where links do not mark hops and removing connection raises the gain (Section~\ref{sec:boundary}). Besides its three terms, the graph stage uses several rules, including alias expansion, the second search route and the near-duplicate rule, which keeps near-identical passages out of the set (Appendix~\ref{app:impl}). Removing alias expansion significantly lowers the gain on three corpora, by up to 3.5 points. Removing the second route or the near-duplicate rule never lowers it significantly: removing the route significantly raises it on 2WikiMultihopQA and HotpotQA, as does removing the near-duplicate rule on QASC. Only PropRAG loses from removing the route, on MuSiQue and news.

\textbf{The reading stage adds what the graph cannot score.} The one LLM call judges which passages hold the answer, and handed the graph stage's ten, it adds significantly to the graph stage's gain on every corpus (Table~\ref{tab:matrix}). On Wikipedia, however, the call needs those ten. Handed the pipeline's Top-10 instead, the same call completes significantly fewer chains on each Wikipedia corpus, by $3.2$ to $5.1$ points on average (Figure~\ref{fig:mechanism}d), and on MuSiQue it then only ties the graph stage alone. On MuSiQue, then, what the call adds over the graph stage alone depends on being handed the graph stage's ten. Outside Wikipedia, the ten lose that advantage: on news and QASC, KNIT ties the call on the Top-10, and on QASC's PropRAG that call does significantly better (Appendices~\ref{app:reading} and~\ref{app:qasc}). Still, the two stages overlap, recovering some of the same chains: in a two-by-two ablation, each adds less when the other is present, on every corpus but news (Appendix~\ref{app:reading}; exploratory).

\section{Where the links help, and where they do not}

\label{sec:boundary}
On MuSiQue, QASC and news, we find that rewarding connection helps only where an entity shared by two passages tends to join two hops of a chain. To see this, we take the two pool passages that a question's strongest entity link joins: they are a gold pair about fourteen times as often as a random pair of the pool on MuSiQue and 26 times as often on QASC, but only a third as often on news. The consequence shows on news, where the graph stage gains under one point on average, compared with about six to seven on the Wikipedia corpora. There, coverage used alone improves chain completion on all five pipelines, whereas connection used alone lowers it on all five. Linked pairs on news often sit inside one article, but connection alone stays down even with every same-article link deleted. On QASC, in contrast, each reward gains on its own, and connection carries the graph stage's gain. All of these gains and losses are significant. On these three corpora, then, connection needed shared entities that mark hops and coverage did not. We tested news at one chunking only (Appendix~\ref{app:nonwiki}).

\section{Related work}

\label{sec:related}
\emph{Set selection at the top $k$.} MMR~\citep{carbonell-1998-mmr}, DPPs~\citep{kulesza-2012-dpp} and submodular coverage~\citep{lin-2011-submodular,nemhauser-1978-approximations} pick a set under a budget, and SMART-RAG~\citep{smartrag-2024} puts a DPP at the top $k$. All of them read similarity among the candidates, whereas KNIT rewards connection through links extracted from the corpus (Section~\ref{sec:analysis}). AdaGReS~\citep{adagres-2025} and GeoRAG~\citep{georag-2026} select greedily for coverage.

\emph{Set-aware reranking and pruning.} Set-Encoder~\citep{schlatt-2025-set-encoder},
Provence~\citep{chirkova-2025-provence}, ListT5~\citep{yoon-2024-listt5}
and RankZephyr~\citep{pradeep-2023-rankzephyr} rerank or prune the candidates. SetR~\citep{lee-2025-setr}, SetCE~\citep{setce-2026}, OptiSet~\citep{optiset-2026}, DPS~\citep{dps-2025} and joint passage retrieval~\citep{min-2021-joint} train set-level objectives. DualView~\citep{dualview-2026} reports rerankers lifting a weak dense first stage. We find that, used without the pipeline's scores, such models also lower the strongest pipeline on MuSiQue (Section~\ref{sec:reversal}).

\emph{Graph and iterative multi-hop retrieval.} IRCoT~\citep{trivedi-2023-ircot} and multi-hop dense retrieval~\citep{xiong-2021-mdr} iterate the query. HippoRAG~2~\citep{gutierrez-2025-hipporag2},
PropRAG~\citep{wang-2025-proprag} and EviReform~\citep{xu-2026-evireform} read entity or proposition structure during retrieval, and GraphER~\citep{grapher-2026} reranks over entity links, but their top-$k$ selection still ranks passages one by one; KNIT instead selects the top $k$ as a set, and it improves even PropRAG (Section~\ref{sec:strongest}).

\emph{Chain-level measurement.} Our metric is the full-hit or all-gold at $k$ of CatRAG~\citep{lau-2026-catrag},
GraphER~\citep{grapher-2026} and ``Recall Is Not Enough''~\citep{recall-not-enough-2026}. Reranker benchmarks and studies evaluate at passage level~\citep{thakur-2021-beir,jacob-2024-drowning,beyond-reranker-2026}, so there a reranker's effect on a whole chain goes unmeasured; DualView is an exception.

\section{Limitations}

\label{sec:limits}
First, KNIT returns pool members only, so a chain with a gold passage outside the pool is out of reach; over ten pipelines on MuSiQue, this holds for over a third of pipeline--question pairs.

\label{sec:losses}Second, KNIT also breaks some chains. Applied to every question, the graph stage sometimes breaks a chain that the pipeline's own five had completed, most often when the lowest-ranked gold passage sits last among them, although over ten pipelines on MuSiQue it completes far more chains than it breaks. The LLM call also breaks some chains that the graph stage alone had completed; it completes more than it breaks, but on Dense and PropRAG the two nearly cancel (Appendices~\ref{app:budget} and~\ref{app:reading}).

Third, KNIT needs a proposition graph per corpus, built at one LLM call per passage, and one LLM call per question (Section~\ref{sec:reading}). Fourth, KNIT's LLM, the graph extractor and the main reader all come from one model family, so the reader gain could partly reflect that family, although two readers from other families reproduce it on MuSiQue (Section~\ref{sec:downstream}). Fifth, the reader results use one fixed passage order. Only the main reader contrast, KNIT over the Top-5 at the 72B reader on MuSiQue, was rerun in three seeded random orders, and it stays significant on all five pipelines (Appendix~\ref{app:downstream}).

\section{Conclusion}

\label{sec:conclusion}
We introduced KNIT, a training-free layer that replaces a pipeline's top-$k$ selection with a set chosen from the pipeline's relevance and the corpus's entity links. With one frozen configuration, KNIT improves chain completion on all 25 pipeline--corpus pairs we test, significantly on 23, and it improves even PropRAG, the strongest pipeline on Wikipedia, on all five corpora, significantly on the three Wikipedia corpora and on news. On Wikipedia the gain reaches the reader on 13 of the 15 pairs, and on MuSiQue five passages from KNIT answer more questions than PropRAG's own ten. Keeping the pipeline's relevance matters on Wikipedia and news, where the plug-ins, which discard it, lower PropRAG; on QASC, where they complete more chains than every pipeline's own Top-5, they help. The 30-passage reranker is significantly ahead on average on three corpora, at 2.3 to 3.0 times the prompt tokens, but never significantly beats KNIT on a corpus's strongest pipeline. On MuSiQue, no fixed per-passage score can reproduce the graph stage's choices on 13.3 to 22.0\% of questions, and the graph stage's gain comes from the links rather than from diversity. The links help where shared entities mark hops, as on MuSiQue and QASC; on news, where they do not, links used alone hurt. What a selector reads decides the evidence it returns.

\newpage

\section*{Reproducibility statement}
Section~\ref{sec:method} and Appendices~\ref{app:impl} and~\ref{app:reading} define KNIT in full, and Section~\ref{sec:setup} describes the pipelines, corpora, readers and tests. The graph stage has no learned parameters, and its frozen configuration is in Table~\ref{tab:a-constants}. A re-implementation written from Section~\ref{sec:selector} with the definitions of Appendix~\ref{app:impl} reproduces every one of the 1{,}000 selections on each of the five published pipelines, and Appendix~\ref{app:impl} gives the intermediate quantities a re-implementation can check itself against. The tuning and held-out halves follow from $\mathrm{sha256}(\texttt{"split1|"} + \textit{qid})$ and need no stored file. Single pipeline--corpus pairs are tested with the exact McNemar test and pooled quantities with the question-level cluster bootstrap (Appendix~\ref{app:instrument}). The main analysis file names each comparison, its metric and its thresholds, and how each outcome is to be interpreted. The measurements added after it was fixed (the science corpus, the released plug-ins and the listwise reranker on the held-out corpora, and the reader's floor and ceiling on QASC) each come with their own rule for interpreting the outcome, written before the outcome was known; analyses designed after seeing their inputs are labelled exploratory where they occur. The departures from these files, cells named but not run included, are recorded where they occur (Appendices~\ref{app:plugins}, \ref{app:reading}, \ref{app:downstream} and~\ref{app:nonwiki}). Timings and GPU-hours are measurements of our runs.

\section*{AI use statement}
In this work, we used generative AI tools to help implement the method and the code that cleans and reformats the data and runs the experiments, to help propose and refine hypotheses, to give feedback on the methodology and experiments, to help interpret results, and to help write the text of the proofs in Appendix~\ref{app:theorem}. The claims and arguments of those proofs are the authors', except for Theorem~1 and its proof, which are those of \citet{chambers-yenmez-2018-responsive}. We have not used generative AI tools to generate synthetic data sets, to develop theoretical models or conceptual frameworks, to formulate mathematical claims or provide the ingredients of their proofs, or to design the research methodology, and qualitative or thematic data analysis is not applicable to this work. We also used generative AI tools to edit prose, create figures, search the literature and run the experiment pipeline. We have reviewed all AI-assisted work: the study's design and structure, the decisions recorded in its analysis files, the review and revision of all content and the verification of every result remain with the authors, and every reported number was re-derived from the raw result files. We take responsibility for the final content of this work, including text, claims or artifacts produced with the aid of generative AI. The method itself also calls open-weight language models, which extract the proposition graphs and run the reading stage, as Sections~\ref{sec:method} and~\ref{sec:setup} describe.

\bibliographystyle{iclr2027_conference}
\bibliography{refs}

\begin{thebibliography}{51}
\providecommand{\natexlab}[1]{#1}
\providecommand{\url}[1]{\texttt{#1}}
\expandafter\ifx\csname urlstyle\endcsname\relax
  \providecommand{\doi}[1]{doi: #1}\else
  \providecommand{\doi}{doi: \begingroup \urlstyle{rm}\Url}\fi

\bibitem[Abdin et~al.(2024)Abdin, Aneja, Behl, Bubeck, Eldan, Gunasekar, et~al.]{abdin-2024-phi4}
Marah Abdin, Jyoti Aneja, Harkirat Behl, S{\'e}bastien Bubeck, Ronen Eldan, Suriya Gunasekar, et~al.
\newblock Phi-4 technical report, 2024.

\bibitem[Armstrong et~al.(2009)Armstrong, Moffat, Webber, and Zobel]{armstrong-2009-improvements}
Timothy~G. Armstrong, Alistair Moffat, William Webber, and Justin Zobel.
\newblock Improvements that don't add up: ad-hoc retrieval results since 1998.
\newblock In \emph{Proceedings of the 18th ACM Conference on Information and Knowledge Management}, pp.\  601--610, Hong Kong, China, 2009. Association for Computing Machinery.
\newblock \doi{10.1145/1645953.1646031}.

\bibitem[Bala(2026)]{recall-not-enough-2026}
Ananto~Nayan Bala.
\newblock Recall is not enough: A reader-context diagnostic for budget-constrained retrieval-augmented generation.
\newblock arXiv:2607.00725v2, 2026.
\newblock URL \url{https://arxiv.org/abs/2607.00725v2}.

\bibitem[Carbonell \& Goldstein(1998)Carbonell and Goldstein]{carbonell-1998-mmr}
Jaime Carbonell and Jade Goldstein.
\newblock The use of {MMR}, diversity-based reranking for reordering documents and producing summaries.
\newblock In \emph{Proceedings of the 21st Annual International ACM SIGIR Conference on Research and Development in Information Retrieval}, pp.\  335--336, Melbourne, Australia, 1998. Association for Computing Machinery.
\newblock \doi{10.1145/290941.291025}.

\bibitem[Chambers \& Yenmez(2018)Chambers and Yenmez]{chambers-yenmez-2018-responsive}
Christopher~P. Chambers and M.~Bumin Yenmez.
\newblock A simple characterization of responsive choice.
\newblock \emph{Games and Economic Behavior}, 111:\penalty0 217--221, 2018.
\newblock \doi{10.1016/j.geb.2018.07.001}.

\bibitem[Chen et~al.(2024)Chen, Xiao, Zhang, Luo, Lian, and Liu]{chen-2024-m3embedding}
Jianlv Chen, Shitao Xiao, Peitian Zhang, Kun Luo, Defu Lian, and Zheng Liu.
\newblock {M3}-embedding: Multi-linguality, multi-functionality, multi-granularity text embeddings through self-knowledge distillation.
\newblock arXiv:2402.03216, 2024.
\newblock URL \url{https://arxiv.org/abs/2402.03216}.

\bibitem[Chen et~al.(2018)Chen, Zhang, and Zhou]{chen-2018-greedy-map}
Laming Chen, Guoxin Zhang, and Eric Zhou.
\newblock Fast greedy {MAP} inference for determinantal point process to improve recommendation diversity.
\newblock In \emph{Advances in Neural Information Processing Systems 31 (NeurIPS 2018)}. Curran Associates, Inc., 2018.

\bibitem[Chirkova et~al.(2025)Chirkova, Formal, Nikoulina, and Clinchant]{chirkova-2025-provence}
Nadezhda Chirkova, Thibault Formal, Vassilina Nikoulina, and St{\'e}phane Clinchant.
\newblock Provence: Efficient and robust context pruning for retrieval-augmented generation.
\newblock In \emph{International Conference on Learning Representations (ICLR)}, 2025.
\newblock URL \url{https://arxiv.org/abs/2501.16214}.

\bibitem[Cormack et~al.(2009)Cormack, Clarke, and B{\"u}ttcher]{cormack-2009-rrf}
Gordon~V. Cormack, Charles L.~A. Clarke, and Stefan B{\"u}ttcher.
\newblock Reciprocal rank fusion outperforms {C}ondorcet and individual rank learning methods.
\newblock In \emph{Proceedings of the 32nd International ACM SIGIR Conference on Research and Development in Information Retrieval}, pp.\  758--759, Boston, MA, USA, 2009. Association for Computing Machinery.
\newblock \doi{10.1145/1571941.1572114}.

\bibitem[Dodge et~al.(2019)Dodge, Gururangan, Card, Schwartz, and Smith]{dodge-2019-show}
Jesse Dodge, Suchin Gururangan, Dallas Card, Roy Schwartz, and Noah~A. Smith.
\newblock Show your work: Improved reporting of experimental results.
\newblock In \emph{Proceedings of the 2019 Conference on Empirical Methods in Natural Language Processing and the 9th International Joint Conference on Natural Language Processing (EMNLP-IJCNLP)}, pp.\  2185--2194, Hong Kong, China, November 2019. Association for Computational Linguistics.
\newblock \doi{10.18653/v1/D19-1224}.
\newblock URL \url{https://aclanthology.org/D19-1224/}.

\bibitem[Eliaz et~al.(2011)Eliaz, Richter, and Rubinstein]{eliaz-richter-rubinstein-2011-finalists}
Kfir Eliaz, Michael Richter, and Ariel Rubinstein.
\newblock Choosing the two finalists.
\newblock \emph{Economic Theory}, 46:\penalty0 211--219, 2011.
\newblock \doi{10.1007/s00199-009-0516-3}.

\bibitem[Guti{\'e}rrez et~al.(2025)Guti{\'e}rrez, Shu, Qi, Zhou, and Su]{gutierrez-2025-hipporag2}
Bernal~Jim{\'e}nez Guti{\'e}rrez, Yiheng Shu, Weijian Qi, Sizhe Zhou, and Yu~Su.
\newblock From {RAG} to memory: Non-parametric continual learning for large language models.
\newblock In \emph{Proceedings of the 42nd International Conference on Machine Learning}, volume 267 of \emph{Proceedings of Machine Learning Research}, pp.\  21497--21515. PMLR, 2025.
\newblock URL \url{https://proceedings.mlr.press/v267/gutierrez25a.html}.

\bibitem[Ho et~al.(2020)Ho, Duong~Nguyen, Sugawara, and Aizawa]{ho-2020-2wikimultihopqa}
Xanh Ho, Anh-Khoa Duong~Nguyen, Saku Sugawara, and Akiko Aizawa.
\newblock Constructing a multi-hop {QA} dataset for comprehensive evaluation of reasoning steps.
\newblock In \emph{Proceedings of the 28th International Conference on Computational Linguistics}, pp.\  6609--6625, Barcelona, Spain (Online), December 2020. International Committee on Computational Linguistics.
\newblock \doi{10.18653/v1/2020.coling-main.580}.
\newblock URL \url{https://aclanthology.org/2020.coling-main.580/}.

\bibitem[Jacob et~al.(2024)Jacob, Lindgren, Zaharia, Carbin, Khattab, and Drozdov]{jacob-2024-drowning}
Mathew Jacob, Erik Lindgren, Matei Zaharia, Michael Carbin, Omar Khattab, and Andrew Drozdov.
\newblock Drowning in documents: Consequences of scaling reranker inference.
\newblock arXiv:2411.11767, 2024.
\newblock URL \url{https://arxiv.org/abs/2411.11767}.

\bibitem[Jiang et~al.(2026)Jiang, Zhao, Li, Hu, Du, Wang, and Qin]{optiset-2026}
Yi~Jiang, Sendong Zhao, Jianbo Li, Bairui Hu, Yanrui Du, Haochun Wang, and Bing Qin.
\newblock {O}pti{S}et: Unified optimizing set selection and ranking for retrieval-augmented generation.
\newblock arXiv:2601.05027, 2026.
\newblock URL \url{https://arxiv.org/abs/2601.05027}.

\bibitem[Khot et~al.(2020)Khot, Clark, Guerquin, Jansen, and Sabharwal]{khot-2020-qasc}
Tushar Khot, Peter Clark, Michal Guerquin, Peter Jansen, and Ashish Sabharwal.
\newblock {QASC}: A dataset for question answering via sentence composition.
\newblock In \emph{Proceedings of the AAAI Conference on Artificial Intelligence}, volume~34, pp.\  8082--8090, 2020.
\newblock \doi{10.1609/aaai.v34i05.6319}.
\newblock URL \url{https://ojs.aaai.org/index.php/AAAI/article/view/6319}.

\bibitem[Kulesza \& Taskar(2012)Kulesza and Taskar]{kulesza-2012-dpp}
Alex Kulesza and Ben Taskar.
\newblock Determinantal point processes for machine learning.
\newblock \emph{Foundations and Trends in Machine Learning}, 5\penalty0 (2--3):\penalty0 123--286, 2012.
\newblock \doi{10.1561/2200000044}.

\bibitem[Lau et~al.(2026)Lau, Zhang, Ruan, Zhou, Guo, Zhang, and Zhou]{lau-2026-catrag}
Kwun~Hang Lau, Fangyuan Zhang, Boyu Ruan, Yingli Zhou, Qintian Guo, Ruiyuan Zhang, and Xiaofang Zhou.
\newblock Breaking the static graph: Context-aware traversal for graph-based {RAG}.
\newblock In \emph{Findings of the Association for Computational Linguistics: ACL 2026}, pp.\  5849--5863, San Diego, California, United States, July 2026. Association for Computational Linguistics.
\newblock \doi{10.18653/v1/2026.findings-acl.290}.
\newblock URL \url{https://aclanthology.org/2026.findings-acl.290/}.

\bibitem[Lee et~al.(2025{\natexlab{a}})Lee, Roy, Xu, Raiman, Shoeybi, Catanzaro, and Ping]{lee-2025-nvembed}
Chankyu Lee, Rajarshi Roy, Mengyao Xu, Jonathan Raiman, Mohammad Shoeybi, Bryan Catanzaro, and Wei Ping.
\newblock {NV}-{E}mbed: Improved techniques for training {LLM}s as generalist embedding models.
\newblock In \emph{International Conference on Learning Representations (ICLR)}, 2025{\natexlab{a}}.
\newblock URL \url{https://arxiv.org/abs/2405.17428}.

\bibitem[Lee et~al.(2025{\natexlab{b}})Lee, Jo, Park, and Lee]{lee-2025-setr}
Dahyun Lee, Yongrae Jo, Haeju Park, and Moontae Lee.
\newblock Shifting from ranking to set selection for retrieval augmented generation.
\newblock In \emph{Proceedings of the 63rd Annual Meeting of the Association for Computational Linguistics (Volume 1: Long Papers)}, pp.\  17606--17619, Vienna, Austria, July 2025{\natexlab{b}}. Association for Computational Linguistics.
\newblock \doi{10.18653/v1/2025.acl-long.861}.
\newblock URL \url{https://aclanthology.org/2025.acl-long.861/}.

\bibitem[Li et~al.(2024)Li, Hu, and Wan]{smartrag-2024}
Jiatao Li, Xinyu Hu, and Xiaojun Wan.
\newblock {SMART}-{RAG}: Selection using determinantal matrices for augmented retrieval.
\newblock arXiv:2409.13992, 2024.
\newblock URL \url{https://arxiv.org/abs/2409.13992}.

\bibitem[Lin \& Bilmes(2011)Lin and Bilmes]{lin-2011-submodular}
Hui Lin and Jeff Bilmes.
\newblock A class of submodular functions for document summarization.
\newblock In \emph{Proceedings of the 49th Annual Meeting of the Association for Computational Linguistics: Human Language Technologies}, pp.\  510--520, Portland, Oregon, USA, June 2011. Association for Computational Linguistics.
\newblock URL \url{https://aclanthology.org/P11-1052/}.

\bibitem[McNemar(1947)]{mcnemar-1947-correlated}
Quinn McNemar.
\newblock Note on the sampling error of the difference between correlated proportions or percentages.
\newblock \emph{Psychometrika}, 12\penalty0 (2):\penalty0 153--157, 1947.
\newblock \doi{10.1007/BF02295996}.

\bibitem[Meng et~al.(2025)Meng, Liu, Chen, Mao, Cai, Yan, Shi, and Wang]{dps-2025}
Siyuan Meng, Junming Liu, Yirong Chen, Song Mao, Pinlong Cai, Guohang Yan, Botian Shi, and Ding Wang.
\newblock From ranking to selection: A simple but efficient dynamic passage selector for retrieval augmented generation.
\newblock arXiv:2508.09497, 2025.
\newblock URL \url{https://arxiv.org/abs/2508.09497}.

\bibitem[Miao et~al.(2026)Miao, Wang, Wang, Li, Sheng, Ravi, and Roth]{grapher-2026}
Ruizhong Miao, Yuying Wang, Rongguang Wang, Chenyang Li, Tao Sheng, Sujith Ravi, and Dan Roth.
\newblock {G}raph{ER}: An efficient graph-based enrichment and reranking method for retrieval-augmented generation.
\newblock arXiv:2603.24925, 2026.
\newblock URL \url{https://arxiv.org/abs/2603.24925}.

\bibitem[Min et~al.(2021)Min, Lee, Chang, Toutanova, and Hajishirzi]{min-2021-joint}
Sewon Min, Kenton Lee, Ming-Wei Chang, Kristina Toutanova, and Hannaneh Hajishirzi.
\newblock Joint passage ranking for diverse multi-answer retrieval.
\newblock In \emph{Proceedings of the 2021 Conference on Empirical Methods in Natural Language Processing}, pp.\  6997--7008, Online and Punta Cana, Dominican Republic, November 2021. Association for Computational Linguistics.
\newblock \doi{10.18653/v1/2021.emnlp-main.560}.
\newblock URL \url{https://aclanthology.org/2021.emnlp-main.560/}.

\bibitem[{Mistral AI}(2025)]{mistral-2025-small3}
{Mistral AI}.
\newblock Mistral {S}mall 3.
\newblock \url{https://mistral.ai/news/mistral-small-3}, 2025.
\newblock 24B-parameter model released under the Apache 2.0 licence, 30 January 2025.

\bibitem[Nemhauser et~al.(1978)Nemhauser, Wolsey, and Fisher]{nemhauser-1978-approximations}
G.~L. Nemhauser, L.~A. Wolsey, and M.~L. Fisher.
\newblock An analysis of approximations for maximizing submodular set functions---{I}.
\newblock \emph{Mathematical Programming}, 14\penalty0 (1):\penalty0 265--294, 1978.
\newblock \doi{10.1007/BF01588971}.

\bibitem[Nogueira et~al.(2020)Nogueira, Jiang, Pradeep, and Lin]{nogueira-2020-monot5}
Rodrigo Nogueira, Zhiying Jiang, Ronak Pradeep, and Jimmy Lin.
\newblock Document ranking with a pretrained sequence-to-sequence model.
\newblock In \emph{Findings of the Association for Computational Linguistics: EMNLP 2020}, pp.\  708--718, Online, November 2020. Association for Computational Linguistics.
\newblock \doi{10.18653/v1/2020.findings-emnlp.63}.
\newblock URL \url{https://aclanthology.org/2020.findings-emnlp.63/}.

\bibitem[Peng et~al.(2025)Peng, Wang, Long, and Sheng]{adagres-2025}
Chao Peng, Bin Wang, Zhilei Long, and Jinfang Sheng.
\newblock {A}da{GR}e{S}: Adaptive greedy context selection via redundancy-aware scoring for token-budgeted {RAG}.
\newblock arXiv:2512.25052, 2025.
\newblock URL \url{https://arxiv.org/abs/2512.25052}.

\bibitem[Pradeep et~al.(2023)Pradeep, Sharifymoghaddam, and Lin]{pradeep-2023-rankzephyr}
Ronak Pradeep, Sahel Sharifymoghaddam, and Jimmy Lin.
\newblock {R}ank{Z}ephyr: Effective and robust zero-shot listwise reranking is a breeze!
\newblock arXiv:2312.02724, 2023.
\newblock URL \url{https://arxiv.org/abs/2312.02724}.

\bibitem[Robertson \& Zaragoza(2009)Robertson and Zaragoza]{robertson-2009-bm25}
Stephen Robertson and Hugo Zaragoza.
\newblock The probabilistic relevance framework: {BM25} and beyond.
\newblock \emph{Foundations and Trends in Information Retrieval}, 3\penalty0 (4):\penalty0 333--389, 2009.
\newblock \doi{10.1561/1500000019}.

\bibitem[Schlatt et~al.(2025)Schlatt, Fr{\"o}be, Scells, Zhuang, Koopman, Zuccon, Stein, Potthast, and Hagen]{schlatt-2025-set-encoder}
Ferdinand Schlatt, Maik Fr{\"o}be, Harrisen Scells, Shengyao Zhuang, Bevan Koopman, Guido Zuccon, Benno Stein, Martin Potthast, and Matthias Hagen.
\newblock Set-encoder: Permutation-invariant inter-passage attention for listwise passage re-ranking with cross-encoders.
\newblock In \emph{Advances in Information Retrieval: 47th European Conference on Information Retrieval (ECIR 2025)}, Lecture Notes in Computer Science, pp.\  1--19. Springer, 2025.
\newblock \doi{10.1007/978-3-031-88711-6_1}.

\bibitem[Sen(1971)]{sen-1971-choice}
Amartya~K. Sen.
\newblock Choice functions and revealed preference.
\newblock \emph{The Review of Economic Studies}, 38\penalty0 (3), 1971.
\newblock \doi{10.2307/2296384}.

\bibitem[Singh et~al.(2026)Singh, Reddy, and Chopra]{beyond-reranker-2026}
Sadanand Singh, Allam Reddy, and Manan Chopra.
\newblock Beyond the reranker: Do {RAG} retrieval enhancements help once a strong reranker is present?
\newblock arXiv:2606.28367, 2026.
\newblock URL \url{https://arxiv.org/abs/2606.28367}.

\bibitem[Song \& Lee(2026)Song and Lee]{setce-2026}
Mooho Song and Jay-Yoon Lee.
\newblock Retrieving a set, not independent passages: Set-level compatibility learning for efficient set exploration.
\newblock arXiv:2607.05712, 2026.
\newblock URL \url{https://arxiv.org/abs/2607.05712}.

\bibitem[Sun et~al.(2023)Sun, Yan, Ma, Wang, Ren, Chen, Yin, and Ren]{sun-2023-rankgpt}
Weiwei Sun, Lingyong Yan, Xinyu Ma, Shuaiqiang Wang, Pengjie Ren, Zhumin Chen, Dawei Yin, and Zhaochun Ren.
\newblock Is {C}hat{GPT} good at search? investigating large language models as re-ranking agents.
\newblock In \emph{Proceedings of the 2023 Conference on Empirical Methods in Natural Language Processing}, pp.\  14918--14937, 2023.
\newblock URL \url{https://aclanthology.org/2023.emnlp-main.923/}.

\bibitem[Tang \& Yang(2024)Tang and Yang]{tang-2024-multihoprag}
Yixuan Tang and Yi~Yang.
\newblock {M}ulti{H}op-{RAG}: Benchmarking retrieval-augmented generation for multi-hop queries.
\newblock In \emph{Proceedings of the First Conference on Language Modeling (COLM)}, 2024.
\newblock URL \url{https://openreview.net/forum?id=t4eB3zYWBK}.

\bibitem[Tango(1998)]{tango-1998-equivalence}
Toshiro Tango.
\newblock Equivalence test and confidence interval for the difference in proportions for the paired-sample design.
\newblock \emph{Statistics in Medicine}, 17:\penalty0 891--908, 1998.

\bibitem[Thakur et~al.(2021)Thakur, Reimers, R{\"u}ckl{\'e}, Srivastava, and Gurevych]{thakur-2021-beir}
Nandan Thakur, Nils Reimers, Andreas R{\"u}ckl{\'e}, Abhishek Srivastava, and Iryna Gurevych.
\newblock {BEIR}: A heterogeneous benchmark for zero-shot evaluation of information retrieval models.
\newblock In \emph{Proceedings of the Neural Information Processing Systems Track on Datasets and Benchmarks 1 (NeurIPS Datasets and Benchmarks 2021)}, 2021.
\newblock URL \url{https://datasets-benchmarks-proceedings.neurips.cc/paper_files/paper/2021/hash/65b9eea6e1cc6bb9f0cd2a47751a186f-Abstract-round2.html}.

\bibitem[Trivedi et~al.(2022)Trivedi, Balasubramanian, Khot, and Sabharwal]{trivedi-2022-musique}
Harsh Trivedi, Niranjan Balasubramanian, Tushar Khot, and Ashish Sabharwal.
\newblock {M}u{S}i{Q}ue: Multihop questions via single-hop question composition.
\newblock \emph{Transactions of the Association for Computational Linguistics}, 10:\penalty0 539--554, 2022.
\newblock \doi{10.1162/tacl_a_00475}.
\newblock URL \url{https://aclanthology.org/2022.tacl-1.31/}.

\bibitem[Trivedi et~al.(2023)Trivedi, Balasubramanian, Khot, and Sabharwal]{trivedi-2023-ircot}
Harsh Trivedi, Niranjan Balasubramanian, Tushar Khot, and Ashish Sabharwal.
\newblock Interleaving retrieval with chain-of-thought reasoning for knowledge-intensive multi-step questions.
\newblock In \emph{Proceedings of the 61st Annual Meeting of the Association for Computational Linguistics (Volume 1: Long Papers)}, pp.\  10014--10037, Toronto, Canada, July 2023. Association for Computational Linguistics.
\newblock \doi{10.18653/v1/2023.acl-long.557}.
\newblock URL \url{https://aclanthology.org/2023.acl-long.557/}.

\bibitem[Wang \& Han(2025)Wang and Han]{wang-2025-proprag}
Jingjin Wang and Jiawei Han.
\newblock {P}rop{RAG}: Guiding retrieval with beam search over proposition paths.
\newblock In \emph{Proceedings of the 2025 Conference on Empirical Methods in Natural Language Processing}, pp.\  6212--6227, Suzhou, China, November 2025. Association for Computational Linguistics.
\newblock \doi{10.18653/v1/2025.emnlp-main.317}.
\newblock URL \url{https://aclanthology.org/2025.emnlp-main.317/}.

\bibitem[Xiong et~al.(2021)Xiong, Li, Iyer, Du, Lewis, Wang, Mehdad, Yih, Riedel, Kiela, and O{\u{g}}uz]{xiong-2021-mdr}
Wenhan Xiong, Xiang~Lorraine Li, Srini Iyer, Jingfei Du, Patrick Lewis, William~Yang Wang, Yashar Mehdad, Wen-tau Yih, Sebastian Riedel, Douwe Kiela, and Barlas O{\u{g}}uz.
\newblock Answering complex open-domain questions with multi-hop dense retrieval.
\newblock arXiv:2009.12756, 2021.
\newblock URL \url{https://arxiv.org/abs/2009.12756}.

\bibitem[Xu \& Li(2026)Xu and Li]{xu-2026-evireform}
Xinlong Xu and Yoshua~Y. Li.
\newblock {E}vi{R}eform: Evidence-guided query reformulation for multi-hop graph retrieval.
\newblock arXiv:2608.13006, 2026.
\newblock URL \url{https://arxiv.org/abs/2608.13006}.

\bibitem[Yang et~al.(2018)Yang, Qi, Zhang, Bengio, Cohen, Salakhutdinov, and Manning]{yang-2018-hotpotqa}
Zhilin Yang, Peng Qi, Saizheng Zhang, Yoshua Bengio, William Cohen, Ruslan Salakhutdinov, and Christopher~D. Manning.
\newblock {H}otpot{QA}: A dataset for diverse, explainable multi-hop question answering.
\newblock In \emph{Proceedings of the 2018 Conference on Empirical Methods in Natural Language Processing}, pp.\  2369--2380, Brussels, Belgium, October-November 2018. Association for Computational Linguistics.
\newblock \doi{10.18653/v1/D18-1259}.
\newblock URL \url{https://aclanthology.org/D18-1259/}.

\bibitem[Yoon et~al.(2024)Yoon, Choi, Kim, Yun, Kim, and Hwang]{yoon-2024-listt5}
Soyoung Yoon, Eunbi Choi, Jiyeon Kim, Hyeongu Yun, Yireun Kim, and Seung-won Hwang.
\newblock {L}ist{T}5: Listwise reranking with fusion-in-decoder improves zero-shot retrieval.
\newblock In \emph{Proceedings of the 62nd Annual Meeting of the Association for Computational Linguistics (Volume 1: Long Papers)}, pp.\  2287--2308, Bangkok, Thailand, August 2024. Association for Computational Linguistics.
\newblock \doi{10.18653/v1/2024.acl-long.125}.
\newblock URL \url{https://aclanthology.org/2024.acl-long.125/}.

\bibitem[Zhang et~al.(2026{\natexlab{a}})Zhang, Jia, and Zhu]{georag-2026}
Bingxue Zhang, Jianying Jia, and Feida Zhu.
\newblock Covering the unseen: Information demand coverage optimization for retrieval-augmented generation.
\newblock arXiv:2606.29328, 2026{\natexlab{a}}.
\newblock URL \url{https://arxiv.org/abs/2606.29328}.

\bibitem[Zhang et~al.(2025{\natexlab{a}})Zhang, Bi, Guo, Zhang, Wang, Yin, and Cheng]{zhang-2025-utilityqwen}
Hengran Zhang, Keping Bi, Jiafeng Guo, Jiaming Zhang, Shuaiqiang Wang, Dawei Yin, and Xueqi Cheng.
\newblock Distilling a small utility-based passage selector to enhance retrieval-augmented generation.
\newblock In \emph{Proceedings of the 2025 Annual International ACM SIGIR Conference on Research and Development in Information Retrieval in the Asia Pacific Region}, pp.\  22--30. Association for Computing Machinery, 2025{\natexlab{a}}.
\newblock \doi{10.1145/3767695.3769496}.

\bibitem[Zhang et~al.(2026{\natexlab{b}})Zhang, Li, and Zhao]{dualview-2026}
Litong Zhang, Jiaxin Li, and Kuo Zhao.
\newblock {D}ual{V}iew: Adaptive local-global fusion for multi-hop document reranking.
\newblock arXiv:2605.18767, 2026{\natexlab{b}}.
\newblock URL \url{https://arxiv.org/abs/2605.18767}.

\bibitem[Zhang et~al.(2025{\natexlab{b}})Zhang, Li, Long, Zhang, Lin, Yang, Xie, Yang, Liu, Lin, Huang, and Zhou]{zhang-2025-qwen3-embedding}
Yanzhao Zhang, Mingxin Li, Dingkun Long, Xin Zhang, Huan Lin, Baosong Yang, Pengjun Xie, An~Yang, Dayiheng Liu, Junyang Lin, Fei Huang, and Jingren Zhou.
\newblock {Q}wen3 embedding: Advancing text embedding and reranking through foundation models.
\newblock arXiv:2506.05176, 2025{\natexlab{b}}.
\newblock URL \url{https://arxiv.org/abs/2506.05176}.

\end{thebibliography}

\appendix
\section*{A guide to the appendices}
\label{app:guide}

\begin{table}[htbp]
\centering
\scriptsize
\setlength{\tabcolsep}{4pt}
\begin{tabular}{@{}p{0.56\textwidth}cp{0.30\textwidth}@{}}
\toprule
Claim in the body & Appendix & Figures and tables \\
\midrule
Every definition behind $F$: the relevance term, the bridge matrix and its two normalisations, the coverage matrix, the greedy search; the frozen constants; the extractor tiers; a re-implementation check & \ref{app:impl} & Tables~\ref{tab:a-constants}, \ref{tab:a-tier}, \ref{tab:a-anchors}, \ref{tab:a-cost} \\
How the instance of Figure~\ref{fig:overview} was picked & \ref{app:instance} & Table~\ref{tab:c-instance} \\
Theorem~1 and the two-pool test; the share of questions on which the graph stage reveals a cycle & \ref{app:theorem} & Table~\ref{tab:twopool} \\
The released plug-ins and rerankers installed in place of the ranking on MuSiQue, the plug-ins also as modifiers there and in place of the ranking on the four other corpora; the numbers behind Figure~\ref{fig:reset} & \ref{app:plugins} & Figure~\ref{fig:app-plugins-xc}; Tables~\ref{tab:d-pipelines}, \ref{tab:levelreset}, \ref{tab:d-plugins-qasc} \\
How the configuration was chosen; every candidate gains & \ref{app:selection} & Table~\ref{tab:e-candidates} \\
The budget ladder from $k = 3$ to $20$; chains completed and broken & \ref{app:budget} & Tables~\ref{tab:f-budget}, \ref{tab:f-breaks} \\
MMR, DPP, facility location and cohesion at three levels of tuning & \ref{app:comparators} & Figure~\ref{fig:app-comparators} \\
The terms on their own; the bridge matrix replaced by cosines; the deletion test & \ref{app:signal} & Tables~\ref{tab:ablation}, \ref{tab:h-deletion} \\
Every cell with its interval; MuSiQue by split; Recall@5 beside Chain@5 & \ref{app:transport} & Figure~\ref{fig:app-cells} \\
The reading stage: its prompt and fallback rule, the dependent-hop share, the earlier form, the same model as a listwise reranker, the top-ten control on every corpus & \ref{app:reading} & Figure~\ref{fig:app-calls}; Tables~\ref{tab:j-dependent}, \ref{tab:j-listwise-levels}, \ref{tab:j-listwise-xc} \\
Downstream: KNIT at the 72B reader cell by cell, other reader families, passage order, chain completion against the reader's answer, the plug-ins at the reader, a family-wise reading & \ref{app:downstream} & Figures~\ref{fig:app-cells}d and~\ref{fig:app-reader}; Tables~\ref{tab:downstream}, \ref{tab:k-chain-worth} \\
News and QASC: the terms on their own, same-article edges, the reader; the science corpus in full & \ref{app:nonwiki} & Figures~\ref{fig:news-terms} and~\ref{fig:app-qasc-reader}; Tables~\ref{tab:m-mask-pooled}, \ref{tab:q-qasc} \\
The five in-house pipelines and the ten-pipeline population & \ref{app:inhouse} & Table~\ref{tab:d-ten} \\
The instrument: the exact test, the bootstrap, the sign tests, and PropRAG's level against the published measurement & \ref{app:instrument} & --- \\
\bottomrule
\end{tabular}
\end{table}

\section{Implementation, in full}
\label{app:impl}

\begin{algorithm}[h]
\caption{KNIT at the truncation (Section~\ref{sec:method}; every term is defined in this appendix, and the reading stage in Appendix~\ref{app:reading})}
\label{alg:knit}
\begin{algorithmic}[1]
\Require question, pool $P$ (the pipeline's top $N$, with scores), proposition graph, target $k$
\State $M_{pq} \gets$ IDF of the rarest entity outside the question shared by the propositions of $p, q \in P$
\State Score a set $S \subseteq P$ by $F(S) = \sum_{p \in S} \mathrm{rel}'(p) + \gamma\,\mathrm{STRUCT}(S) + \beta\,\mathrm{COV}(S)$ \Comment{Eq.~\ref{eq:obj}}
\State $S_{\mathrm{pair}} \gets$ greedy fill from the pool's best pair, to $2k$ passages if the reading stage follows, else $k$
\State $S_{\mathrm{path}} \gets$ the same fill from the best connected seed path of two to four passages
\State $S \gets$ the one of $S_{\mathrm{pair}}$ and $S_{\mathrm{path}}$ with the larger $F$
\State \Return the $k$ passages of $S$ that one LLM call keeps if the reading stage follows, else $S$
\end{algorithmic}
\end{algorithm}

The greedy search of Section~\ref{sec:selector}, which adds one passage at a time, runs from two seeds, the pool's
best pair and its best connected seed path, and keeps the set with the larger $F$.
The definitions below reproduce every frozen
selection: an independent implementation that follows them gives the same five passages on 1{,}000 of 1{,}000 questions on each of the five published pipelines.

\paragraph{Constants.} Table~\ref{tab:a-constants} gives the frozen configuration constant by
constant. In the search of Appendix~\ref{app:selection}, the frozen configuration is the cell written
$\mathrm{N30}|\mathrm{all}|2.5|0.5$.

\begin{table}[htbp]
\centering
\small
\caption{\textbf{The frozen configuration, constant by constant.} Every row but $\delta$, which is inert here, is read by the search
defined below.}
\label{tab:a-constants}
\begin{tabular}{@{}llp{0.5\textwidth}@{}}
\toprule
constant & value & what it fixes \\
\midrule
$\gamma$ & $2.5$ & the weight on the connection term \\
$\beta$ & $0.5$ & the weight on the coverage term \\
$\lambda$ & $0.2$ & the title bonus, carried inside $\mathrm{rel}'$ \\
pool depth $N$ & $30$ & candidates read per question \\
budget $k$ & $5$ & passages returned \\
coverage slots & \texttt{all} & the question's own non-stopword tokens after the 103-word stoplist
below, with no cap \\
structure shape & $\mathrm{S3}$ & the maximum spanning tree \\
seeding construction & $\mathrm{C3}$ & the best-pair fill and the seed-path fill, which is what this
section implements; optional (Table~\ref{tab:a-rules}) \\
near-duplicate block & on, Jaccard $0.7$ & constrains the search, never the objective; optional
(Table~\ref{tab:a-rules}) \\
path budget & $30{,}000$ & node sets recorded before route 2 stops \\
$\delta$ & $0.5$ & a degree penalty read only by another structure shape, so inert at the frozen S3
shape \\
bridge gauge & $M^{\max}$ & the \emph{stack} gauge, defined below \\
\bottomrule
\end{tabular}
\end{table}

\paragraph{Inputs.} Per corpus: passages as \texttt{(title, text)}, and a proposition index holding
\texttt{proposition\_units}, \texttt{entity\_nodes} and
\texttt{proposition\_entity\_incidence}. Per question: the pipeline's top-$N$ pool as corpus row ids
\emph{in the pipeline's own rank order} (position $0$ is its best-ranked passage, and that order is
inherited by every tie-break in the search) with the pipeline's raw scores. That is the whole input.
For MuSiQue the pool is $N = 30$ over the corpus's $N_{\mathrm{pass}}$ passages
(Table~\ref{tab:a-anchors}), the document count in every IDF below. The four published pipelines that ship no graph of their own read a proposition index built here, one per corpus, with one open-weight instruction model, Qwen2.5-14B-Instruct, and one prompt; PropRAG reads its own extractor's graph on the Wikipedia corpora, of 59{,}605 propositions on MuSiQue, and on news and on the science corpus the index built here converted to its cache format. The extraction tier was chosen on MuSiQue's tuning half by a rule that takes the largest mean gain over those four pipelines with ties inside $0.2$ of a point going to the smaller model; Table~\ref{tab:a-tier} reads the tiers at the frozen configuration on all 1{,}000 questions, not the tuning-half values the rule read. The third-party released index~\citep{xu-2026-evireform}, whose own counts Table~\ref{tab:a-anchors} carries, is the \emph{reference graph} of Appendix~\ref{app:selection}.
The reference graph and PropRAG's own graph are not ours and are not priced here; they are identified by content:
{\small\begin{verbatim}
reference graph, sha256
  025db1a9df61be3d98830e6779bda4d58d9d829730d04d497062975179f9b8a8
PropRAG's own graph, sha256
  cc8cb73c30c2a5ab42f6815e5298605853ed778f33e0bdb7ebc0b03c71efd4d2
\end{verbatim}}

\paragraph{The gain at every extraction size.} Table~\ref{tab:a-tier} reads the graph stage's gain over each pipeline's own Top-5 on each of these graphs at the frozen configuration.

\begin{table}[htbp]
\centering
\scriptsize
\setlength{\tabcolsep}{4pt}
\caption{\textbf{The graph stage's gain at each extraction size, at the frozen configuration.} Paired
chunk-exact Chain@5 over each pipeline's own Top-5, MuSiQue, depth 30, on the four published
pipelines that ship no graph of their own. Per pipeline, exact
McNemar with Tango's score interval. \emph{Every interval
excludes zero.} The reference graph is the third-party released index; the second prompt is a second
extraction at the deployed size and is not one of the sizes compared.}
\label{tab:a-tier}
\begin{tabular}{lllll}
\toprule
graph, $n = 1{,}000$ & BM25 & Hybrid & MonoT5 & Dense \\
\midrule
7B & \stk{$+5.80$}{\ci{+4.41}{+7.49}} & \stk{$+7.20$}{\ci{+5.28}{+9.30}} & \stk{$+9.90$}{\ci{+7.89}{+12.12}} & \stk{$+7.20$}{\ci{+5.24}{+9.33}} \\
14B (deployed) & \stk{$+6.00$}{\ci{+4.58}{+7.71}} & \stk{$+8.40$}{\ci{+6.64}{+10.41}} & \stk{$+9.30$}{\ci{+7.27}{+11.52}} & \stk{$+7.50$}{\ci{+5.56}{+9.62}} \\
32B & \stk{$+6.20$}{\ci{+4.87}{+7.87}} & \stk{$+7.90$}{\ci{+6.06}{+9.95}} & \stk{$+9.90$}{\ci{+7.89}{+12.12}} & \stk{$+8.30$}{\ci{+6.41}{+10.40}} \\
reference graph & \stk{$+7.10$}{\ci{+5.60}{+8.90}} & \stk{$+8.90$}{\ci{+7.01}{+11.01}} & \stk{$+11.60$}{\ci{+9.57}{+13.86}} & \stk{$+9.20$}{\ci{+7.26}{+11.35}} \\
14B, second prompt & \stk{$+5.80$}{\ci{+4.41}{+7.49}} & \stk{$+7.70$}{\ci{+5.98}{+9.66}} & \stk{$+9.70$}{\ci{+7.77}{+11.86}} & \stk{$+6.60$}{\ci{+4.73}{+8.65}} \\
\bottomrule
\end{tabular}
\end{table}

\paragraph{Tokenisation.} $\mathrm{tok}(s)$ is the sequence of maximal runs matching
\texttt{[a-z0-9]+} in the NFKD-normalised, lowercased $s$, applied to question text, proposition
text, passage titles, title-plus-text and entity names alike, with stemming, lemmatisation and
stopword removal all omitted. NFKD is what separates it from the \texttt{\textbackslash w+}
reading: a combining mark is not in \texttt{[a-z0-9]} and terminates its run, dropping a trailing
mark (\texttt{Beyonc\'e} $\rightarrow$ \texttt{beyonce}) and \emph{splitting} an internal one
(\texttt{na\"{\i}ve} $\rightarrow$ \texttt{nai}, \texttt{ve}). $\mathrm{norm}(s)$ additionally replaces
every character outside \texttt{[a-z0-9 ]} by a space, collapses whitespace and trims; it decides
only whether two candidates carry the same title in the near-duplicate rule and never scores.

\paragraph{The two IDFs.} One formula everywhere,
$\mathrm{idf}(df) = \log\bigl(1 + N_{\mathrm{pass}}/(1 + df)\bigr)$, natural logarithm: differing
in value, though not in ordering, from $\log N_{\mathrm{pass}}/df$ and $\log((1+N_{\mathrm{pass}})/(1+df))$, and $\mathrm{COV}$'s
normalisation by its own maximum makes the value matter. \emph{Term IDF, for $\mathrm{COV}$}: a
passage's vocabulary $V(p)$ is the union of $\mathrm{tok}(\cdot)$ over the \emph{texts of its
propositions}, not the passage text, and $df(t)$ counts passages with $t \in V(p)$. A term
absent from every passage's proposition vocabulary scores $0$, not the maximum. This is the
detail a re-implementation most easily gets wrong, because the usual convention is the opposite.
Since $df \geq 1$ forces $\mathrm{idf}_{\mathrm{term}} \geq 0.693$, a zero is strictly below every
term that does occur. \emph{Entity IDF, for $\mathrm{STRUCT}$}, written $\mathrm{idf}'(e)$: counted at passage level over
the \emph{alias-expanded} incidence $A'$ below rather than the released one, the prime marking that
expansion and not the title bonus the prime marks in $\mathrm{rel}'$. It is held in
\mbox{\texttt{float32}}, because the edge weight is a maximum over these values and the final arbitration
compares two objective values at a tolerance of $10^{-12}$.

\paragraph{Relevance and the title indicator.} For pool member $j$ with pipeline raw score $r_j$,
$\mathrm{rel}'(j) = (r_j - \min_P r)/(\max_P r - \min_P r + 10^{-12}) + \lambda\,\mathrm{title}(j)$,
and $\mathrm{rel}'$, with the bonus already inside it, is what every later expression called
``relevance'' reads. The $10^{-12}$ maps a pool of identical scores to the zero vector rather than
dividing by zero, and that case is reached. $\mathrm{title}(j) = 1$ iff the token list
$\tau_j = [\,t \in \mathrm{tok}(\text{title of } j) : t \notin \mathcal{D}\,]$ is non-empty \emph{and}
every element of $\tau_j$ occurs in $\mathrm{tok}(\text{question})$. It is a token-subset test against
the question's token set, not a substring test against the question string, and the title is
tokenised rather than normalised. $\mathcal{D}$ is the seven-token disambiguator set
\texttt{film}, \texttt{series}, \texttt{tv}, \texttt{american}, \texttt{song}, \texttt{band},
\texttt{album}, so that a title made only of these is name-free and earns zero through the
emptiness clause.

\paragraph{The near-duplicate (twin) relation.} $a$ and $b$ are twins iff
$\mathrm{norm}(\text{title}_a) = \mathrm{norm}(\text{title}_b)$ \emph{and}
$|W_a \cap W_b|/|W_a \cup W_b| \geq 0.7$, where $W_a$ and $W_b$ are the token sets of the two \emph{corpus
passages}, title and text joined by one space and tokenised: the only place in the layer where raw
passage text is read. It is symmetric with an empty diagonal and constrains the search, not the
objective.

\paragraph{Alias expansion of the entity incidence.} This is the layer's own work, runs at inference
once per (corpus, graph) pair before any question is scored, and a reproduction that omits it does
not reproduce our selections. Let $T_e = \mathrm{set}(\mathrm{tok}(\text{name of } e))$; entities
whose name tokenises empty are skipped (57 of them). Let $\mathcal{A}$ be the 52-token
closed-class list
{\small\begin{verbatim}
a an the of in on at to for and or from by with as is are was
were be been being this that these those it its his her their
our your my de la le du des el los las i ii iii iv v vi vii
viii ix x
\end{verbatim}}
and $C_e = T_e \setminus \mathcal{A}$. Let $\mathrm{tok\_df}(t)$ count the entity \emph{names}
containing $t$: names, not propositions and not passages. For each $s$ with
$C_s \neq \emptyset$ the \emph{anchor} is $\mathrm{anc}(s) = \arg\min_{t \in C_s}(\mathrm{tok\_df}(t), t)$, the rarest content token with the token string breaking ties; if $\mathrm{tok\_df}(\mathrm{anc}(s)) > 25$ then $s$ contributes no pairs, which is what keeps the expansion off generic names. Otherwise every $l \neq s$ whose name contains $\mathrm{anc}(s)$ and
satisfies $T_s \subsetneq T_l$ forms an ordered alias pair $(s,l)$. With $A$ the released proposition--entity incidence,
$A' = A \cup \{(i,s) : (i,l) \in A,\ (s,l)\ \text{an alias pair}\}$ adds the short id to every
proposition carrying the long one. The pairs are computed once against the original $A$
rather than re-derived from $A'$, so the expansion does not compose transitively and applying it
twice yields a different object. Entity IDF is recomputed from $A'$ at passage-level $df$, so a
short name absorbed into many long names sees its own IDF fall. Two maps are kept,
$\mathrm{up}(s) = \{l : (s,l)\}$ and $\mathrm{down}(l) = \{s : (s,l)\}$.

\paragraph{Question entities, and the widening applied to them.} Build a lookup keyed by the token
tuple $\mathrm{tok}(\text{name})$ for every entity whose name has $1$ to $8$ tokens; where two share
a tuple the first in ascending \texttt{entity\_id} order claims it and later ones are unreachable,
the collisions counted in Table~\ref{tab:a-anchors}. Matching is longest-first and non-overlapping: with
$q = \mathrm{tok}(\text{question})$ and all positions unused, for $L = \min(8,|q|)$ down to $1$ and
each start $i = 0,\dots,|q|-L$ ascending, if positions $i,\dots,i{+}L{-}1$ are unused and
$q[i{:}i{+}L]$ is in the length-$L$ table, record that entity and mark those positions used. That
yields $Q_0$; it is not a substring test. The edge builder removes the \emph{widened} set
$Q = Q_0 \cup \bigcup_{e \in Q_0}(\mathrm{up}(e) \cup \mathrm{down}(e))$, in both directions,
because widening one way only lets the question's own entity re-enter under its other name.

\paragraph{The bridge matrix.} The bridge matrix $M$ holds the link weights of Section~\ref{sec:selector}. For pool member $a$ let $\mathcal{E}_a$ be the family of sets
$\{e \in A'(i) : e \notin Q\}$ over the propositions $i$ of $a$, dropping empty ones. For
$a \neq b$ the released builder computes both
\begin{align}
M^{\max}_{ab} &= \max_{\substack{X \in \mathcal{E}_a,\ Y \in \mathcal{E}_b \\ X \cap Y \neq \emptyset}}
   \ \max_{e \in X \cap Y} \mathrm{idf}'(e), &
M^{\mathrm{sum}}_{ab} &= \max_{\substack{X \in \mathcal{E}_a,\ Y \in \mathcal{E}_b \\ X \cap Y \neq \emptyset}}
   \ \sum_{e \in X \cap Y} \mathrm{idf}'(e),
\end{align}
where $\mathrm{idf}'$ is the alias-expanded entity IDF defined above. Both entries are $0$ where no
proposition pair shares an entity that is not excluded, and both matrices are symmetric with a zero diagonal.
The frozen configuration reads $M^{\max}$, the \emph{stack} gauge.

Write $M = M^{\max}$. Two normalisations follow and the search reads both. The first divides by the
largest entry, $M^{\mathrm{n}} = M / \max_{a,b} M_{ab}$. The second divides by $v_1^{\max}$, the
largest total bridge weight any five-subset of the pool carries under $M^{\mathrm{n}}$:
$v_1^{\max} = \max_{|S| = 5} \sum_{\{a,b\} \subseteq S} M^{\mathrm{n}}_{ab}$ over all
$\binom{30}{5} = 142{,}506$ five-subsets at the frozen depth, giving
$M^{\mathrm{c}} = M^{\mathrm{n}} / v_1^{\max}$. Each division is skipped when its divisor is $0$.
$\mathrm{STRUCT}$, the fill's marginal and the seed-path weights read $M^{\mathrm{c}}$;
the pair seed alone reads $M^{\mathrm{n}}$. Reading $M^{\mathrm{c}}$ in the pair seed as
well would divide its connection term, and only its connection term, by $v_1^{\max}$, which rescales
$\gamma$ against $\beta$ inside that one expression.

$\mathrm{STRUCT}(S)$ is the maximum-spanning-tree weight of $S$ under $M^{\mathrm{c}}$. At $|S| = 5$ our implementation maximises over the 125 spanning trees of $K_5$.

\paragraph{Coverage.} Let $q = \mathrm{tok}(\text{question})$. Remove the 103 stopwords below and
deduplicate; every remaining token opens a slot, so $n_{\mathrm{slots}}$ is the question's own
non-stopword type count and there is no cap. The slots are ordered by
$(-\mathrm{idf}_{\mathrm{term}}(t), t)$ ascending (decreasing IDF with the \emph{token string} as
tie-break, not question order), which fixes the order of the slots and not which slots exist, and a
term absent from every proposition vocabulary has IDF $0$ and sorts strictly last. Entry $(\ell,j)$ of the coverage matrix $H$ is slot $\ell$'s term IDF when that token is in $V(\text{pool member } j)$ (again the
proposition-derived vocabulary, not the passage text) and $0$ otherwise; the matrix is divided by
its own largest entry (skipped if that is $0$) and then by $5$, and
$\mathrm{COV}(S) = \sum_\ell \max_{j \in S} H[\ell,j]$, so it ranges on
$[0, n_{\mathrm{slots}}/5]$ rather than $[0,1]$. Both five-based normalisers, the subset size of $v_1^{\max}$ and the coverage divisor, stay at five at every budget; the budget enters only the search, as the size of the set it fills ($k$, or $2k$ before the reading stage) and as the cap on route 2's seed. Neither $\mathrm{COV}$ nor $\mathrm{STRUCT}$ is a sum over members: a passage's worth depends on the others present.
{\small\begin{verbatim}
a an the and or but if then than that this these those it its
his her their our your my who whom whose which what when where
why how is are was were be been being am do does did doing
have has had having of in on at to for from by with without as
into onto over under between during before after above below
up down out off again further once here there all any both
each few more most other some such no nor not only own same so
too very s t can will just don should now
\end{verbatim}}
It is not a standard published list: it carries the question words
\texttt{what}, \texttt{when}, \texttt{where}, \texttt{who} and \texttt{how}, which propositions
rarely contain and would otherwise score as rare content terms, and the contraction
fragments \texttt{s}, \texttt{t} and \texttt{don}.

\paragraph{The search: the fill.} A fill extends $S$ to the stage's budget, $k = 5$ alone and $2k = 10$ when the reading stage follows. Eligible candidates are the pool
members outside $S$ that are not a twin of any member of $S$; if that leaves the eligible
set empty the twin block is released for the remainder of this fill, and stays released. That branch is a termination guarantee rather than a scoring rule. Each eligible $c$ scores
$\mathrm{rel}'(c) + \gamma \max_{s \in S} M^{\mathrm{c}}_{cs} + \beta\,\mathrm{COV}(S \cup \{c\})$,
the middle term $0$ when $S$ is empty, largest score winning with \emph{ties going to the lower
pool position}. The coverage term is the full $\mathrm{COV}(S \cup \{c\})$ rather than its
increment; within a step the two differ by a constant and rank identically.

\begin{table}[htbp]
\centering
\scriptsize
\caption{\textbf{Anchor counts, on the third-party reference index.} Every row below is counted on
the reference index of Appendix~\ref{app:selection} rather than on our graph; the definitions and the MuSiQue corpus of 11{,}656 passages are the same. Each row is computable before any question is scored and fails
independently, so a re-implementation that diverges on a selection can find which definition it
read differently. The alias rows depend on the tokeniser, the closed-class list, the anchor's
tie-break and the strictness of the subset test at once, and are the ones most likely to differ.}
\label{tab:a-anchors}
\begin{tabular}{lr}
\toprule
quantity & value \\
\midrule
passages / propositions / entities & 11{,}656 / 113{,}193 / 88{,}995 \\
incidence pairs, as released & 249{,}860 \\
entities whose canonical name tokenises non-empty & 88{,}938 \\
distinct tokens over entity names & 43{,}842 \\
distinct name token-tuples of length $1$--$8$ (colliding tuples) & 87{,}897 (525) \\
alias pairs at the $df$ cap of 25 & 39{,}940 \\
distinct short names / distinct long names among them & 11{,}325 / 30{,}397 \\
incidence pairs after expansion & 337{,}810 \\
node sets of size $2$--$4$ available at $N = 30$ & 31{,}900 \\
five-subsets entering $v_1^{\max}$ at $N = 30$ & 142{,}506 \\
\bottomrule
\end{tabular}
\end{table}

\paragraph{Route 1: the pair seed.} Over all pairs $a < b$ score
$g(a,b) = \mathrm{rel}'(a) + \mathrm{rel}'(b) + \gamma M^{\mathrm{n}}_{ab} + \beta\,\mathrm{COV}(\{a,b\})$,
set $g = -\infty$ on twin pairs, take the argmax with ties to the first pair in upper-triangular
order, ignoring the $-\infty$ rule if every pair is a twin, and fill from that pair. This is \emph{not} the
pool's two top-ranked passages.

\paragraph{Route 2: the seed path.} Two nodes are adjacent iff $M^{\mathrm{c}}_{ij} > 0$. Push the
one-node walks $([0]),\dots,([N{-}1])$ onto a stack in that order and repeatedly pop from the top,
carrying each walk's running sum $w$ of consecutive edge weights. On popping $(\text{path}, w)$: if
$|\text{path}| \geq 2$ and its \emph{node set} is unrecorded, record that set with weight $w$,
stopping at 30{,}000 sets; if $|\text{path}| = 4$, do not extend; otherwise push
$(\text{path} + [j],\, w + M^{\mathrm{c}}_{\text{last},j})$ for every neighbour $j$ not in the path,
ascending. The walk ignores the twin relation. Three things here cannot be derived from the
constants: the unit is the node set rather than the path; a node set's weight is
that of the \emph{first} walk to reach it in that order, so the order is part of the definition;
and the cap counts node sets (Table~\ref{tab:a-anchors}), so at $N = 30$ it can bind only when nearly every node set of size two to four has been recorded. Score each recorded set $R$ as $\sum_{j \in R}\mathrm{rel}'(j) + \gamma\sqrt{\max(w_R,0)} + \beta\,\mathrm{COV}(R)$ (the square
root of the \emph{sum} of consecutive edge weights, not the sum of their roots, and the same
expression under every shape) and take the argmax, ties to the first set recorded. Then drop
twins: scan the winner's members in ascending pool order, remove the lower-$\mathrm{rel}'$ member of
the first twin pair (ties removing the earlier), repeat, then truncate to $k$; the truncation is
inert here, where the size cap of four already bounds the seed below $k$. Fill from what remains; if
no node set was recorded, route 2 is skipped.

\paragraph{Arbitration and output.} With
$F(S) = \sum_{j \in S}\mathrm{rel}'(j) + \gamma\,\mathrm{STRUCT}(S) + \beta\,\mathrm{COV}(S)$,
route 2's set is returned iff $F(S_{\mathrm{path}}) > F(S_{\mathrm{pair}}) + 10^{-12}$. Values of $F$ equal up to rounding occur, and without that tolerance they resolve the other way. The five selected pool positions are sorted ascending, i.e.\ emitted in pipeline-rank order, before
being mapped back to corpus row ids, so a re-implementation comparing selection arrays element by
element should sort the same way.

\paragraph{Splits.} Within each hop stratum (518/316/166 questions at two, three and four hops; the
tuning half draws 259/158/83) questions are ordered by the hex digest of
$\mathrm{sha256}(\texttt{"split1|"} + \textit{qid})$ and each stratum's first half is the tuning
half. The order is the digest's \emph{string} order.

\paragraph{Three implementation details.} Two of them leave every selection measured here unchanged: the floating-point accumulation order inside $\mathrm{STRUCT}$ (one unit in the last place), and which of two entities sharing a name token-tuple the question matcher reaches, ours being ascending \texttt{entity\_id}. The third, the pipeline's own score ties, does not: the emitted pool order is inherited by every tie-break, so a re-implementation that re-sorts the pool will diverge on those questions even with every definition above correct. Our pools preserve the pipeline's order.

\paragraph{What the proposition graph costs.} The graph is built once per corpus, before any question is asked, by one call of the 14B extraction model per passage. Table~\ref{tab:a-cost} gives the measured GPU-hours for the five corpora of this paper, each shard run on a single GPU.
\begin{table}[htbp]
\centering\small
\caption{\textbf{Indexing cost of the proposition graph}, one 14B extraction call per passage, GPU-hours summed over the completed single-GPU shards.}
\label{tab:a-cost}
\begin{tabular}{lrrr}
\toprule
Corpus & passages & GPU-hours & passages per GPU-hour \\
\midrule
MuSiQue & 11{,}656 & 12.38 & 941 \\
HotpotQA & 9{,}811 & 11.20 & 876 \\
2WikiMultihopQA & 6{,}119 & 7.14 & 857 \\
MultiHop-RAG (news) & 12{,}389 & 7.91 & 1{,}565 \\
QASC & 7{,}671 & 1.03 & 7{,}420 \\
\bottomrule
\end{tabular}
\end{table}

Table~\ref{tab:a-breakeven} sets this cost against the 30-passage reranker's cost per question.

\begin{table}[htbp]
\centering\footnotesize
\setlength{\tabcolsep}{4pt}
\caption{\textbf{When KNIT's total cost falls below the reranker's.} Prompt tokens and seconds per question, KNIT's call (ten passages) / the 30-passage reranker, both on two A40s at batch one; the GPU-seconds a question saves; and the break-even, the number of questions after which KNIT's total cost, the graph of Table~\ref{tab:a-cost} included, falls below the reranker's, also per passage. Seconds are those of the paper's own runs, generation only, averaged over the five pipelines. $^{\ast}$On 2WikiMultihopQA three of the reranker's five cells ran on four cards; the two that ran on two are moved to the corpus's mean prompt tokens along the linear fit of seconds to prompt tokens over 48 measured cells. A separate timing of 200 MuSiQue questions (PropRAG and Dense) on two A40s gave 4.14 / 7.05. On PropRAG on Wikipedia the graph exists already.}
\label{tab:a-breakeven}
\begin{tabular}{lccccc}
\toprule
Corpus & tokens & seconds & GPU-s saved & break-even & per passage \\
\midrule
MuSiQue & 1{,}827 / 4{,}940 & 3.89 / 6.89 & 6.00 & 7{,}423 & 0.64 \\
2WikiMultihopQA & 2{,}224 / 5{,}761 & 4.20 / 7.60$^{\ast}$ & 6.80 & 3{,}778 & 0.62 \\
HotpotQA & 1{,}771 / 5{,}121 & 3.81 / 6.93 & 6.22 & 6{,}479 & 0.66 \\
MultiHop-RAG (news) & 1{,}922 / 5{,}240 & 3.96 / 7.22 & 6.53 & 4{,}360 & 0.35 \\
QASC & 476 / 1{,}120 & 2.84 / 3.66 & 1.63 & 2{,}271 & 0.30 \\
\bottomrule
\end{tabular}
\end{table}

QASC was drawn from a collection of 17 million sentences. At QASC's break-even of 0.30 questions per passage, that collection would need, by extrapolation, about 5 million questions before KNIT's total cost, its graph included, fell below the reranker's. For a given number of questions, the break-even per passage thus bounds the corpus size at which KNIT costs less than the reranker. An exploratory comparison, defined after the shortlist results were read, measures the same costs at the shortlist length that closes the reranker's lead on each corpus where the reranker led (Appendix~\ref{app:listwise}). At that length, the measured times give 2.9 to 4.8 GPU-seconds saved per question. The break-even is then 0.48 to 1.46 questions per passage.

Table~\ref{tab:a-rules} removes the rules and the terms on all 25 pairs. The second search route helps PropRAG only: on MuSiQue, removing it lowers PropRAG's graph stage alone by 2.0 points (exact $p = 0.0029$), and on news by 0.7 points (exact $p = 0.02$). Without the route, PropRAG's gain over its Top-5 on MuSiQue falls to $+1.4$, not significant (exact $p = 0.21$). The second route is the seeding chosen at the last stage of the search of Appendix~\ref{app:selection}. On the transfer corpora the route raises no five-pipeline mean significantly, and removing it raises those of 2WikiMultihopQA and HotpotQA, by 0.9 to 3.1 points on each of their four pipelines other than PropRAG. Removing the near-duplicate rule raises QASC's five-pipeline mean by 0.39 points. Neither the second route nor the near-duplicate rule raises any corpus's five-pipeline mean significantly, so both rules are optional, the route at a cost to PropRAG. Table~\ref{tab:a-constants} marks both as optional, and every result in this paper outside Table~\ref{tab:a-rules} and the run below keeps both rules, so that all of them come from the one frozen configuration.

The rows of Table~\ref{tab:a-rules} measure the graph stage alone, so arm (h), which removes both rules, also selected ten passages for the reading stage's call, as in KNIT, on all 25 pairs. This run is exploratory, defined after row (h) was read. When a question's ten passages under (h) equal KNIT's ten, the question keeps KNIT's five. As a check that the call is deterministic, 50 such questions per pair were sent to it again and returned the same five in the same order (1,250 of 1,250). In five-pipeline means, arm (h) with the call minus KNIT is $+0.10$ \ci{-0.40}{+0.60} on MuSiQue, $+0.18$ \ci{+0.00}{+0.38} on 2WikiMultihopQA and $+0.14$ \ci{-0.02}{+0.32} on HotpotQA. On news it is $-0.02$ \ci{-0.15}{+0.12}, and on QASC $+0.41$ \ci{+0.04}{+0.82}. Arm (h) with the call is never significantly below KNIT, on a corpus mean or on any of the 25 pairs, and is significantly above it on QASC and on 2WikiMultihopQA's MonoT5 ($+0.7$, exact $p = 0.016$). Its gain over each pipeline's Top-5 is significant on the same 23 of the 25 pairs as KNIT's. On MuSiQue, arm (h) with the call improves PropRAG over its Top-5 by $+4.6$ (exact $p = 0.00034$), against KNIT's $+4.2$. Without both rules, PropRAG's MuSiQue gain stays significant with the call, whereas for the graph stage alone it does not ($+1.4$, exact $p = 0.19$). With the call, both rules are therefore optional for KNIT itself.

\begin{table}[htbp]
\centering
\footnotesize
\setlength{\tabcolsep}{4pt}
\caption{\textbf{Removing rules and terms.} Five-pipeline mean per corpus: row (a) is the graph stage alone minus the Top-5, and rows (b) to (h) are each arm minus (a), in Chain@5 points with question-level cluster-bootstrap intervals; bold marks an interval that excludes zero. Row (h) is exploratory: it was designed after the other rows were read. Arm (e) removes the title bonus, near-duplicate rule, alias expansion and second route together.}
\label{tab:a-rules}
\begin{tabular}{llll}
\toprule
Contrast & MuSiQue & 2WikiMultihopQA & HotpotQA \\
\midrule
(a) full: gain over Top-5 & $\mathbf{+6.92}$ \ci{+5.86}{+8.00} & $\mathbf{+5.96}$ \ci{+5.10}{+6.86} & $\mathbf{+7.14}$ \ci{+6.10}{+8.20} \\
(b) no near-duplicate rule & $-0.12$ \ci{-0.40}{+0.16} & $+0.00$ \ci{+0.00}{+0.00} & $+0.00$ \ci{+0.00}{+0.00} \\
(c) no alias expansion & $\mathbf{-1.08}$ \ci{-1.88}{-0.30} & $-0.14$ \ci{-0.86}{+0.56} & $\mathbf{-3.46}$ \ci{-4.40}{-2.56} \\
(d) route 1 only & $-0.10$ \ci{-0.60}{+0.40} & $\mathbf{+1.32}$ \ci{+0.88}{+1.78} & $\mathbf{+1.48}$ \ci{+1.06}{+1.92} \\
(e) no rules, no title bonus & $\mathbf{-1.84}$ \ci{-2.78}{-0.92} & $-0.62$ \ci{-1.46}{+0.20} & $\mathbf{-4.70}$ \ci{-5.72}{-3.70} \\
(f) $\gamma{=}0$ & $\mathbf{-6.00}$ \ci{-6.96}{-5.04} & $\mathbf{-5.26}$ \ci{-6.16}{-4.40} & $\mathbf{-3.58}$ \ci{-4.60}{-2.58} \\
(g) $\beta{=}0$ & $\mathbf{-1.22}$ \ci{-1.72}{-0.74} & $\mathbf{-0.46}$ \ci{-0.78}{-0.16} & $\mathbf{-2.10}$ \ci{-2.60}{-1.62} \\
(h) no near-duplicate rule, route 1 only & $-0.34$ \ci{-0.90}{+0.20} & $\mathbf{+1.32}$ \ci{+0.88}{+1.78} & $\mathbf{+1.48}$ \ci{+1.06}{+1.92} \\
\bottomrule
\end{tabular}
\smallskip

\begin{tabular}{lll}
\toprule
Contrast & MultiHop-RAG news & QASC \\
\midrule
(a) full: gain over Top-5 & $\mathbf{+0.76}$ \ci{+0.28}{+1.25} & $\mathbf{+2.70}$ \ci{+1.68}{+3.76} \\
(b) no near-duplicate rule & $-0.02$ \ci{-0.05}{+0.00} & $\mathbf{+0.39}$ \ci{+0.11}{+0.76} \\
(c) no alias expansion & $+0.13$ \ci{-0.23}{+0.50} & $\mathbf{-1.75}$ \ci{-2.61}{-0.91} \\
(d) route 1 only & $-0.07$ \ci{-0.30}{+0.16} & $+0.24$ \ci{-0.04}{+0.52} \\
(e) no rules, no title bonus & $+0.29$ \ci{-0.10}{+0.68} & $\mathbf{-1.12}$ \ci{-2.01}{-0.26} \\
(f) $\gamma{=}0$ & $\mathbf{+2.30}$ \ci{+1.81}{+2.79} & $\mathbf{-1.77}$ \ci{-2.81}{-0.76} \\
(g) $\beta{=}0$ & $\mathbf{-3.70}$ \ci{-4.20}{-3.21} & $\mathbf{-0.95}$ \ci{-1.36}{-0.58} \\
(h) no near-duplicate rule, route 1 only & $-0.09$ \ci{-0.32}{+0.14} & $\mathbf{+0.65}$ \ci{+0.24}{+1.10} \\
\bottomrule
\end{tabular}
\end{table}

\section{The worked instance}
\label{app:instance}

\begin{figure}[htbp]
\centering
\includegraphics[width=0.5\textwidth]{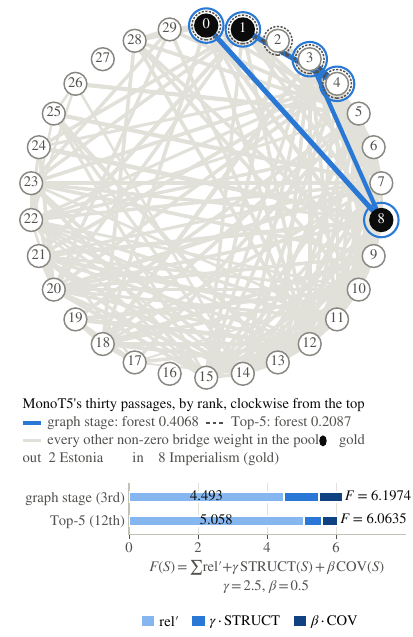}
\caption{\textbf{One question, two sets.} MonoT5's thirty-passage pool for \emph{Where did the arguer that the
country in control of Estonia before the Germans had become an imperialist power declare he would intervene in
the Korean conflict?}, picked by a hashed rule (\emph{How the instance was chosen}, below): chords are
the 165 non-zero bridge weights, Top-5's own five (ranks 0--4) and the graph stage's five (0, 1, 3, 4, 8) with their maximum
spanning forests, gold filled. The graph stage gives up $0.56$ of relevance for $+0.50$ in the connection term and
$+0.20$ in the coverage term, $F = 6.197$ against $6.064$, third of 142{,}506 subsets where the Top-5
ranks 12th, and completes the chain: the gold at rank 8 is a passage the pipeline buried under three further passages
titled \emph{Estonia}. (MonoT5: NV-Embed-v2's top 50 reranked by monoT5; MuSiQue.)}
\label{fig:instance}
\end{figure}

\begin{figure}[htbp]
\centering
\scalebox{0.99}{\definecolor{knitblue}{HTML}{2A78D6}%
\definecolor{knitviolet}{HTML}{4A3AA7}%
\definecolor{knitink2}{HTML}{52514E}%
\definecolor{knitmuted}{HTML}{898781}%
\definecolor{knitaxis}{HTML}{C3C2B7}%
\tikzset{
  knitfig/.style={x=1cm, y=1cm,
    font=\rmfamily\fontsize{7}{8.2}\selectfont,
    every node/.append style={inner sep=0pt, outer sep=0pt, text=knitink2}},
  panel/.style={rounded corners=3pt, line width=0.4pt},
  head/.style={font=\rmfamily\bfseries\fontsize{8}{9.2}\selectfont, text=knitink2},
  lab/.style={font=\rmfamily\fontsize{7}{8.2}\selectfont, text=knitink2},
  note/.style={font=\rmfamily\fontsize{7}{8.2}\selectfont, text=knitmuted},
  eqn/.style={font=\rmfamily\fontsize{7.5}{8.8}\selectfont, text=knitink2},
  box/.style={draw=knitmuted!70, line width=0.4pt, fill=white, rounded corners=1.4pt,
              align=center, inner sep=2.2pt},
  chip/.style={draw=#1, line width=0.4pt, fill=white, rounded corners=3pt,
               align=center, inner sep=2.0pt, font=\rmfamily\fontsize{7}{8.2}\selectfont},
  chip/.default=knitmuted!70,
  flow/.style={-{Stealth[length=3.2pt,width=2.6pt]}, line width=0.7pt, draw=knitink2,
               shorten <=1.5pt, shorten >=1.5pt},
  thinflow/.style={-{Stealth[length=2.8pt,width=2.3pt]}, line width=0.45pt, draw=knitmuted,
               shorten <=1.5pt, shorten >=1.5pt},
  vflow/.style={-{Stealth[length=3.0pt,width=2.4pt]}, line width=0.6pt, draw=knitviolet,
               shorten <=1.5pt, shorten >=1.5pt},
  gedge/.style={line width=0.35pt, draw=knitaxis},
  tedge/.style={line width=0.8pt, draw=knitblue},
  gnode/.style={circle, draw=knitmuted!80, line width=0.4pt, fill=white, inner sep=0pt,
                minimum size=0.30cm, font=\rmfamily\fontsize{7}{8.2}\selectfont, text=knitink2},
  snode/.style={circle, draw=knitblue, line width=0.5pt, fill=knitblue, inner sep=0pt,
                minimum size=0.30cm, font=\rmfamily\fontsize{7}{8.2}\selectfont, text=white},
  ocard/.style={draw=#1, line width=0.45pt, fill=white, rounded corners=0.8pt, inner sep=0pt,
                minimum width=0.29cm, minimum height=0.36cm,
                font=\rmfamily\fontsize{7}{8.2}\selectfont, text=knitink2},
  ocard/.default=knitmuted!80,
}%
\begin{tikzpicture}[knitfig]
\path (0,0.10) rectangle (13.96,4.66);                  %

\path[panel, fill=knitmuted!7,  draw=knitmuted!55] (0.04,1.30) rectangle (3.30,3.72);
\path[panel, fill=knitblue!6,   draw=knitblue!45]  (3.76,0.78) rectangle (9.16,3.72);
\path[panel, fill=knitviolet!6, draw=knitviolet!45](9.62,1.30) rectangle (13.92,3.72);
\node[head] at (1.67,3.50) {Retrieval pipeline};
\node[head, anchor=west] at (3.95,3.50) {Graph stage};
\node[head, anchor=west] at (9.85,3.50) {Reading stage};

\node[note, anchor=west] at (0.06,4.52) {one MuSiQue question,};
\node[note, anchor=west] at (0.06,4.30) {MonoT5's own top-30};

\node[box, minimum width=0.98cm, minimum height=0.30cm] (q) at (0.58,3.10) {question};
\node[box, minimum width=1.74cm, minimum height=0.30cm] (h) at (2.18,3.10) {published pipeline};
\draw[flow] (q) -- (h);
\draw[flow] (2.18,2.95) -- (2.18,2.76);
\path[fill=white, draw=knitmuted!60, line width=0.4pt, rounded corners=1.2pt] (1.00,2.28) rectangle (2.68,2.70);
\path[fill=white, draw=knitmuted!60, line width=0.4pt, rounded corners=1.2pt] (0.93,2.19) rectangle (2.61,2.61);
\path[fill=white, draw=knitmuted!70, line width=0.4pt, rounded corners=1.2pt] (0.86,2.10) rectangle (2.54,2.52);
\foreach \y in {2.41,2.32,2.23} \draw[line width=0.3pt, draw=knitaxis] (0.97,\y) -- (2.28,\y);
\node[lab] at (1.67,1.88) {pool, $N = 30$};
\node[note] at (1.67,1.64) {ranks 0--29, by pipeline score};
\draw[flow] (2.72,2.22) -- (3.86,2.22);

\draw[thinflow] (2.72,2.56) .. controls (3.44,2.56) and (3.44,4.16) .. (3.70,4.16);
\node[box, minimum width=1.50cm, minimum height=0.44cm] (cut) at (4.46,4.16) {top-$k$ truncation\\Top-5, $k = 5$};

\draw[thinflow] (5.23,4.16) -- (11.98,4.16);
\node[note] at (9.40,4.46) {reads one query--passage pair at a time};

\draw[gedge] (4.55,3.08) -- (5.45,2.55);                       %
\draw[gedge] (4.55,3.08) -- (6.45,2.52);                       %
\draw[gedge] (4.80,1.92) -- (6.45,2.52);                       %
\draw[tedge] (4.55,3.08) -- (4.80,1.92);                       %
\draw[tedge] (4.80,1.92) -- (5.45,2.55);                       %
\draw[tedge] (5.45,2.55) -- (6.45,2.52);                       %
\draw[tedge] (6.45,2.52) -- (6.78,2.99);                       %
\node[gnode] at (4.15,2.45) {2};
\node[snode] at (4.55,3.08) {1};
\node[snode] at (4.80,1.92) {4};
\node[snode] at (5.45,2.55) {3};
\node[snode] at (6.45,2.52) {8};
\node[snode] at (6.78,2.99) {0};
\foreach \p in {(4.55,3.08),(6.45,2.52),(6.78,2.99)}
  \fill[knitink2] \p ++(0.115,0.115) circle (0.042);
\node[note, anchor=west] at (3.95,1.56) {proposition graph over the pool, 6 of its 30 drawn};
\node[note, anchor=west] at (3.95,1.34) {an edge is a shared entity; $\bullet$ gold};
\node[chip=knitblue!55, anchor=west] at (3.95,1.00) {training-free, model-free at selection};

\node[note] at (7.98,3.26) {graph stage fills ten};
\foreach \r/\i in {0/0,1/1,2/2,3/3,4/4}
  \node[ocard] at ({7.20+0.34*\i},2.86) {\r};
\foreach \r/\i in {5/0,6/1,7/2,8/3,9/4}
  \node[ocard] at ({7.20+0.34*\i},2.40) {\r};
\foreach \p in {(7.30,2.99),(7.64,2.99),(8.32,2.53)} \fill[knitink2] \p circle (0.042);

\path[fill=white, draw=knitviolet!60, line width=0.45pt, rounded corners=1.6pt]
      (9.88,2.36) rectangle (11.46,3.02);
\path[fill=white, draw=knitink2, line width=0.35pt] (10.02,2.51) rectangle (10.26,2.87);
\foreach \y in {2.79,2.71,2.63} \draw[line width=0.3pt, draw=knitaxis] (10.06,\y) -- (10.22,\y);
\node[lab, anchor=west, font=\rmfamily\fontsize{8}{9.2}\selectfont] at (10.36,2.80) {LLM};
\node[note, anchor=west] at (10.36,2.56) {one call};
\node[chip=knitviolet!55, anchor=west] at (9.85,1.90) {one LLM call per question};
\node[note, anchor=west] at (9.85,1.53) {reads ten passages, not thirty};
\draw[flow] (8.72,2.42) -- (9.86,2.62);
\draw[vflow] (11.48,2.70) -- (12.00,2.70);

\foreach \r/\i in {0/0,1/1,2/2,3/3,4/4}
  \node[ocard] at ({12.20+0.34*\i},4.18) {\r};
\foreach \i in {0,1} \fill[knitink2] ({12.30+0.34*\i},4.31) circle (0.042);
\node[lab] at (12.88,4.52) {Chain@5 $= 0$};

\foreach \r/\i in {0/0,1/1,4/2,7/3,8/4}
  \node[ocard=knitviolet!70] at ({12.20+0.34*\i},2.70) {\r};
\foreach \i in {0,1,4} \fill[knitink2] ({12.30+0.34*\i},2.83) circle (0.042);
\node[lab] at (12.80,3.10) {KNIT: Chain@5 $= 1$};
\draw[vflow] (12.88,2.48) -- (12.88,2.30);
\node[note] at (12.88,2.18) {to the reader};

\node[eqn, anchor=west] (eqa) at (3.26,0.54) {$F(S)=\textstyle\sum_{p \in S}\mathrm{rel}'(p)$};
\node[eqn, anchor=west] (eqb) at (eqa.east) {$\;+\;\gamma\,\mathrm{STRUCT}(S)$};
\node[eqn, anchor=west] (eqc) at (eqb.east) {$\;+\;\beta\,\mathrm{COV}(S)$};
\node[note, anchor=north] at (eqa.south) {relevance from the pipeline};
\node[note, anchor=north] at (eqb.south) {connection};
\node[note, anchor=north] at (eqc.south) {coverage of the question};

\end{tikzpicture}}
\caption{\small\textbf{The same instance as a flow.} The Top-5 scores each query--passage pair alone and keeps the five best; here it misses a gold passage, so the chain is incomplete: Chain@5 is 0. The graph stage reads the edges of a proposition graph over the same pool and fills connected passages that cover the question; its own five already complete the chain. For the reading stage it fills ten, and one LLM call keeps five of them, again a complete chain.}
\label{fig:instance-flow}
\end{figure}
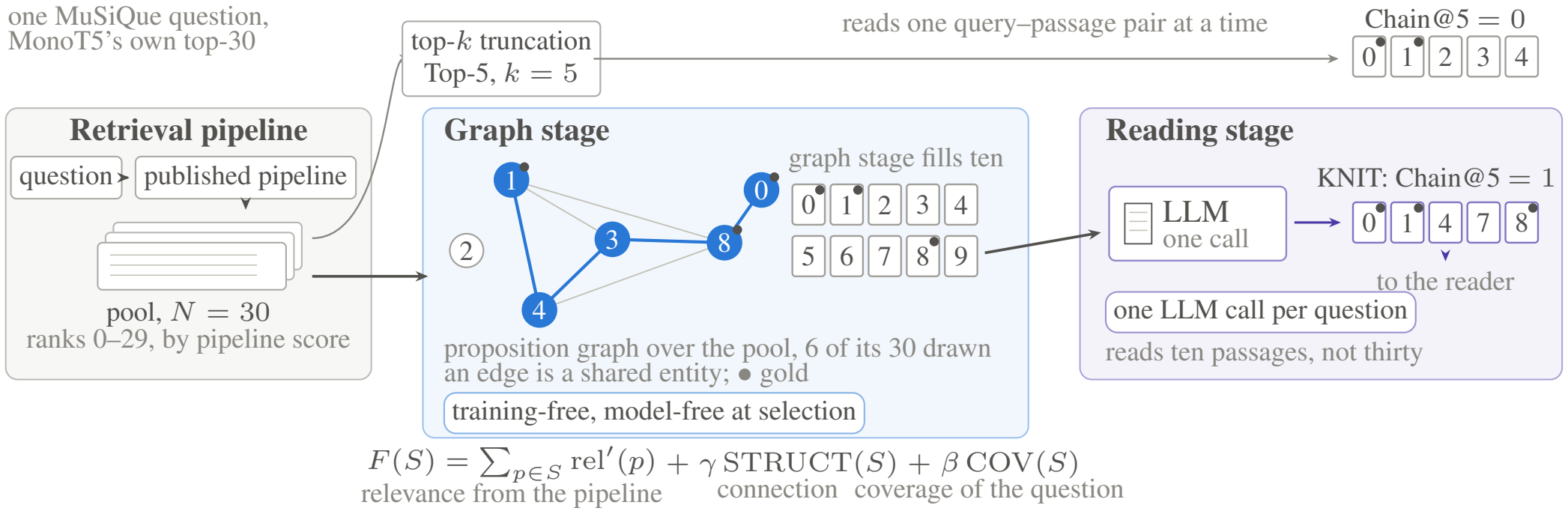

Figure~\ref{fig:instance} draws one MuSiQue question on MonoT5's top-30 pool, Table~\ref{tab:c-instance} lists the two selections passage by passage, and Figure~\ref{fig:instance-flow} follows the same question through both selectors as a compact flow.

\begin{table}[htbp]
\centering
\scriptsize
\caption{On this question the Top-5 spends three of its five slots on further passages titled \emph{Estonia},
repeating a hop the gold at rank 1 already covers, while the graph stage gives one of them up and reaches rank 8
for the passage that closes the remaining hop and completes the chain; that single swap is the whole of the
difference (one MuSiQue question, MonoT5's own top-30, chunk-exact Chain@5). \textsc{g} marks gold; \emph{rank} is position in the pipeline's own pool; $\mathrm{rel}'$ is the
objective's relevance term, the min--max normalised pipeline score plus $\lambda = 0.2$ for a title the
question names, which is why rank 1 outscores rank 0 here.}
\label{tab:c-instance}
\begin{tabular}{clrr@{\hskip 2em}lrr}
\toprule
& \multicolumn{3}{c}{The pipeline's Top-5 (Chain@5 $=0$)} & \multicolumn{3}{c}{The graph stage's five (Chain@5 $=1$)} \\
\cmidrule(r){2-4}\cmidrule(l){5-7}
& chunk & rank & $\mathrm{rel}'$ & chunk & rank & $\mathrm{rel}'$ \\
\midrule
1 & \emph{Korean War} \textsc{g} & 0 & 1.0000 & \emph{Korean War} \textsc{g}  & 0 & 1.0000 \\
2 & \emph{Estonia} \textsc{g}    & 1 & 1.1488 & \emph{Estonia} \textsc{g}     & 1 & 1.1488 \\
3 & \emph{Estonia}               & 2 & 1.1313 & \emph{Estonia}                & 3 & 0.8920 \\
4 & \emph{Estonia}               & 3 & 0.8920 & \emph{Estonia}                & 4 & 0.8860 \\
5 & \emph{Estonia}               & 4 & 0.8860 & \emph{Imperialism} \textsc{g} & 8 & 0.5665 \\
\bottomrule
\end{tabular}
\end{table}

\paragraph{How the instance was chosen.} By a hashed rule: the pipeline is the published pipeline whose bare Top-5 Chain@5 on the 500-question holdout is the median of the five; the candidates are the holdout questions the frozen graph stage completes and the pipeline's own Top-5 does not, ordered by the pool position of the deepest gold chunk the pipeline retrieved; the instance is that list's upper median.

\section{Theorem 1 and the two-pool measurement}
\label{app:theorem}

Fix a query $q$ and a finite universe $U$ of passages. A \textbf{$k$-selection rule} $\sigma$
assigns to every pool $C \subseteq U$ with $|C| \geq k$ a $k$-subset $\sigma(C) \subseteq C$. Say
$\sigma$ is \textbf{pool-blind-rationalisable} if there is a score $s : U \to \mathbb{R}$ and a
fixed strict total order $\prec$ on $U$, neither depending on $C$, such that $\sigma(C)$ is the $k$
members of $C$ with the largest $s$, ties by $\prec$, for every $C$. Define the \textbf{revealed
relation} $p \triangleright p'$ iff some pool $C$ has $p \in \sigma(C)$ and $p' \in C \setminus \sigma(C)$.

\paragraph{Theorem 1.} \emph{$\sigma$ is pool-blind-rationalisable if and only if $\triangleright$ is
acyclic.} \emph{Proof.} ($\Rightarrow$) If $p \triangleright p'$ through $C$ then $s(p) > s(p')$, or
$s(p) = s(p')$ and $p \prec p'$; so $\triangleright$ is contained in the strict total order ``larger $s$, then
earlier in $\prec$'', hence acyclic. ($\Leftarrow$) If $\triangleright$ is acyclic its transitive closure is a
strict partial order; let $\succ$ be a linear extension. For a pool $C$, any $p \in \sigma(C)$ and
$p' \in C \setminus \sigma(C)$ satisfy $p \triangleright p'$ and so $p \succ p'$, so every chosen member
precedes every one not chosen and $\sigma(C)$ is the top-$k$ of $C$ under $\succ$. Take $s(p)$ to be
$p$'s position from the bottom of $\succ$ and $\prec$ to be $\succ$ itself; $s$ has no ties, so $\prec$ is never used. $\square$

\paragraph{Corollary 1 (two nested pools).} \emph{For pools $A \subset B$, the relation revealed by
$\sigma(A)$ and $\sigma(B)$ has a cycle iff there exist $p \in \sigma(A) \setminus \sigma(B)$ and
$p' \in \sigma(B) \setminus \sigma(A)$ with $p' \in A$.} \emph{Proof.} Every edge comes from one of
the two pools and two consecutive edges from the same pool would need a passage both chosen and
not chosen there, so a cycle alternates pools and has even length. Taking an edge from $A$ and the
next from $B$: $p \in \sigma(A)$ and $p' \in A \setminus \sigma(A)$, $p' \in \sigma(B)$, and the
passage after it is not chosen in $B$; continuing round, the edge that closes the cycle comes from $B$
and points at $p$, so $p$ is not chosen in $B$: $p \in \sigma(A)\setminus\sigma(B)$ and
$p' \in \sigma(B)\setminus\sigma(A)$ with $p' \in A$, the stated pair. The converse is the 2-cycle $p \triangleright p'$ via $A$
and $p' \triangleright p$ via $B$. $\square$

\paragraph{Corollary 2 (what one pool cannot show).} \emph{With a single pool per query, $\triangleright$ is
acyclic for every $\sigma$.} With one pool $C$, the indicator score $s'(p) = \mathbf{1}[p \in \sigma(C)]$ rationalises $\sigma(C)$, so no cycle can appear. Pool dependence is invisible with one
pool and observable with two, and every cycle rate below is a lower bound. A deletion test of pool dependence, run on the graph stage's own selections, is in Appendix~\ref{app:deletion}.

\paragraph{Sources.} Theorem 1 is the characterisation, by \citet{chambers-yenmez-2018-responsive},
of $q$-responsive choice by $q$-acceptance (their $q$ a quota, set here to $k$) and an acyclic revealed relation, on the
pools of size at least $k$ and with the rationalising order written as a score and a fixed
tie-break. The proof here is theirs: the same transitive closure and the same linear extension. The
fixed-cardinality statement appears first in \citet{eliaz-richter-rubinstein-2011-finalists}, under
Sen's $\alpha$~\citep{sen-1971-choice} and a second axiom on the full power set. What is not in those sources is Corollaries 1 and 2,
statements about what two nested pools and one pool can witness, and the retrieval reading: the
scorers that read $(q,p)$ alone under a pool-independent tie-break (BM25, any dense encoder, any
pointwise cross-encoder, any pointwise LLM judge) are pool-blind-rationalisable, so their selections
are consistent across pool depths.

In the body's terms, a pool-blind score is a fixed per-passage score, and the swap of Section~\ref{sec:levels} is the 2-cycle of Corollary~1. The top-50 pool's first thirty rows equal the top-30 pool on $100.0\%$ of questions on every
pipeline, so the two are nested and Corollary~1 applies as stated. Table~\ref{tab:twopool} gives the cycle rate each pipeline's two pools reveal, with the two controls.

\begin{table}[htbp]
\centering
\scriptsize
\setlength{\tabcolsep}{4pt}
\caption{The graph stage's selections are provably not the top-$k$ of any pool-independent
per-passage score on 13.3 to 22.0\% of questions. The pipeline's own Top-5 cycles on no question, by construction, and our cohesion operator cycles on 9.0 to 17.4\%, read at the shallower
top-20-against-top-30 pair only. The pipelines are ordered but not separated: every pipeline's interval overlaps at least one other's: BM25's overlaps MonoT5's, and
MonoT5's overlaps the other three. ``differs'' counts questions whose five change at all, and
``consistent'' those whose new members at $N = 50$ all come from ranks 30--49, which a pool-blind
scorer could have produced. Reading fifty rather than thirty moves the frozen graph stage's own
Chain@5 by $-0.8$ to $+1.7$ points, two of five significantly upward (BM25 $+1.30$, MonoT5
$+1.70$). (MuSiQue, $n = 1{,}000$, frozen configuration at $N = 30$ against the same configuration
at $N = 50$.)}
\label{tab:twopool}
\setlength{\tabcolsep}{3pt}
\begin{tabular}{lrrlrr}
\toprule
Pipeline & differs & \textbf{cycle rate} & 95\% CI & consistent & Chain@5 $30 \rightarrow 50$ \\
\midrule
BM25 & 27.4\% & \textbf{22.0\%} (220) & [19.47, 24.70] & 5.4\% & 16.3 $\rightarrow$ 17.6 \\
Hybrid & 14.5\% & \textbf{13.3\%} (133) & [11.26, 15.56] & 1.2\% & 29.1 $\rightarrow$ 29.1 \\
MonoT5 & 21.6\% & \textbf{17.4\%} (174) & [15.10, 19.89] & 4.2\% & 34.2 $\rightarrow$ 35.9 \\
Dense & 17.3\% & \textbf{13.8\%} (138) & [11.72, 16.09] & 3.5\% & 45.7 $\rightarrow$ 45.8 \\
PropRAG & 23.3\% & \textbf{15.6\%} (156) & [13.40, 18.00] & 7.7\% & 57.3 $\rightarrow$ 56.5 \\
\midrule
\multicolumn{6}{l}{\emph{Controls}} \\
the pipeline's own Top-5 & 0.0\% & \textbf{0.0\%} & --- & --- & unchanged on 1{,}000/1{,}000 \\
cohesion, $c \in \{0.1, 0.3, 0.5, 0.7, 0.9\}$, 20 vs.\ 30 & --- & \multicolumn{4}{l}{cycle rate \textbf{16.2\% / 17.4\% / 15.2\% / 12.3\% / 9.0\%} in that order (Hybrid)} \\
\bottomrule
\end{tabular}
\end{table}

The
cohesion control cycles less at the relevance-heavy end of its constant ($9.0\%$ at $c = 0.9$
against $16.2\%$ at $c = 0.1$, non-monotone between), the direction expected as the operator approaches a pool-independent score, so a positive rate is a property of reading the pool rather than an artefact of the instrument. Three properties of the graph stage can make it swap: its connection and coverage terms score passages together, each of its terms is normalised within the pool (Appendix~\ref{app:impl}), and its seed-path search stops at a fixed number of node sets (Table~\ref{tab:a-constants}). The two-pool measurement does not separate them; the deletion test of Appendix~\ref{app:deletion} ties the set-level effect to the connection term.

\section{Released plug-ins and rerankers at the top-$k$ truncation}
\label{app:plugins}

The released checkpoints are \texttt{naver/provence-reranker-debertav3-v1} and
\texttt{webis/set-encoder-large}. The two released plug-ins were installed at the frozen graph stage's own position, replacing the Top-5 of a 30-wide pool and changing nothing else, on all five pipelines (the plug-ins' analysis file pools the four other than MonoT5), at
$n = 1{,}000$, against the same chunk-exact gold and under that file's rules. Set-Encoder, the
set-aware cross-encoder~\citep{schlatt-2025-set-encoder}, is stochastic and ran eleven seeded draws;
Provence, the context-pruning head~\citep{chirkova-2025-provence}, is deterministic and ran once.

\paragraph{The calibration each model carries.} Three released rerankers are installed as
selectors. bge-reranker-v2-m3 is \emph{calibrated}: it reproduces its two published BEIR numbers
within the tolerance of Appendix~\ref{app:comparators}, but its bare first stage also falls within
that tolerance on both, so this check does not separate the reranker from its first stage. RankZephyr-7B~\citep{pradeep-2023-rankzephyr} is calibrated on the TREC 2019 Deep Learning passage track (DL19) within a
tolerance its first stage also meets. Qwen3-Reranker-0.6B publishes no per-dataset number and is not
calibrated. Provence and Set-Encoder were reproduced against their own published numbers; what that
check can and cannot detect for them is in Appendix~\ref{app:comparators}.

\paragraph{Two installation designs.} Both designs are read at the frozen configuration's 30-wide
pools, the depth of Table~\ref{tab:levelreset}. Write $s_{\mathrm{comp}}$ for the component's own score of a
passage. Under design~A the component is a \emph{modifier} that keeps the pipeline's own scores: the five
passages it selects are the top five of
$\mathrm{minmax}(\text{relevance}) + w\,\mathrm{minmax}(s_{\mathrm{comp}})$ at $w = 1$,
the weight the objective gives its own relevance term. Under
design~B it \emph{replaces the truncation}: the five it selects are the top five of $s_{\mathrm{comp}}$ alone.
Choosing $w$ per pipeline on the tuning half instead
would set it to $0$ on PropRAG for both components and to $0.5$ and $0$ on Dense: at $w = 1$
the two strong pipelines give the component more weight than their own tuning would. Neither design
measures a component that retrieves for itself: in both, the pipeline decides which thirty of the
11{,}656 passages are in the pool.

Per pipeline (Table~\ref{tab:d-pipelines}) the modifier recovers $52$
to $86\%$ of the drop the replacement costs the two strong pipelines.

\begin{table}[htbp]
\centering
\scriptsize
\setlength{\tabcolsep}{4pt}
\caption{\textbf{The two installation designs, per pipeline.} Each component against the pipeline's
own Top-5, in Chain@5 points, with the exact two-sided McNemar test and Tango's score interval (MuSiQue, $n = 1{,}000$ questions per pipeline, 30-wide pools to $k = 5$).
Set-Encoder is read at the median of its eleven draws in each design.}
\label{tab:d-pipelines}
\begin{tabular}{lrlll}
\toprule
Pipeline & own Top-5 & Component & A, modifier & B, replacement \\
\midrule
BM25 & 10.30 & Provence & $+8.20$ [$+6.63$, $+10.08$] & $+9.70$ [$+7.81$, $+11.83$] \\
 & & Set-Encoder & $+6.70$ [$+5.24$, $+8.46$] & $+8.90$ [$+7.05$, $+10.98$] \\
\addlinespace
Hybrid & 20.70 & Provence & $+3.40$ [$+1.79$, $+5.15$] & $+6.20$ [$+3.94$, $+8.56$] \\
 & & Set-Encoder & $+2.70$ [$+0.98$, $+4.51$] & $+2.60$ [$+0.35$, $+4.89$] \\
\addlinespace
MonoT5 & 24.90 & Provence & $+2.60$ [$+1.06$, $+4.26$] & $+1.10$ [$-1.10$, $+3.33$] \\
 & & Set-Encoder & $+0.40$ [$-1.10$, $+1.92$] & $-0.60$ [$-2.62$, $+1.40$] \\
\addlinespace
Dense & 38.20 & Provence & $-1.50$ [$-3.40$, $+0.36$] & $-10.90$ [$-13.65$, $-8.24$] \\
 & & Set-Encoder & $-3.40$ [$-5.29$, $-1.62$] & $-13.90$ [$-16.55$, $-11.39$] \\
\addlinespace
PropRAG & 53.90 & Provence & $-11.00$ [$-13.56$, $-8.57$] & $-25.20$ [$-28.31$, $-22.17$] \\
 & & Set-Encoder & $-14.00$ [$-16.60$, $-11.56$] & $-29.20$ [$-32.29$, $-26.20$] \\
\bottomrule
\end{tabular}
\end{table}

\begin{figure}[t]
\centering
\includegraphics[width=\textwidth]{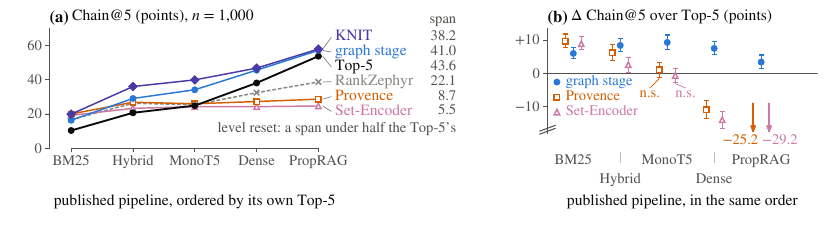}
\caption{\small\textbf{The plug-ins flatten the pipelines; KNIT tracks them.} MuSiQue. The two plug-ins return about the same Chain@5 whatever pipeline feeds them (\emph{level reset}); the graph stage and KNIT track the pipeline and sit above it. (a) Chain@5 on the five published pipelines, ordered by their own Top-5, with each series' span, its highest minus lowest value, at the right. The plug-ins and RankZephyr run as released and Set-Encoder at the median of eleven draws. The rerankers not drawn, bge and Qwen3, also reset the level. (b) Gain over the Top-5; n.s.\ marks a gain that is not significant, and PropRAG's two arrowed values lie below the axis. Values and spans are in Table~\ref{tab:levelreset}, the plug-ins' intervals in this appendix, the graph stage's gains in Appendix~\ref{app:selection}.}
\label{fig:reset}
\end{figure}

Table~\ref{tab:levelreset} gathers the levels behind Figure~\ref{fig:reset}: every component at the frozen depth, its span across the five pipelines, and whether it resets the level.

\begin{table}[!htbp]
\centering
\small
\setlength{\tabcolsep}{4pt}
\caption{\small\textbf{Level reset, the numbers behind Figure~\ref{fig:reset}.} Absolute Chain@5 of each component installed in place of the ranking on the five MuSiQue pipelines, ordered by the pipelines' own Top-5 ($n = 1{,}000$; the two plug-ins and the three rerankers as released, at the frozen pool depth of 30, Set-Encoder at the median of its eleven seeded draws), then the reading stage's own 32B model handed the pipeline's top 30 in one call (Section~\ref{sec:reversal}), then the graph stage and KNIT. \emph{Span} is the range across the five pipelines; a component \emph{resets the level} when its span is under half the Top-5's 43.6. Appendices~\ref{app:plugins} and~\ref{app:listwise} give every interval.}
\label{tab:levelreset}
\begin{tabular}{l rrrrr r l}
\toprule
Component & BM25 & Hybrid & MonoT5 & Dense & PropRAG & span & resets? \\
\midrule
the pipeline's own Top-5 & 10.3 & 20.7 & 24.9 & 38.2 & 53.9 & 43.6 & --- \\
\midrule
Provence & 20.0 & 26.9 & 26.0 & 27.3 & 28.7 & 8.7 & resets \\
Set-Encoder, median draw & 19.2 & 23.3 & 24.3 & 24.3 & 24.7 & 5.5 & resets \\
bge-reranker-v2-m3 & 21.2 & 33.5 & 31.3 & 33.0 & 34.4 & 13.2 & resets \\
Qwen3-Reranker-0.6B & 20.8 & 30.2 & 29.8 & 30.3 & 31.7 & 10.9 & resets \\
RankZephyr-7B & 16.7 & 26.3 & 25.4 & 32.5 & 38.8 & 22.1 & no \\
the 32B judge, top 30 in one call & 21.8 & 40.4 & 40.5 & 43.2 & 49.0 & 27.2 & no \\
\midrule
graph stage alone & 16.3 & 29.1 & 34.2 & 45.7 & 57.3 & 41.0 & no \\
KNIT & 19.9 & 36.1 & 40.0 & 46.9 & 58.1 & 38.2 & no \\
\bottomrule
\end{tabular}
\end{table}

\begin{figure}[h]
\centering
\includegraphics[width=\textwidth]{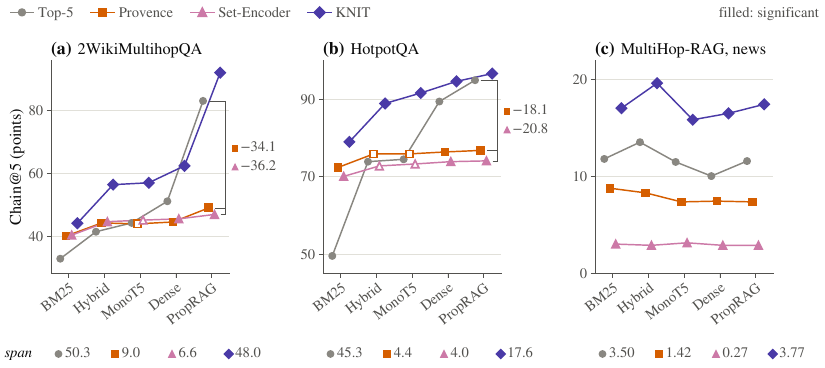}
\caption{\small\textbf{Level reset on the held-out Wikipedia corpora and on news.} Absolute Chain@5 of each pipeline's own Top-5 (the reference), of the two released plug-ins installed in place of its ranking at depth 30 (Set-Encoder at the median of its eleven draws) and of KNIT on the same pool, pipelines in their MuSiQue order ($n = 1{,}000$ on each Wikipedia corpus, $2{,}255$ on news); a filled mark's paired difference from the Top-5 is significant. Under each panel is each series' span over the five pipelines, the largest minus the smallest Chain@5: a component that returns the same level whatever pipeline feeds it has a small span, one that tracks the pipeline keeps the pipelines' own. The bracket at PropRAG gives each plug-in's paired difference from the Top-5 there. QASC, where neither plug-in resets the level, is in Table~\ref{tab:d-plugins-qasc}.}
\label{fig:app-plugins-xc}
\end{figure}

\paragraph{The two plug-ins on the other corpora.} Figure~\ref{fig:app-plugins-xc} and Table~\ref{tab:d-plugins-qasc} install both
plug-ins in place of the ranking (design~B, the design of Figure~\ref{fig:reset}) on the corpora held
out of every choice: 2WikiMultihopQA, HotpotQA, news and QASC, on all five pipelines. Nothing was tuned on them: the checkpoints, the pool depth
of 30 and the rule for reading the results are MuSiQue's. Level reset recurs on the Wikipedia corpora and news. The differences between a plug-in and KNIT are compared by their levels and were not tested as paired contrasts. Before these cells were seen, the rule for this comparison named one outcome as adverse to KNIT: a corpus on which the released components raise pipelines and lower none. That outcome appeared, on QASC. Every pipeline's own Top-5 on
QASC is below the plug-ins' level, which is the case in which, by the reading of
Section~\ref{sec:reversal}, a component helps.

\begin{table}[htbp]
\centering
\scriptsize
\setlength{\tabcolsep}{3pt}
\renewcommand{\ci}[2]{{[$#1$, $#2$]}}
\caption{\small\textbf{Level reset does not appear on QASC.} Chain@5 of each pipeline's own Top-5, of the two plug-ins in place of its ranking at depth 30 (Set-Encoder at the median of eleven draws) and of KNIT; $\Delta$ is the paired difference from the Top-5, bold where it is significant. \emph{Span} is the largest minus the smallest level in a column. Levels differ by as little as 0.21 (Set-Encoder $33.15$ against KNIT $32.94$ on Dense).}
\label{tab:d-plugins-qasc}
\begin{tabular}{l r rl rl rl}
\toprule
Pipeline & Top-5 & Provence & $\Delta$ [95\% CI] & Set-Encoder & $\Delta$ [95\% CI] & KNIT & $\Delta$ \\
\midrule
BM25 & 13.71 & 23.11 & $\mathbf{+9.40}$ \ci{+7.40}{+11.63} & 22.35 & $\mathbf{+8.64}$ \ci{+6.65}{+10.85} & 20.95 & $\mathbf{+7.24}$ \\
Hybrid & 23.65 & 32.07 & $\mathbf{+8.42}$ \ci{+5.78}{+11.16} & 32.72 & $\mathbf{+9.07}$ \ci{+6.53}{+11.72} & 28.62 & $\mathbf{+4.97}$ \\
MonoT5 & 27.11 & 31.32 & $\mathbf{+4.21}$ \ci{+2.13}{+6.40} & 33.37 & $\mathbf{+6.26}$ \ci{+4.02}{+8.63} & 32.83 & $\mathbf{+5.72}$ \\
Dense & 31.75 & 32.18 & $+0.43$ \ci{-1.83}{+2.70} & 33.15 & $+1.40$ \ci{-0.76}{+3.60} & 32.94 & $+1.19$ \\
PropRAG & 27.97 & 30.67 & $+2.70$ \ci{-0.16}{+5.59} & 31.53 & $\mathbf{+3.56}$ \ci{+0.82}{+6.34} & 29.48 & $+1.51$ \\
\midrule
span & 18.04 & 9.07 & & 11.02 & & 11.99 & \\
\bottomrule
\end{tabular}
\end{table}

\paragraph{The rerankers at the frozen depth.} RankZephyr reads
thirty candidates through its published sliding window, two windows of twenty at a stride of ten
taken from the back of the list. Against each pipeline's own Top-5 at depth 30 it is significantly up on BM25 and Hybrid, not significantly different on MonoT5 and significantly down on Dense and on PropRAG, there by $15.1$ points: up on the weak pipelines and down on the strong, as the two pointwise rerankers are.

Whether a released component demotes the \emph{dependent} hop (the gold passage whose
sub-question refers to a previous answer) more than the hop-1 passage is left open:
of the four cells the analysis file counts (the two plug-ins on the two strong pipelines),
two sit above their own depth-matched null and two sit inside it. The analysis file also names a
Qwen3-Reranker-8B cell, which was not run.

\paragraph{Inference cost at the same position.} On one CPU, each arm in one process with threads
unpinned and no GPU on either side, the graph stage costs 11.9--31.0\,ms per question at the frozen
depth, against 4.636\,s and 5.272\,s for Set-Encoder on BM25's and PropRAG's pools, over
1{,}500 and 900 timed queries. The competitor is timed at its own best case, its model constructed
before the clock starts. The graph stage's timing excludes building the proposition graph, which is
done offline and is not priced here, so the comparison covers inference time only. Set-Encoder was timed on
20-passage pools; the comparisons above give it 30, and its released configuration scores 100.

\paragraph{Related methods not run.} The closest prior set
selector~\citep{lee-2025-setr} emits an adaptive-size subset rather than a fixed five, so it has no
comparable operating point at this budget. A released
utility-based selector~\citep{zhang-2025-utilityqwen} states no licence in either its repository or its model card, so we did not run it.
SetCE~\citep{setce-2026}, OptiSet~\citep{optiset-2026} and
DPS~\citep{dps-2025} emit a query-dependent variable-size set, and IRCoT~\citep{trivedi-2023-ircot}
accumulates passages across an iterative retrieval loop rather than reading a fixed pool, so none of
the four has a fixed-five operating point to compare against; AdaGReS~\citep{adagres-2025} ships an
open implementation whose only fixed-count path scores relevance alone, its redundancy term switched off, so its contribution has no fixed-count operating point. GeoRAG~\citep{georag-2026}
releases no code for its sub-query generation and coverage pipeline. A sixth published pipeline is absent: HippoRAG~2~\citep{gutierrez-2025-hipporag2} on MuSiQue, whose runs in our environment did not reach retrieval.

\section{How the configuration was chosen}
\label{app:selection}

Two proposition graphs carry the search. \emph{Our graph}, which we extract at the 14B tier
(Appendix~\ref{app:impl}), is the one every number at the frozen configuration reads unless it names another;
PropRAG's numbers on the Wikipedia corpora read PropRAG's own graph. The \emph{reference graph} is a third-party released
index~\citep{xu-2026-evireform}, the reference against which the extractor tier was chosen.

Under an earlier configuration ($N = 20$, eight coverage slots), the gain on PropRAG was not significant. We then chose the configuration again, this time on the five published pipelines rather than on the
four, two of them in-house, that had chosen the earlier one (Appendix~\ref{app:signal}); we call this second choice
the \emph{re-freeze}. One part of it is not blind: we widened the grid in
light of an earlier value on PropRAG at depth 30, a Chain@5 of $56.8$ at $n = 1{,}000$, so PropRAG's
held-out half is part of the choice of $(\gamma, \beta, N)$, though no part of the choice of the slot rule.
The candidates are 130 cells on the reference graph, a union rather than a full factorial grid, built in
three stages: stage 1 crossed the pool depth $N$ with the slot rule, stage 2 crossed both with
$\gamma$ and $\beta$, and stage 3 varied the other constants of Table~\ref{tab:a-constants} (shape, seeding, $\lambda$,
the near-duplicate block, the path budget and $\delta$) around the cell the first two stages chose. The ranks below are those of
the 108 stage-1 and stage-2 cells, evaluated on our graph.

The selection rule is lexicographic rather than the best
mean. It ranks a cell by how many of the five pipelines it lifts significantly on the tuning half, then
by its five-pipeline mean on that half; it admits a cell only if that mean is at or above the earlier
configuration's own tuning-half mean; and it breaks remaining ties by the smaller $N$, then by fewer
slots. We write a cell as $\mathrm{N}|\mathrm{slots}|\gamma|\beta$, at the frozen shape and seeding
$\mathrm{S3}|\mathrm{C3}$, with \texttt{all} the parameter-free slot rule; the frozen cell, whose
constants Appendix~\ref{app:impl} lists, is $\mathrm{N30}|\mathrm{all}|2.5|0.5$. A cell's rank counts
only the cells strictly above it (\emph{competition} rank), because cells tie.

\paragraph{Where the rule lands.} PropRAG's own tune-half argmax \emph{is} the frozen cell. Each of
the other four pipelines has a tune-half argmax that beats the frozen cell, so PropRAG is
the pipeline the selection rule was built to protect and the other four pay for it. Under that rule the
frozen cell is first of 108 on the half that chose it, at $+7.12$ points and significant on 5 of 5
pipelines. On the \emph{holdout} half the rule returns $\mathrm{N30}|\mathrm{all}|3.0|0.5$ at
$+7.16$ instead, and the frozen cell falls to competition rank 22 at $+6.72$, significant on 4 of 5.

\begin{table}[htbp]
\centering
\scriptsize
\setlength{\tabcolsep}{3.5pt}
\caption{\textbf{The candidate cells, on our graph.} Chunk-exact Chain@5 gain over each pipeline's own Top-5 on the five published pipelines, MuSiQue, for the tune half ($n = 500$), the holdout half ($n = 500$) and all $1{,}000$ questions; bold marks a significant contrast. \emph{Rank} is the competition rank among the 108 stage-1 and stage-2 cells of the union under the selection rule applied to that split (cells strictly above; the rule ranks by the number of pipelines lifted significantly, then by the five-pipeline mean).}
\label{tab:e-candidates}
\begin{tabular}{llrrrrrrr}
\toprule
Candidate & split & BM25 & Hybrid & MonoT5 & Dense & PropRAG & mean & rank \\
\midrule
\multicolumn{8}{l}{frozen: $\mathrm{N30}|\mathrm{all}|2.5|0.5$} \\
 & tune & $\mathbf{+5.8}$ & $\mathbf{+8.4}$ & $\mathbf{+8.4}$ & $\mathbf{+9.2}$ & $\mathbf{+3.8}$ & $+7.12$ & 1 \\
 & holdout & $\mathbf{+6.2}$ & $\mathbf{+8.4}$ & $\mathbf{+10.2}$ & $\mathbf{+5.8}$ & $+3.0$ & $+6.72$ & 22 \\
 & all 1{,}000 & $\mathbf{+6.0}$ & $\mathbf{+8.4}$ & $\mathbf{+9.3}$ & $\mathbf{+7.5}$ & $\mathbf{+3.4}$ & $+6.92$ & 8 \\
\addlinespace
\multicolumn{8}{l}{earlier constants at the frozen depth and slot rule: $\mathrm{N30}|\mathrm{all}|2.0|1.0$ (the $\S$ marks of Appendix~\ref{app:nonwiki})} \\
 & tune & $\mathbf{+7.0}$ & $\mathbf{+9.0}$ & $\mathbf{+10.0}$ & $\mathbf{+8.8}$ & $+3.0$ & $+7.56$ & 18 \\
 & holdout & $\mathbf{+5.8}$ & $\mathbf{+8.8}$ & $\mathbf{+10.6}$ & $\mathbf{+6.2}$ & $+0.2$ & $+6.32$ & 45 \\
 & all 1{,}000 & $\mathbf{+6.4}$ & $\mathbf{+8.9}$ & $\mathbf{+10.3}$ & $\mathbf{+7.5}$ & $+1.6$ & $+6.94$ & 38 \\
\bottomrule
\end{tabular}
\end{table}

\paragraph{The five-pipeline mean across the union.} Over the five published pipelines at $n = 1{,}000$ on our
graph, the five-pipeline mean gain over each pipeline's own Top-5 is positive at all 108 stage-1 and stage-2 cells of the union, from $+5.42$ to $+7.54$ points. Every mean on either half is positive. The frozen cell gives $+6.92$ and ranks 8th under the selection rule applied to all 1{,}000. Behind that mean the pipelines differ: of the 540 pipeline $\times$ cell values the only ones at or below the pipeline's own Top-5 are PropRAG's, 20 of its 108 cells.

Table~\ref{tab:e-gamma} varies $\gamma$ on all 25 pairs, with the rule for reading it written before the run. By that rule, the graph stage's gain is flat on 2WikiMultihopQA and QASC and sensitive on HotpotQA, where $\gamma = 3.5$ loses 1.36 points, and on news, where it loses significance above $\gamma = 2.5$. The rule also compares $\gamma = 3.0$, the held-out half's choice, with 2.5: it is significantly better only on 2WikiMultihopQA ($+0.42$). The frozen value comes within 0.6 points of each corpus's best, an observation outside that rule. PropRAG's own graph-stage gain over its Top-5 is significant at every $\gamma$ on MuSiQue (all 1{,}000 questions), 2WikiMultihopQA and news, at none on HotpotQA and at $\gamma = 2.0$ only on QASC. At $\gamma = 2.0$, 2.5, 3.0 and 3.5 in turn, it is $+3.0$, $+3.4$, $+2.9$ and $+3.2$ on MuSiQue, $+3.2$, $+3.1$, $+3.4$ and $+3.3$ on 2WikiMultihopQA and $+2.5$, $+1.9$, $+1.2$ and $+1.1$ on news. On HotpotQA PropRAG's gain is $+0.6$, $+0.1$, $+0.4$ and $+0.0$, and on QASC $+2.1$, $+1.4$, $+0.9$ and $+0.4$.

\begin{table}[htbp]
\centering
\small
\setlength{\tabcolsep}{5pt}
\caption{\textbf{Varying $\gamma$.} Five-pipeline mean gain of the graph stage alone over the Top-5, in Chain@5 points, for $\gamma \in \{2.0, 2.5, 3.0, 3.5\}$ and each value minus the frozen $\gamma = 2.5$, per corpus; all other settings are frozen. Intervals are question-level cluster bootstraps with 20{,}000 draws, taken as the envelope over five seeds, and bold marks an interval that excludes zero. MuSiQue took part in tuning; the other four corpora did not.}
\label{tab:e-gamma}
\begin{tabular}{l r l l}
\toprule
Corpus & $\gamma$ & Gain over Top-5 & $\gamma$ minus $2.5$ \\
\midrule
MuSiQue & 2.0 & $\mathbf{+6.78}$ \ci{+5.76}{+7.82} & $-0.14$ \ci{-0.44}{+0.14} \\
 & 2.5 & $\mathbf{+6.92}$ \ci{+5.86}{+8.00} & --- \\
 & 3.0 & $\mathbf{+7.06}$ \ci{+5.96}{+8.16} & $+0.14$ \ci{-0.16}{+0.44} \\
 & 3.5 & $\mathbf{+7.06}$ \ci{+5.96}{+8.16} & $+0.14$ \ci{-0.26}{+0.54} \\
\midrule
2WikiMultihopQA & 2.0 & $\mathbf{+6.02}$ \ci{+5.20}{+6.88} & $+0.06$ \ci{-0.20}{+0.32} \\
 & 2.5 & $\mathbf{+5.96}$ \ci{+5.10}{+6.86} & --- \\
 & 3.0 & $\mathbf{+6.38}$ \ci{+5.46}{+7.32} & $\mathbf{+0.42}$ \ci{+0.12}{+0.72} \\
 & 3.5 & $\mathbf{+6.28}$ \ci{+5.32}{+7.26} & $+0.32$ \ci{-0.12}{+0.74} \\
\midrule
HotpotQA & 2.0 & $\mathbf{+7.70}$ \ci{+6.74}{+8.68} & $\mathbf{+0.56}$ \ci{+0.24}{+0.88} \\
 & 2.5 & $\mathbf{+7.14}$ \ci{+6.10}{+8.20} & --- \\
 & 3.0 & $\mathbf{+6.56}$ \ci{+5.44}{+7.70} & $\mathbf{-0.58}$ \ci{-0.92}{-0.24} \\
 & 3.5 & $\mathbf{+5.78}$ \ci{+4.58}{+7.00} & $\mathbf{-1.36}$ \ci{-1.86}{-0.86} \\
\midrule
MultiHop-RAG news & 2.0 & $\mathbf{+1.20}$ \ci{+0.73}{+1.68} & $\mathbf{+0.43}$ \ci{+0.27}{+0.61} \\
 & 2.5 & $\mathbf{+0.76}$ \ci{+0.28}{+1.25} & --- \\
 & 3.0 & $+0.30$ \ci{-0.20}{+0.81} & $\mathbf{-0.46}$ \ci{-0.63}{-0.30} \\
 & 3.5 & $-0.28$ \ci{-0.82}{+0.25} & $\mathbf{-1.05}$ \ci{-1.29}{-0.81} \\
\midrule
QASC & 2.0 & $\mathbf{+2.87}$ \ci{+1.92}{+3.87} & $+0.17$ \ci{-0.13}{+0.48} \\
 & 2.5 & $\mathbf{+2.70}$ \ci{+1.68}{+3.76} & --- \\
 & 3.0 & $\mathbf{+2.57}$ \ci{+1.51}{+3.67} & $-0.13$ \ci{-0.43}{+0.15} \\
 & 3.5 & $\mathbf{+2.27}$ \ci{+1.17}{+3.41} & $-0.43$ \ci{-0.89}{+0.00} \\
\bottomrule
\end{tabular}
\end{table}

\section{Budget, depth and the ceiling}
\label{app:budget}

The default budget is five and the pool is thirty; every arm below is the frozen configuration, its normalisers included, carried
unchanged and read at $n = 1{,}000$, unless its own text says otherwise.

The graph stage and the pipeline's own top-$k$ spend $k$ passages on the same
pool, so the budget cancels from the paired difference, but Chain@$k$ moves its own ceiling with
$k$, so the columns of Table~\ref{tab:f-budget} at different $k$ are not one quantity.

The graph stage's value lives at small budgets, because the incumbent top-$k$ already
converts more of the reachable ceiling as the budget approaches the pool depth. Pooled over the ten
MuSiQue pipelines under a question-level cluster bootstrap, the gain over each pipeline's own top-$k$ on the
same top-30 pool is significant at every budget measured below 30 and reaches exactly $0.00$ only at $k = 30$, where the budget equals the pool (Table~\ref{tab:f-budget}).

\begin{table}[htbp]
\centering\small
\caption{\textbf{The budget ladder.} Graph stage minus each pipeline's own top-$k$ on the same top-30 pool, chunk-exact Chain@$k$, pooled over the ten MuSiQue pipelines by a question-level cluster bootstrap; \emph{arms} counts how many of twelve (the ten pipelines plus Graph-B on 2Wiki and on HotpotQA, $n = 1{,}000$ each) are significant on their own; the two \emph{converts} columns are the mean over the ten pipelines of each pipeline's share of its own reachable ceiling (cov@30 restricted to what fits in $k$) that each arm turns into a complete chain. A dash is a quantity this study did not read.}
\label{tab:f-budget}
\scriptsize\setlength{\tabcolsep}{4pt}
\begin{tabular}{rlrrrr}
\toprule
$k$ & pooled gain [95\% CI] & arms sig.\ / 12 & reachable ceiling & top-$k$ converts & graph stage converts \\
\midrule
3 & $+5.72$ [$+4.77$, $+6.68$] & 12 & $60.50$ & $37.47\%$ & $48.07\%$ \\
5 & $+6.10$ [$+5.13$, $+7.08$] & 12 & $64.48$ & $51.98\%$ & $62.57\%$ \\
10 & $+4.48$ [$+3.63$, $+5.33$] & 11 & $64.48$ & $71.50\%$ & $79.70\%$ \\
20 & $+1.23$ [$+0.53$, $+1.92$] & 4 & $64.48$ & $90.36\%$ & -- \\
30 & $0.00$ & -- & $64.48$ & -- & -- \\
\bottomrule
\end{tabular}
\end{table} Across the ten MuSiQue pipelines the per-pipeline gain at $k = 3
/ 5 / 10$ runs from Fusion's $+2.10 / +2.30 / +0.90$, the last not significant, up to Graph-A's
$+9.90 / +11.20 / +9.10$; Fusion and Graph-A to Graph-D are the in-house pipelines of Appendix~\ref{app:inhouse}.

Section~\ref{sec:transport} reports the pooled gains at $k = 3$, $5$ and $10$. The reachable ceiling is lower at $k = 3$ because MuSiQue gold sets run to four passages: at $k = 3$ only $83.4\%$ of its questions are completable at all.

The graph stage can only recover a chain the pipeline retrieved, so its ceiling is the pipeline's own cov@30, and the mean reachable share is $64.48\%$, the other side of the $35.52\%$ of pipeline--question cells the body reports as unreachable.

\subsection{Where the graph stage loses}
\label{app:losses}

The graph stage is applied to every question, so on some questions it replaces a complete chain with an
incomplete one. Those breaks are not spread evenly. The break profile below is measured at the frozen configuration.

\paragraph{Breaks concentrate at the Top-5 boundary.} Ranks here count from zero, so rank 4 is the
last Top-5 slot. Pooled over the ten MuSiQue pipelines at the frozen configuration, the graph stage
breaks $19.8\%$ [$16.3$, $23.7$] of the chains whose deepest gold sits at that rank against $4.3\%$
[$3.6$, $5.1$] where it sits earlier, and the rate climbs across the four ranks
(Table~\ref{tab:f-breaks}). Over the same questions the stage completes
833 chains the Top-5 misses against 223 broken, for the net of $+6.10$ points
Table~\ref{tab:f-budget} carries at $k = 5$.

Rank 4 is the worst rank on nine of the ten pipelines. The
exception is BM25, whose rank-4 cell is $0/15$ and too thin to order.

\begin{table}[htbp]
\centering
\scriptsize
\setlength{\tabcolsep}{3pt}
\caption{\textbf{Where the graph stage loses, at the frozen configuration.} Chains the Top-5
completes that the graph stage breaks, by the zero-based rank of the deepest gold passage in the
Top-5 (MuSiQue, $N = 30$, all-token slots, $\gamma = 2.5$, $\beta = 0.5$, $k = 5$; ten pipelines,
all $1{,}000$ questions each), exact Clopper--Pearson intervals. No question's deepest gold sits at
rank 0. In the two combined rows the interval treats pipeline--questions as independent, which they
are not, so it is narrower than the truth; the per-pipeline range beside it assumes nothing.}
\label{tab:f-breaks}
\begin{tabular}{lrlr}
\toprule
Deepest gold's rank & breaks / completions & break rate (\%) & per-pipeline range (\%) \\
\midrule
1 & 27 / 1{,}496 & $1.8$ [$1.2$, $2.6$] & $0.0$--$3.6$ \\
2 & 44 / 854 & $5.2$ [$3.8$, $6.9$] & $2.1$--$9.1$ \\
3 & 59 / 645 & $9.1$ [$7.0$, $11.6$] & $4.5$--$12.9$ \\
4 & 93 / 470 & $\mathbf{19.8}$ [$16.3$, $23.7$] & $0.0$--$29.6$ \\
\midrule
1--3 combined & 130 / 2{,}995 & $4.3$ [$3.6$, $5.1$] & \\
all ranks & 223 / 3{,}465 & $6.4$ [$5.6$, $7.3$] & \\
\bottomrule
\end{tabular}
\end{table}

\section{Comparators, and the tuning budget}
\label{app:comparators}

\begin{figure}[ht]
\centering
\includegraphics[width=\textwidth]{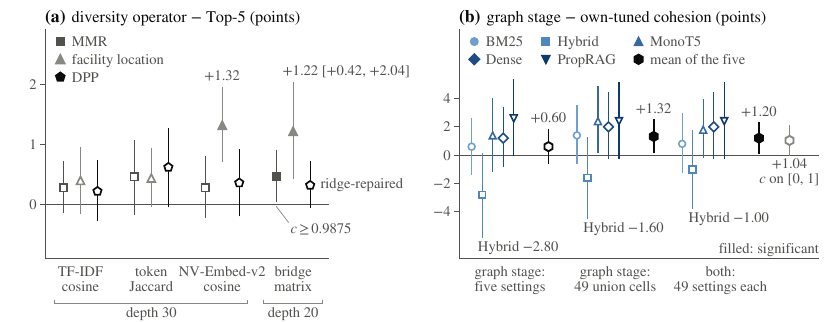}
\caption{\small\textbf{The comparator family at its own best.} (a) Chain@5 of each diversity operator (MMR, facility location, DPP) minus the Top-5 at the constant $c$ its own tuning half chose, on ten pipelines' held-out halves, pooled by the question-level cluster bootstrap: three content similarities at the frozen depth of 30, and the bridge matrix on 20-passage pools. MMR's bridge-matrix optimum sits at $c \ge 0.9875$ on all ten pipelines, and DPP's bridge-matrix kernel is ridge-repaired, a misspecified control. (b) The graph stage minus own-tuned cohesion, held-out Chain@5 on the five published pipelines at depth 30 ($n = 500$ each): the graph stage held to five points on its connection-weight axis (the analysis file's primary comparison), the graph stage searching the 49 depth-30 cells of the candidate union, and both searching 49 points, where the grey hexagon lays cohesion's 49 constants on the closed range $[0,1]$ instead. 95\% score intervals per pipeline, a question-level cluster bootstrap for the hexagon, the mean of the five. Filled marks are significant.}
\label{fig:app-comparators}
\end{figure}

MMR~\citep{carbonell-1998-mmr}, facility location~\citep{lin-2011-submodular} and the determinantal operator (DPP in
Figure~\ref{fig:app-comparators}a) are the classical members read here, beside the cohesion operator of ours (MMR with the sign of its second term
reversed), each read at its own trade-off constant $c$. Each classical member is read at its own per-pipeline best, a freedom the graph stage does not have: 7{,}090 operating points per pipeline over the same top-20
pools at the same budget, $65.6$ times the 108 candidates that Appendix~\ref{app:selection}
ranks to choose the graph stage's configuration ($54.5$ times the full union of 130).

\paragraph{Under the earlier configuration.} With $N = 20$ and eight coverage slots, the family was swept over ten pipelines; there the strongest member is cohesion, and the earlier configuration's graph stage leads it by $0.60$ points on the ten-pipeline holdout mean, [$-0.40$, $+1.62$], not significant: it loses significantly on one pipeline and wins significantly on another. The constant is chosen on the tuning half over the family's full grid; the same split over the five-point grid, Table~\ref{tab:ablation}'s procedure, gives $0.62$ [$-0.40$, $+1.66$], also not significant. On the five published pipelines alone both rules put cohesion ahead instead. Under all four rules for choosing the comparator's cell (the hundred points the released grid file lists, the 7{,}090-point sweep, and an oracle over that sweep read on all 1{,}000 questions or on the holdout alone), the graph stage is significantly above the family on none of the five pipelines built from published components and significantly below on one, Hybrid, at pooled margins $-0.60$, $-0.56$, $-0.40$ and $-1.28$ points. The last, the oracle read on the holdout, is significant: [$-2.40$, $-0.12$].

\paragraph{The diversity operators on a content similarity.} No diversity operator on any substrate is
significantly above the Top-5 on either of the two strongest pipelines. At depth 30 the largest
gain any of the nine content cells reaches is $+0.40$ on Dense and $+0.00$ on PropRAG,
where three of the arms reaching it have no discordant pair at all. The one cell significant on the
pooled reading is up on four of the ten and on none of the other six: BM25 $+2.20$ [$+0.44$, $+4.26$],
Hybrid $+2.60$ [$+1.13$, $+4.54$], MonoT5 $+3.60$ [$+1.65$, $+5.93$] and Fusion $+1.80$ [$+0.46$,
$+3.55$]. Three of those four are the three weakest pipelines by held-out Top-5 and the fourth is
the second strongest by that measure, so the gain is not confined to weak pipelines.

\paragraph{The tuning budget at the frozen depth.} How much each side is tuned can decide such a comparison~\citep{armstrong-2009-improvements,dodge-2019-show}, so we read it at three levels of tuning. In absolute chain completion, cohesion's constant alone moves its Chain@5 by 3.8 to 16.2 points per
pipeline, against a graph-stage-minus-cohesion margin of at most 3.4 in
absolute value at the tuned constant (Hybrid, where cohesion at its tuned constant leads).

A separate comparator, the operator's own per-pipeline choice rather than one frozen constant, gives the same 3.4-point margin on Hybrid at depth 30: cohesion stays ahead there against it too ($-3.4$ points [$-6.53$, $-0.40$] on
the holdout, significant). Held to the budget the graph stage is held to, one constant for
all five published pipelines ($c = 0.5$, which their pooled tuning halves select), frozen cohesion's
five-pipeline held-out mean is $+4.88$ against the graph stage's $+6.72$, a paired $+1.84$ [$+0.52$,
$+3.20$] for the graph stage.

\paragraph{A matched-budget comparison.} Held to five points on its connection-weight axis ($\gamma
\in \{1.5, 2.0, 2.5, 3.0, 3.5\}$ at the frozen $\beta$ and depth), the graph stage stays
ahead of own-tuned cohesion, by $+0.60$ [$-0.64$, $+1.84$] pooled and up on four of the five
pipelines. That interval covers zero, so the pooled five-point margin is not significant.
Searching the 49 depth-30 cells of the candidate union instead, the graph stage leads by
$+1.32$ [$+0.12$, $+2.52$], and that margin is significant. Given the same 49 points on both sides,
cohesion tuned over 49 evenly spaced trade-off constants on the closed range of the five its
analysis file names, the graph stage stays ahead by $+1.20$ [$+0.08$, $+2.32$] pooled and on four of
the five pipelines; Hybrid again runs the other way, at $-1.00$ [$-3.80$, $+1.75$]. The pooled interval clears zero by $0.08$ of a point. The analysis file names the five-point comparison the primary one. On it the graph stage is ahead of cohesion on four of the five pipelines in point estimate only; the margin is significant when the graph stage searches the candidate union, and not when cohesion's 49 constants are spread over $[0,1]$ instead ($+1.04$ [$-0.04$, $+2.16$], the grey hexagon of Figure~\ref{fig:app-comparators}b). Per pipeline the three values are drawn in Figure~\ref{fig:app-comparators}b (Hybrid's printed), and no pipeline is significant either way. Hybrid is at $-2.80$ in that figure and $-3.4$ against the separate per-pipeline
comparator above, because cohesion is own-tuned in both while the graph stage is held to five points in that figure's left group and frozen for that comparator.

Each operator's point was the argmax of tuning-half gain over the pipeline's own Top-5; three of the fifteen arms tied, broken toward the candidate first in sorted key order. Each point was then read on the held-out half ($n = 500$ per pipeline).

Table~\ref{tab:g-cohesion-call} hands cohesion's ten passages to the same LLM call that KNIT uses, with cohesion at the shared constant $c = 0.5$ and at each pipeline's tuned constant. At the shared constant KNIT is significantly ahead on three of the five corpora, which the rule written before the runs reads as the objective adding over cohesion in the regime KNIT runs in. The comparison at each pipeline's tuned constant, reported beside the one the rule reads, uses the constants cohesion was tuned to when selecting five, not re-tuned for the ten-then-call form. Against those constants, KNIT is significantly ahead on HotpotQA and news and level on MuSiQue, 2WikiMultihopQA and QASC, where the objective's form adds nothing over tuned cohesion. Inside the greedy search, the graph stage and cohesion both score a candidate by its strongest link to the passages already chosen, but cohesion has no coverage term. The corpora where KNIT is significantly ahead at both constants, HotpotQA and news, are those where removing coverage costs the graph stage most (Table~\ref{tab:a-rules}). This points to the coverage term, though the reading is exploratory. The two selectors also differ in their seed, the near-duplicate rule, the second route and the weighting of the link term, and no arm isolates coverage after the call. The spanning tree enters only when the search compares the sets of its two routes, and the tree's share is not isolated.

\begin{table}[htbp]
\centering
\footnotesize
\setlength{\tabcolsep}{3.5pt}
\caption{\textbf{Cohesion's ten followed by the same call.} KNIT minus the arm in which cohesion selects ten passages and the reading-stage call keeps five, in Chain@5 points, per pipeline (exact McNemar; bold when significant) and as the five-pipeline mean with the question-level cluster bootstrap. Positive values favour KNIT. Upper block: cohesion at the shared constant $c = 0.5$. Lower block: cohesion at each pipeline's own tuned constant, as tuned when cohesion selects five and not re-tuned for this two-stage form (MonoT5's is $0.5$, so its row repeats the upper one). Cohesion had not been run on QASC; its QASC cells come from the same code, which reproduces cohesion's earlier selections on the other 20 pairs exactly.}
\label{tab:g-cohesion-call}
\resizebox{\ifdim\width>\linewidth\linewidth\else\width\fi}{!}{\begin{tabular}{lccccc}
\toprule
Pipeline & MuSiQue & 2WikiMultihopQA & HotpotQA & news & QASC \\
\midrule
\multicolumn{6}{l}{\emph{cohesion at $c = 0.5$}} \\
BM25 & $-1.1$ & $+0.8$ & $\mathbf{+3.6}$ & $\mathbf{+6.3}$ & $+0.0$ \\
Hybrid & $\mathbf{-2.3}$ & $\mathbf{-2.9}$ & $+1.6$ & $\mathbf{+7.9}$ & $-1.6$ \\
MonoT5 & $+1.4$ & $\mathbf{-2.1}$ & $\mathbf{+2.2}$ & $\mathbf{+6.8}$ & $\mathbf{+2.3}$ \\
Dense & $+1.8$ & $-0.8$ & $\mathbf{+2.2}$ & $\mathbf{+7.0}$ & $\mathbf{+1.7}$ \\
PropRAG & $\mathbf{+3.4}$ & $\mathbf{+5.2}$ & $\mathbf{+3.7}$ & $\mathbf{+8.2}$ & $\mathbf{+4.0}$ \\
\midrule
mean, five & $+0.64$ \ci{-0.20}{+1.50} & $+0.04$ \ci{-0.58}{+0.68} & $\mathbf{+2.66}$ \ci{+1.78}{+3.56} & $\mathbf{+7.24}$ \ci{+6.47}{+8.02} & $\mathbf{+1.27}$ \ci{+0.54}{+2.01} \\
\midrule
\multicolumn{6}{l}{\emph{cohesion at each pipeline's tuned constant}} \\
BM25 & $+0.0$ & $\mathbf{+2.3}$ & $\mathbf{+6.8}$ & $\mathbf{+9.0}$ & $+0.1$ \\
Hybrid & $-2.2$ & $-0.3$ & $\mathbf{+5.6}$ & $\mathbf{+10.3}$ & $-0.8$ \\
MonoT5 & $+1.4$ & $\mathbf{-2.1}$ & $\mathbf{+2.2}$ & $\mathbf{+6.8}$ & $\mathbf{+2.3}$ \\
Dense & $+0.6$ & $-0.4$ & $+0.3$ & $\mathbf{+3.9}$ & $-0.8$ \\
PropRAG & $+0.8$ & $\mathbf{+1.4}$ & $-0.3$ & $\mathbf{+2.8}$ & $-0.2$ \\
\midrule
mean, five & $+0.12$ \ci{-0.70}{+0.94} & $+0.18$ \ci{-0.50}{+0.84} & $\mathbf{+2.92}$ \ci{+2.04}{+3.82} & $\mathbf{+6.56}$ \ci{+5.84}{+7.29} & $+0.13$ \ci{-0.58}{+0.84} \\
\bottomrule
\end{tabular}}
\end{table}

\paragraph{Calibration.} Each released component with a published number (all but
Qwen3-Reranker-0.6B) was first reproduced against a number its own paper published, at a tolerance of
twice the bootstrap standard error of our own per-topic values, $0.034$ to
$0.064$ at nDCG@10 on each component's own published data. A setting here is one dataset read over
one first stage. On none of the two plug-ins' six settings is this check sharp enough to catch every
installation fault, and the same holds for the three settings on which the rerankers are checked
(Appendix~\ref{app:plugins}). On Set-Encoder's two checked settings the tolerance is smaller than that
component's published lift over its own first stage ($0.057$, $0.066$) but larger than the published
gap between its large and base checkpoints ($0.001$, $0.013$). On Provence's two settings the bare
first stage falls within the tolerance, so a reproduction that ran no model at all would pass the
check. Set-Encoder's other two settings are left out of the check: there our BM25 first stage is at
$0.512$ and $0.477$ against the published $0.480$ and $0.494$, so on those two of the six settings
nothing installed would pass.

\section{The graph signal: terms, substrate, and the deletion test}
\label{app:signal}

Everything below is recomputed from the persisted per-question selection arrays through a separate implementation of the gold sets, the split and Chain@5.

\begin{table}[htbp]
\centering
\caption{\textbf{The ablation.} Paired differences in chunk-exact Chain@5 with intervals; bold marks
a significant contrast. Each block is read on its own population. \emph{Terms}: the tuning halves of
the four pipelines that chose the earlier selection (Dense, PropRAG, Graph-B, Graph-D; the full objective's Chain@5, $48.90$), except the second title row, which is read over ten pipelines at $n = 1{,}000$.
\emph{Substrate}: nine pipelines (the ten of Appendix~\ref{app:inhouse} minus Fusion, whose pool in this ablation is twenty deep) at $n = 1{,}000$ and the frozen configuration. \emph{Cohesion}: the
graph stage minus cohesion on the five published pipelines' holdout, $c$ being the cohesion operator's
trade-off constant; the re-tuned row leaves the graph stage $+0.12$ ahead, while over that family's
full grid at the earlier depth of 20 the same contrast is $-0.56$, the other way. Pooled intervals:
question-level cluster bootstrap, 20{,}000 draws.}
\label{tab:ablation}
\small
\setlength{\tabcolsep}{4pt}
\begin{tabular}{l l r l}
\toprule
Block & Arm & $\Delta$ & 95\% CI \\
\midrule
Terms & $-$STRUCT ($\gamma{=}0$) & $\mathbf{-5.35}$ & \ci{-7.00}{-3.70} \\
 & $-$COV ($\beta{=}0$) & $\mathbf{-3.50}$ & \ci{-4.70}{-2.35} \\
 & $-$title ($\lambda{=}0$), tuning halves & $-0.40$ & \ci{-1.35}{+0.50} \\
 & $-$title, ten pipelines & $\mathbf{-0.45}$ & \ci{-0.78}{-0.14} \\
 & $-$relevance (STRUCT + COV only) & $\mathbf{-15.70}$ & \ci{-18.35}{-13.10} \\
\midrule
Substrate & bridge matrix $\to$ NV-Embed-v2 cosine & $\mathbf{-5.10}$ & \ci{-6.00}{-4.20} \\
\midrule
Cohesion & graph stage minus cohesion, frozen $c{=}0.9$ & $\mathbf{+4.36}$ & \ci{+3.12}{+5.60} \\
 & graph stage minus cohesion, frozen $c{=}0.7$ & $\mathbf{+2.56}$ & \ci{+1.60}{+3.52} \\
 & graph stage minus cohesion, frozen $c{=}0.5$ & $\mathbf{+1.84}$ & \ci{+0.52}{+3.20} \\
 & graph stage minus cohesion re-tuned per pipeline, five-point grid & $+0.12$ & \ci{-1.12}{+1.40} \\
\bottomrule
\end{tabular}

\end{table}

The ablation is read at the frozen configuration on the tuning halves of the four pipelines that chose the
earlier configuration ($N = 20$, eight coverage slots): Dense, PropRAG and the in-house Graph-B and
Graph-D of Appendix~\ref{app:inhouse}, at $n = 500$ per half.

\subsection{The substrate: replacing the bridge matrix}

Holding every pipeline, pool, term, constant and construction fixed, $M^{\max}$ is replaced by the passage-cosine
substrate $E$, built with NV-Embed-v2 over the same top-30 pools~\citep{lee-2025-nvembed}; every
reading below is the one the analysis file names. The substitute is not neutral: the dense retriever
\emph{is} NV-Embed-v2, Hybrid fuses it with BM25 and MonoT5 reranks an NV-Embed-v2 first stage,
so on three of the nine rows, and three of the five published pipelines, $E$ is the pipeline's own geometry.

The frozen configuration loses $5.10$ points under the substitution, significantly down on nine pipelines of nine (Table~\ref{tab:ablation}); pooled over the five published pipelines alone the difference is $-6.22$ [$-7.18$, $-5.28$].

A support-matched matrix $D$, fixed by the same analysis file, reproduces $M$'s density on every pipeline; the deletion test of Appendix~\ref{app:deletion} uses it as a second substrate.

The two substrates are not interchangeable, and the numbers this paper reports are measured on the
bridge relation; the loss under $E$ does not show that the bridge relation is the right substrate.

\subsection{The dependency, tested by deletion}
\label{app:deletion}

The graph stage's five passages are not five independent choices. On MuSiQue questions where the
graph stage selects both hops of a chain, and where the winning fill does not change under either
deletion, the antecedent is removed from the pool, with the pipeline's next passage, at rank 30, taking its place and every normaliser recomputed. The dependent hop departs as well on $9.58\%$ of those
questions, against $0.43\%$ when a rank-matched non-gold passage is removed instead: an
excess of $+9.15$ points [$+7.26$, $+11.12$] over $n = 1{,}399$ questions, with an interval excluding
zero on all five published pipelines (Table~\ref{tab:h-deletion}). The excess stands against a bound:
any selector explained by a fixed per-passage score with a pool-independent tie-break loses the
deleted passage and nothing else, at most one departure ($q$-responsiveness,
\citealp{chambers-yenmez-2018-responsive}; Appendix~\ref{app:theorem}). Over the $6{,}093$ distinct
deletions run here the pipeline's own Top-5 never lost two. The response rises with the bridge weight
the two passages share and the rise is carried by the top quartile: $3.4\%$, $2.6\%$, $7.8\%$ and
$24.6\%$ across quartiles of the pooled primary population, the two lowest indistinguishable; a value
at a cut point is placed in the lower quartile. Switching the connection term off removes $96\%$ of
the excess, against $4\%$ for the coverage term.

The excess is present in one stratum of the seed split and covers zero in the other: $+9.88$
[$+7.85$, $+12.02$] where the deleted antecedent belongs to the graph stage's seed ($n = 1{,}296$)
and $+0.00$ [$-2.73$, $+2.97$] where it does not ($n = 103$). That split cannot separate the seed from the bridge relation, since seed membership is defined by the bridge weights.

The control is matched on pool rank and not on selection, and whether a passage is selected is what decides whether it can depart.
The pooled
$+9.15$ is therefore a mixture: $+7.52$ [$+5.52$, $+9.70$] on the $1{,}103$ questions where the
control is itself selected and about twice that where it is not; the unrestricted excess is the
primary one.

Each arm below is read on its own recomputed population (Table~\ref{tab:h-deletion}). With either term switched off the excess still excludes zero under the primary test, so neither term carries it alone, and the $96\%$ and $4\%$ above are effect sizes reported beside that rule rather than in place of it: the three populations differ, so the two shares are not a decomposition of one quantity. Run instead with the bridge matrix replaced by the passage-cosine substrate $E$ and by the support-matched $D$, everything else fixed, the excess is $+3.53$ and $+4.05$ against the bridge matrix's $+9.15$; it excludes zero on both substrates and on four of the five published pipelines under $E$, so part of the effect belongs to set selection as such rather than to the bridge relation, while each substrate's excess is below half the bridge matrix's with each interval disjoint from it, so its size is substrate-dependent.

These arms measure the graph stage alone; the reading
stage, which can restore a passage the
graph stage dropped, was not measured.

\begin{table}[htbp]
\centering
\scriptsize
\setlength{\tabcolsep}{5pt}
\caption{\textbf{Deleting the antecedent of a selected chain.} Co-departure rate of the dependent hop
(\%) when the antecedent is deleted (gold) and when a rank-matched non-gold passage is deleted (control), with Clopper--Pearson 95\% intervals, and the paired excess with a question-level bootstrap
interval; MuSiQue, frozen configuration, questions where the graph stage selects both hops and the
winning fill does not change under either deletion. The lower block reports the pooled excess under
each arm and stratum, and under one restriction beside the primary (control passage
itself selected). The two term arms
and the two substrate arms change the selection on the unperturbed pool, so
each is read on its own recomputed population.}
\label{tab:h-deletion}
\begin{tabular}{lrlll}
\toprule
Pipeline & $n$ & gold & control & excess \\
\midrule
BM25 & 132 & 10.61 [5.92, 17.15] & 0.76 [0.02, 4.15] & $+9.85$ [$+4.55$, $+15.15$] \\
Hybrid & 237 & 13.08 [9.06, 18.05] & 0.00 [0.00, 1.54] & $+13.08$ [$+8.86$, $+17.72$] \\
MonoT5 & 257 & 15.18 [11.02, 20.16] & 0.39 [0.01, 2.15] & $+14.79$ [$+10.51$, $+19.46$] \\
Dense & 350 & 8.57 [5.86, 12.01] & 0.00 [0.00, 1.05] & $+8.57$ [$+5.71$, $+11.43$] \\
PropRAG & 423 & 4.73 [2.91, 7.21] & 0.95 [0.26, 2.40] & $+3.78$ [$+1.65$, $+6.15$] \\
\midrule
Pooled & 1,399 & 9.58 [8.09, 11.24] & 0.43 [0.16, 0.93] & $+9.15$ [$+7.26$, $+11.12$] \\
\bottomrule
\end{tabular}

\smallskip
\begin{tabular}{lrl}
\toprule
Arm or stratum, pooled & $n$ & excess \\
\midrule
$\beta = 0$, coverage term off & 1,366 & $+8.78$ [$+6.93$, $+10.73$] \\
$\gamma = 0$, connection term off & 1,606 & $+0.37$ [$+0.12$, $+0.70$] \\
antecedent in the seed & 1,296 & $+9.88$ [$+7.85$, $+12.02$] \\
antecedent not in the seed & 103 & $+0.00$ [$-2.73$, $+2.97$] \\
control passage itself selected & 1,103 & $+7.52$ [$+5.52$, $+9.70$] \\
\midrule
cosine substrate $E$ in place of the bridge matrix & 1,389 & $+3.53$ [$+2.31$, $+4.89$] \\
support-matched substrate $D$ & 1,135 & $+4.05$ [$+2.48$, $+5.80$] \\
\bottomrule
\end{tabular}
\end{table}

\section{Every corpus, cell by cell}
\label{app:transport}

A cell is one pipeline on one corpus, every arm reading the same 30-wide pool: \emph{Top-5} is that
pool's own first five in the pipeline's own rank order, \emph{graph stage} its five under the
frozen configuration, and \emph{cov@30}, the share of questions whose gold chain lies in the 30-wide pool, the cell's ceiling.

\begin{figure}[t]
\centering
\includegraphics[width=\textwidth]{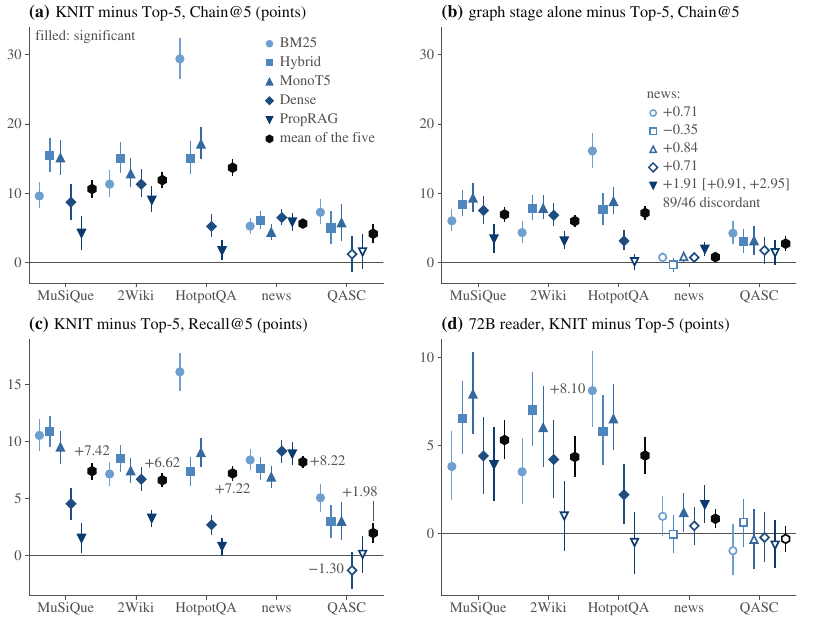}
\caption{\small\textbf{Every cell at a glance.} Each pipeline's gain over its own Top-5 on the 25 cells, with its 95\% interval; pipelines are in the order of their Top-5 on MuSiQue, the hexagon is the five-pipeline mean, and a filled mark is significant. (a) KNIT, Chain@5. (b) The graph stage alone, Chain@5, on the scale of (a); the news cells are printed, PropRAG's with its interval and discordant split. On HotpotQA PropRAG's Top-5 already completes 94.9 of 100 chains at a cov@30 of 99.7, so little headroom remains there. (c) KNIT, Recall@5: the share of each question's gold passages among the five, averaged over questions. (d) The 72B reader: exact match on the Wikipedia corpora, each benchmark's own accuracy rule on news and QASC. Single Chain@5 and reader cells use the score interval, Recall@5 cells and every mean the question-level bootstrap; MuSiQue pools both halves. (a) and the means of (d) are Table~\ref{tab:matrix}'s.}
\label{fig:app-cells}
\end{figure}

\paragraph{Comparability across the corpora.} Across the corpora of Figure~\ref{fig:app-cells}, a gain is a within-corpus paired contrast and is
comparable; the Top-5 and graph-stage absolute Chain@5 are not, because gold is taken from \texttt{supporting\_facts}
titles on 2WikiMultihopQA and HotpotQA and from paragraph support
indices on MuSiQue.

\subsection{MuSiQue by split, the corpus that chose the configuration}
\label{app:transport-musique}
The halves are read in Table~\ref{tab:e-candidates}. The holdout half
is the out-of-sample value, which the note under Table~\ref{tab:matrix} prints; the value on all 1{,}000 questions is half in sample.

PropRAG is the cell the re-freeze was searched for and the only one whose graph-stage result differs between the two splits. At the holdout's own discordant ratio (34 against 19) the effect would need about sixty discordant pairs to be significant and has fifty-three; one discordant question changing sides would decide it. The holdout does not refute that cell; it fails to establish it. How that cell entered the choice of configuration is in Appendix~\ref{app:selection}.

\paragraph{PropRAG on the transfer corpora.} For the three Wikipedia corpora, PropRAG ships its extracted propositions but no built index. On 2WikiMultihopQA and HotpotQA, as on MuSiQue, PropRAG's index and ranking were therefore built by running its own released pipeline on those propositions, with no new extraction. Its cells in Figure~\ref{fig:app-cells} read its own graph and ranking at a pool depth of 200 sliced to 30.

\subsection{Fresh MuSiQue questions}
\label{app:transport-fresh}
The configuration was chosen on MuSiQue, and for PropRAG its held-out half also helped choose $(\gamma,\beta,N)$. Table~\ref{tab:i-fresh} therefore runs the frozen configuration, unchanged, on the 1{,}417 answerable MuSiQue development questions not among our 1{,}000. The corpus for these questions is built from their own 14{,}837 paragraphs, as the corpus of our 1{,}000 is. The table also reads the 303 of these questions that share no single-hop sub-question with the 1{,}000. PropRAG reads our 14B graph here, as on news and QASC, the two corpora for which PropRAG ships no extraction of its own. Of this paper's corpora, PropRAG ships extracted propositions only for the three Wikipedia ones, and its documentation supports a new extraction, with Llama-3.3-70B-Instruct, only through a paid API. Here PropRAG is weaker than in Table~\ref{tab:matrix}: its Top-5 is 40.7, against 53.9 there. That drop, 13.2 points, is far larger than the other four pipelines' drops of 0.6 to 3.3 points.

\begin{table}[htbp]
\centering
\footnotesize
\setlength{\tabcolsep}{4pt}
\caption{\textbf{Fresh MuSiQue questions.} Chain@5 of each pipeline's own Top-5 on the 1{,}417 questions, then the paired gain over it of the graph stage alone and of KNIT, and KNIT's gain on the 303 questions sharing no sub-question with our 1{,}000; per pipeline with Tango's score interval, bold when significant, and the five-pipeline mean with the question-level cluster bootstrap. Every design and reading was fixed before the questions were downloaded.}
\label{tab:i-fresh}
\begin{tabular}{lcccc}
\toprule
Pipeline & Top-5 & graph stage alone & KNIT & KNIT, the 303 \\
\midrule
BM25 & 9.7 & $\mathbf{+4.7}$ \ci{+3.57}{+5.95} & $\mathbf{+6.8}$ \ci{+5.52}{+8.36} & $\mathbf{+8.3}$ \ci{+5.21}{+12.08} \\
Hybrid & 18.1 & $\mathbf{+6.7}$ \ci{+5.27}{+8.30} & $\mathbf{+13.9}$ \ci{+11.92}{+16.01} & $\mathbf{+20.1}$ \ci{+15.74}{+25.15} \\
MonoT5 & 22.5 & $\mathbf{+9.7}$ \ci{+7.97}{+11.51} & $\mathbf{+13.3}$ \ci{+11.23}{+15.54} & $\mathbf{+20.8}$ \ci{+16.22}{+25.92} \\
Dense & 34.9 & $\mathbf{+6.4}$ \ci{+4.68}{+8.26} & $\mathbf{+9.7}$ \ci{+7.59}{+11.95} & $\mathbf{+12.9}$ \ci{+8.04}{+18.02} \\
PropRAG & 40.7 & $\mathbf{+3.2}$ \ci{+1.35}{+5.04} & $\mathbf{+7.6}$ \ci{+5.32}{+9.83} & $+4.0$ \ci{-1.08}{+9.09} \\
\midrule
mean, five & & $\mathbf{+6.13}$ \ci{+5.22}{+7.03} & $\mathbf{+10.28}$ \ci{+9.15}{+11.42} & $\mathbf{+13.20}$ \ci{+10.69}{+15.78} \\
\bottomrule
\end{tabular}
\end{table}

\subsection{Recall@5 beside Chain@5}
\label{app:recall}
KNIT's Recall@5 gain over the Top-5 excludes zero on 23 of the 25 cells, the same 23 on which its Chain@5
gain does, and pooled over the five pipelines it is $+7.42$ on MuSiQue, $+6.62$ on 2WikiMultihopQA,
$+7.22$ on HotpotQA, $+8.22$ on news and $+1.98$ on QASC, every interval excluding zero.

\section{The reading stage}
\label{app:reading}

The reading stage is one call of Qwen2.5-32B-Instruct, the judge. The graph stage is run at a budget
of ten, the frozen configuration otherwise unchanged. Its ten passages are shown in the pipeline's
rank order, numbered 1 to 10, each as its title and full text, and the judge is asked for the
identifiers of the five that jointly answer the question. The instruction is the published zero-shot
listwise instruction~\citep{sun-2023-rankgpt} with its ask changed from ranking every passage to
choosing five, rendered through the checkpoint's own chat template, under greedy decoding with at
most 64 new tokens. The reply is read left to right for integers between 1 and 10, duplicates
dropped. If it yields five, those five passages are returned; otherwise the first five of the ten as
shown are, which happens on 0.0 to 0.9\% of questions across the twenty pairs of the four corpora other than QASC
and on 0.0 to 2.3\% on QASC. The prompts average
1{,}718 to 1{,}896 tokens on MuSiQue, at most 2{,}630 on the other Wikipedia corpora and on news, and
about 470 to 480 on QASC's one-sentence facts, under a budget of 8{,}192 that no prompt reaches. On MuSiQue the call takes $3.82$ to $3.94$ seconds a question across the five pipelines, generation only, at batch size one on two A40 cards.

\paragraph{How the form was chosen.} An earlier form of the reading stage
(Section~\ref{app:earlier-form}) had the judge rate up to five whole candidate sets. On MuSiQue's
tuning half the form above completes $2.84$ more chains per hundred questions than the earlier one,
five pipelines pooled [$+1.40$, $+4.32$], and it was adopted on that contrast, as the configuration
of the graph stage was chosen on the same half. The held-out half
and the four other corpora took no part. The earlier form was not run on QASC, which was added after
the choice.

\begin{figure}[t]
\centering
\includegraphics[width=\textwidth]{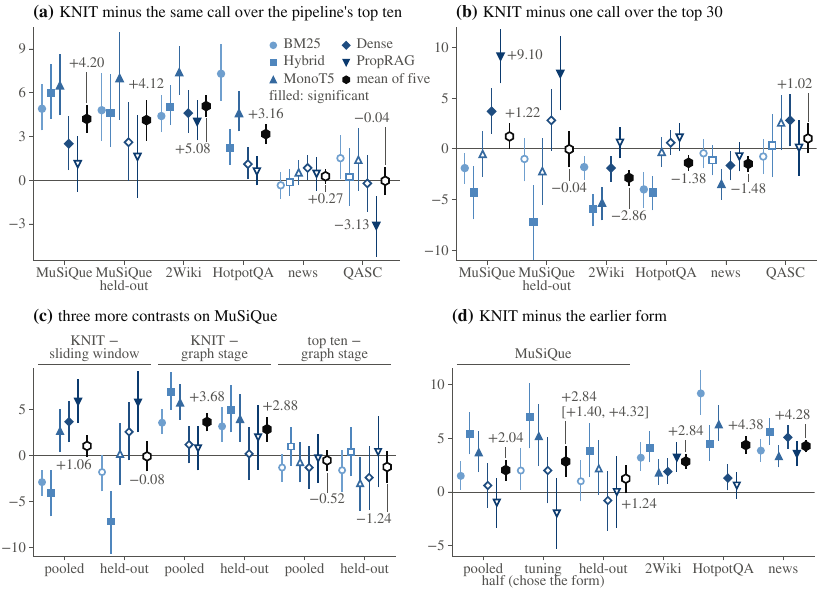}
\caption{\small\textbf{The reading stage against its controls.} Chain@5 differences, paired per question, with their 95\% intervals, a score interval for a pipeline and a question-level bootstrap for the five-pipeline mean (the hexagon); a filled mark is significant. (a) KNIT minus the same call handed the pipeline's own top ten in place of the graph stage's ten. (b) KNIT minus the same 32B model handed the top 30 in one call, on MuSiQue (both halves pooled, and its held-out half) and on the four corpora of Table~\ref{tab:j-listwise-xc}: 2WikiMultihopQA, HotpotQA, news and QASC. (c) On MuSiQue: KNIT minus the same model as the published sliding-window reranker over the top 30, KNIT minus the graph stage's own five, and the top-ten call minus those five. (d) KNIT minus the earlier form of the reading stage; the form was chosen on MuSiQue's tuning half, whose mean is the contrast that chose it. MuSiQue is read with both halves pooled and on its held-out half. Printed values are the means and two cells the body cites; the held-out corpora are also in Table~\ref{tab:j-listwise-xc}.}
\label{fig:app-calls}
\end{figure}

\paragraph{Where the deepest gold sits.} The gold each pipeline buries deepest is a
\emph{dependent} hop, whose sub-question refers to a previous answer, on
most questions of every pipeline: a rate of $0.64$ to $0.87$ against their share of all gold passages, $0.573$. The burial rests on depth and relevance: on the four pointwise pipelines a passage with the same features is rarely in the pool beside the buried hop.

\paragraph{What the graph stage brings in from below the cut.} At the frozen configuration and depth
30 the gold the graph stage pulls in from below a pipeline's own Top-5 is enriched in those
dependent hops: $68.4\%$ of it against a base rate of $48.9\%$ among all gold inside the pool
(Table~\ref{tab:j-dependent}); it is
computed from gold labels and is a diagnostic, not a rule. The brought-in interval and the base
interval are disjoint on four of the five pipelines; BM25's brought-in interval overlaps the base interval but not the interval of the gold it did not bring in. The pooled row is descriptive: its units are five
passes over the same $1{,}000$ questions and three of the five pipelines share a first stage, so the per-pipeline rows, not the pooled row, carry the evidence. The pooled set the analysis file names (the questions on which all five pipelines bring in at least one gold passage) is empty,
each pipeline bringing one in on $119$ to $168$ of $1{,}000$ questions and those sets barely
intersecting; the per-question excess in its place, $+2.73$ [$+2.09$, $+3.37$] dependent
passages per 100 questions, is a substitute chosen once that emptiness was found, a departure from the analysis file.

\begin{table}[htbp]
\centering
\scriptsize
\setlength{\tabcolsep}{4pt}
\caption{\textbf{What the graph stage brings in from below the cut.} Among the gold passages the
graph stage brings into its five from below the pipeline's own Top-5, inside the depth-30 pool, the
share that are dependent hops (a hop whose own sub-question names a previous answer through a
back-reference) against the share among all gold of the same pool and among the gold the stage
did not bring in. MuSiQue, frozen configuration, $1{,}000$ questions per pipeline; the unit is one
gold passage of one question of one pipeline and the intervals are exact Clopper--Pearson. The base
is restricted to gold inside the pool, because a passage outside it can be brought in by nothing.}
\label{tab:j-dependent}
\begin{tabular}{lrlllr}
\toprule
Pipeline & brought in & dependent, brought in & dependent, all gold in pool & dependent, the rest & lift \\
\midrule
BM25 & 173 & $47.4\%$ \ci{39.8}{55.1} & $37.8\%$ \ci{35.4}{40.2} & $36.7\%$ \ci{34.2}{39.2} & $1.25$ \\
Hybrid & 180 & $71.7\%$ \ci{64.5}{78.1} & $48.8\%$ \ci{46.6}{50.9} & $46.7\%$ \ci{44.4}{48.9} & $1.47$ \\
MonoT5 & 166 & $71.1\%$ \ci{63.5}{77.8} & $48.4\%$ \ci{46.2}{50.5} & $46.5\%$ \ci{44.2}{48.7} & $1.47$ \\
Dense & 153 & $83.7\%$ \ci{76.8}{89.1} & $50.7\%$ \ci{48.6}{52.8} & $48.3\%$ \ci{46.2}{50.5} & $1.65$ \\
PropRAG & 128 & $70.3\%$ \ci{61.6}{78.1} & $54.9\%$ \ci{52.9}{56.9} & $54.0\%$ \ci{52.0}{56.1} & $1.28$ \\
\midrule
Pooled, descriptive & 800 & $68.4\%$ \ci{65.0}{71.6} & $48.9\%$ \ci{47.9}{49.8} & $47.3\%$ \ci{46.3}{48.3} & $1.40$ \\
\bottomrule
\end{tabular}
\end{table}

\subsection{The earlier form: a judge over candidate sets}
\label{app:earlier-form}

The earlier form read whole candidate sets rather than single passages. The graph stage's own
search produced up to five of them, $S_1$ being the set the stage returns, and one judge call rated
each on a scale of $0$--$100$; a fixed rule combined that rating with the graph stage's own
objective, returned one set, and the reader answered from it.

\subsection{The same judge as a zero-shot listwise reranker}
\label{app:listwise}
KNIT's judge reads the graph stage's ten. The natural alternative hands the same model the pool
itself. We run the judge, Qwen2.5-32B-Instruct, as a zero-shot listwise
reranker~\citep{sun-2023-rankgpt}, its instruction rendered through the checkpoint's own chat
template, under greedy decoding, on the same top-30 pools of the five published pipelines on
MuSiQue. Two forms are read. \emph{Sliding window} is the published policy: a window of twenty at a
stride of ten, taken from the back of the list, two calls per question, its first five passages
kept. \emph{One call} shows all thirty passages at once and asks for the five that jointly answer
the question, the ask KNIT's judge is given over ten. No prompt is truncated: the longest one-call
prompt is 8{,}990 tokens against a budget of 12{,}288, and the longest sliding-window prompt
6{,}767 against 8{,}192.

Table~\ref{tab:j-listwise-levels} gives the levels and Figure~\ref{fig:app-calls}b and~c the
paired contrasts.
Averaged over the five pipelines neither form differs significantly from KNIT. The rule for reading this comparison names the held-out half as its primary comparison. On the held-out half, KNIT minus the one-call reranker is $-1.00$ \ci{-3.21}{+1.11} on BM25, $-7.20$ \ci{-10.98}{-3.56} on Hybrid, $-2.20$ \ci{-5.50}{+1.03} on MonoT5, $+2.80$ \ci{-0.19}{+5.90} on Dense and $+7.40$ \ci{+3.79}{+11.16} on PropRAG, $-0.04$ \ci{-1.84}{+1.76} over the five, and the reranker minus PropRAG's own Top-5 is $-2.40$ \ci{-6.56}{+1.73}, against $-4.90$ \ci{-7.89}{-1.94} with both halves pooled. The
sliding-window form leaves 4.6 to 7.6\% of its replies unparsed, above 5\% on three pipelines; an
unparsed reply leaves its window in the pipeline's order.

\begin{table}[htbp]
\centering\small
\caption{\textbf{KNIT beside a same-model listwise reranker.} Chain@5 on MuSiQue, $n = 1{,}000$ (both halves pooled). KNIT's judge keeps five of the graph stage's ten; the other three uses of the same Qwen2.5-32B-Instruct call read the pipeline's top 30 in one call, the published sliding-window form over the same 30 (two calls), and the pipeline's top 10. The last rows give prompt tokens and calls per question and the share of replies that could not be parsed, as ranges over the five pipelines; a dash marks a quantity that is undefined or was not read here.}
\label{tab:j-listwise-levels}
\scriptsize\setlength{\tabcolsep}{2pt}
\begin{tabular}{lrrrrrr}
\toprule
 & & & & \multicolumn{3}{c}{the same 32B model, reading} \\
\cmidrule(l){5-7}
Pipeline & Top-5 & graph stage & KNIT & 30, one call & 30, sliding & top 10 \\
\midrule
BM25 & 10.3 & 16.3 & 19.9 & 21.8 & 22.8 & 15.0 \\
Hybrid & 20.7 & 29.1 & 36.1 & 40.4 & 40.2 & 30.1 \\
MonoT5 & 24.9 & 34.2 & 40.0 & 40.5 & 37.3 & 33.5 \\
Dense & 38.2 & 45.7 & 46.9 & 43.2 & 43.2 & 44.4 \\
PropRAG & 53.9 & 57.3 & 58.1 & 49.0 & 52.2 & 57.0 \\
\quad mean & 29.6 & 36.5 & 40.2 & 39.0 & 39.1 & 36.0 \\
\midrule
prompt tokens / question & 0 & 0 & 1{,}718--1{,}896 & 4{,}625--5{,}213 & 6{,}325--7{,}076 & 1{,}643--1{,}841 \\
calls / question & 0 & 0 & 1.0 & 1.0 & 2.0 & 1.0 \\
unparsed replies & -- & -- & 0.1\%--0.9\% & 0.0\%--0.3\% & 4.6\%--7.6\% & 0.1\%--0.7\% \\
\bottomrule
\end{tabular}
\end{table}

\paragraph{The shortlist.} What the judge is handed matters as much as the call. Shown the
pipeline's own top ten in place of the graph stage's ten, the same call, with the same instruction,
completes $4.20$ fewer chains per hundred questions ($4.12$ on the held-out half), significantly on
both populations, and it does not pass the graph stage's own five, which call no model. The graph
stage's ten differ from the pipeline's top ten on $88.5$ to $96.0\%$ of questions, $91.6\%$ over the
five pipelines, with $1.75$ to $2.85$ of the ten drawn from below rank ten on average. They hold the
complete chain more often than the top ten on every pipeline, and the call converts that. Against the graph stage's own five, the call completes 351 chains they miss and breaks 167, over the five pipelines, and on Dense and PropRAG the two nearly cancel (Figure~\ref{fig:app-calls}c draws the five differences). The prompts of the two are the same size, 1{,}643 to 1{,}896 tokens. The same control was run on the four other corpora (Figure~\ref{fig:app-calls}a). The graph stage's ten are a better shortlist than the pipeline's own on the
Wikipedia corpora and not on the two outside it.

\paragraph{At the reader.} Of the reranker's two forms, the sliding window completes more chains on
the tuning half, and its selections were read by the 72B reader on the two
strongest pipelines under the reader settings of Appendix~\ref{app:downstream}. KNIT minus the
reranker is $+1.90$ [$-0.01$, $+3.86$] on PropRAG and $-0.90$ [$-2.81$, $+0.99$] on Dense, so
neither difference excludes zero: the gap in chain completion on these pipelines does not carry to
exact match.

\paragraph{The reranker on the corpora held out of the choice.} The one-call form was run, unchanged,
on QASC, on news, on 2WikiMultihopQA and on HotpotQA, with the rule for reading each outcome written before any cell was read (Table~\ref{tab:j-listwise-xc}).
On news, reading thirty passages buys the reranker $5.7$ to $8.1$ points over every pipeline's Top-5. Against KNIT it is $1.48$ points ahead pooled, \ci{-2.30}{-0.66} for KNIT minus the reranker, significantly on MonoT5 and Dense and not significantly different from it on the other three. On 2WikiMultihopQA the 30-passage reranker is above KNIT on four of the five pipelines, not significantly different from it on PropRAG. On this corpus the gap comes from depth: the chains held entirely within the thirty exceed those held within the graph stage's ten by $2.1$ to $6.1$ points, and each call completes nearly all of what it is shown. On HotpotQA the 30-passage reranker is above KNIT on the two weakest pipelines, and not significantly different from it on MonoT5, Dense and PropRAG. As on 2WikiMultihopQA the gap is depth where there is one: the chains held within the thirty exceed those within the graph stage's ten by $5.7$ and $6.2$ points on BM25 and Hybrid, and by $1.2$ to $3.3$ on the other three, where the two calls do not differ significantly.

\begin{table}[!htbp]
\centering
\scriptsize
\setlength{\tabcolsep}{2.5pt}
\renewcommand{\ci}[2]{{[$#1$, $#2$]}}
\caption{\textbf{The same judge as a one-call listwise reranker, on the corpora held out of the choice.} The reading stage's 32B model is handed each pipeline's top 30 in one call and asked for the best five, with the prompt, decoding and fallback rule of the MuSiQue cells of Appendix~\ref{app:listwise}. Chain@5 of the pipeline's own Top-5, of the reranker and of KNIT; then, paired per question with the score interval at $\alpha = 0.05$ (bold: significant), KNIT minus the reranker; last, prompt tokens a question, reranker and KNIT.}
\label{tab:j-listwise-xc}
\resizebox{\ifdim\width>\linewidth\linewidth\else\width\fi}{!}{\begin{tabular}{lrrrll}
\toprule
Pipeline & Top-5 & reranker & KNIT & KNIT $-$ reranker & tokens \\
\midrule
\multicolumn{6}{l}{\emph{QASC, science}, $n = 926$} \\
\midrule
BM25 & 13.71 & 21.71 & 20.95 & $-0.76$ \ci{-2.50}{+0.95} & 1{,}112 / 471 \\
Hybrid & 23.65 & 28.29 & 28.62 & $+0.32$ \ci{-2.78}{+3.43} & 1{,}112 / 472 \\
MonoT5 & 27.11 & 30.24 & 32.83 & $+2.59$ \ci{-0.12}{+5.33} & 1{,}120 / 479 \\
Dense & 31.75 & 30.13 & 32.94 & $\mathbf{+2.81}$ \ci{+0.25}{+5.40} & 1{,}118 / 475 \\
PropRAG & 27.97 & 29.37 & 29.48 & $+0.11$ \ci{-2.63}{+2.85} & 1{,}137 / 481 \\
\midrule
mean, five & & & & $+1.02$ \ci{-0.43}{+2.51} & \\
\midrule
\multicolumn{6}{l}{\emph{2WikiMultihopQA}, $n = 1{,}000$} \\
\midrule
BM25 & 32.80 & 45.90 & 44.10 & $\mathbf{-1.80}$ \ci{-3.04}{-0.74} & 4{,}574 / 1{,}832 \\
Hybrid & 41.40 & 62.30 & 56.40 & $\mathbf{-5.90}$ \ci{-7.64}{-4.43} & 5{,}026 / 1{,}936 \\
MonoT5 & 44.20 & 62.30 & 57.00 & $\mathbf{-5.30}$ \ci{-7.05}{-3.77} & 6{,}093 / 2{,}421 \\
Dense & 51.10 & 64.30 & 62.40 & $\mathbf{-1.90}$ \ci{-3.24}{-0.71} & 5{,}541 / 2{,}302 \\
PropRAG & 83.10 & 91.50 & 92.10 & $+0.60$ \ci{-0.94}{+2.17} & 7{,}571 / 2{,}630 \\
\midrule
mean, five & & & & $\mathbf{-2.86}$ \ci{-3.66}{-2.08} & \\
\midrule
\multicolumn{6}{l}{\emph{MultiHop-RAG, news}, $n = 2{,}255$} \\
\midrule
BM25 & 11.84 & 17.52 & 17.07 & $-0.44$ \ci{-1.90}{+1.01} & 5{,}274 / 1{,}933 \\
Hybrid & 13.57 & 20.75 & 19.65 & $-1.11$ \ci{-2.62}{+0.40} & 5{,}236 / 1{,}925 \\
MonoT5 & 11.53 & 19.33 & 15.88 & $\mathbf{-3.46}$ \ci{-5.00}{-1.94} & 5{,}191 / 1{,}910 \\
Dense & 10.07 & 18.18 & 16.54 & $\mathbf{-1.64}$ \ci{-3.11}{-0.19} & 5{,}195 / 1{,}906 \\
PropRAG & 11.62 & 18.23 & 17.47 & $-0.75$ \ci{-2.22}{+0.71} & 5{,}302 / 1{,}937 \\
\midrule
mean, five & & & & $\mathbf{-1.48}$ \ci{-2.30}{-0.66} & \\
\midrule
\multicolumn{6}{l}{\emph{HotpotQA}, $n = 1{,}000$} \\
\midrule
BM25 & 49.60 & 83.00 & 79.00 & $\mathbf{-4.00}$ \ci{-5.85}{-2.28} & 4{,}989 / 1{,}732 \\
Hybrid & 73.90 & 93.20 & 88.90 & $\mathbf{-4.30}$ \ci{-6.07}{-2.71} & 5{,}008 / 1{,}728 \\
MonoT5 & 74.50 & 91.90 & 91.60 & $-0.30$ \ci{-1.78}{+1.16} & 5{,}194 / 1{,}807 \\
Dense & 89.40 & 94.00 & 94.60 & $+0.60$ \ci{-0.57}{+1.83} & 5{,}033 / 1{,}776 \\
PropRAG & 94.90 & 95.50 & 96.60 & $+1.10$ \ci{-0.22}{+2.50} & 5{,}381 / 1{,}811 \\
\midrule
mean, five & & & & $\mathbf{-1.38}$ \ci{-2.16}{-0.58} & \\
\bottomrule
\end{tabular}}
\end{table}

\paragraph{Longer shortlists.} The reranker's lead comes from reading deeper, and a longer shortlist from the graph stage closes it at fewer tokens (Table~\ref{tab:j-shortlist}; the rule for reading this outcome was written before the runs). On the three corpora where the reranker led KNIT, both longer shortlists improve significantly on ten, and at least one of the two lengths closes the gap. The rule defines closing the gap as no longer trailing the reranker significantly while recovering at least half of KNIT's deficit. On HotpotQA both lengths close it, and on news both do and are significantly ahead. On 2WikiMultihopQA, the shortlist of 20 closes it, while 15 still trails by 0.96 points. These are five-pipeline means; per pipeline, the reranker stays significantly ahead on 2WikiMultihopQA's Hybrid and MonoT5 at both lengths and on HotpotQA's Hybrid at 15. These shortlists use 52 to 74\% of the reranker's prompt tokens. On MuSiQue and QASC, where the reranker did not lead, neither length moves the five-pipeline mean significantly. On MuSiQue the longer shortlists lift BM25 and Hybrid significantly, to level with the reranker at both lengths. They cost PropRAG 3.4 points at 15 and 5.0 at 20, so the five-pipeline mean stays where it was. At 20, the strongest pipelines on MuSiQue and QASC end slightly, though not significantly, below their own Top-5: PropRAG by 0.8 points on MuSiQue and Dense by 0.9 on QASC. At ten and at 15, every pipeline stays above its Top-5. The length of the shortlist thus trades tokens for accuracy, and ten is its cheapest setting.

\begin{table}[htbp]
\centering
\scriptsize
\setlength{\tabcolsep}{3pt}
\caption{\textbf{Longer shortlists for the same call.} The graph stage hands KNIT's call its 15 or 20 best passages instead of ten, and the call keeps five, with KNIT's instruction and decoding, on all 25 pairs. Five-pipeline means of Chain@5, then paired differences in points with question-level cluster-bootstrap intervals (bold: the interval excludes zero), beside the 30-passage reranker of Table~\ref{tab:j-listwise-xc} (MuSiQue: Table~\ref{tab:j-listwise-levels}); last, prompt tokens a question for ten, 15, 20 and the reranker.}
\label{tab:j-shortlist}
\begin{tabular}{llll}
\toprule
 & MuSiQue, $n = 1{,}000$ & 2WikiMultihopQA, $n = 1{,}000$ & HotpotQA, $n = 1{,}000$ \\
\midrule
\multicolumn{4}{l}{\emph{Chain@5, five-pipeline mean}} \\
KNIT's ten & $40.20$ & $62.40$ & $90.14$ \\
graph stage 15, same call & $40.48$ & $64.30$ & $91.30$ \\
graph stage 20, same call & $40.46$ & $64.86$ & $91.52$ \\
30-passage reranker & $38.98$ & $65.26$ & $91.52$ \\
\midrule
\multicolumn{4}{l}{\emph{Paired difference, points}} \\
15 $-$ ten & $+0.28$ \ci{-0.60}{+1.14} & $\mathbf{+1.90}$ \ci{+1.38}{+2.44} & $\mathbf{+1.16}$ \ci{+0.56}{+1.76} \\
20 $-$ ten & $+0.26$ \ci{-0.78}{+1.30} & $\mathbf{+2.46}$ \ci{+1.82}{+3.14} & $\mathbf{+1.38}$ \ci{+0.68}{+2.08} \\
15 $-$ reranker & $\mathbf{+1.50}$ \ci{+0.46}{+2.54} & $\mathbf{-0.96}$ \ci{-1.54}{-0.40} & $-0.22$ \ci{-0.80}{+0.38} \\
20 $-$ reranker & $\mathbf{+1.48}$ \ci{+0.58}{+2.38} & $-0.40$ \ci{-0.84}{+0.04} & $+0.00$ \ci{-0.46}{+0.46} \\
\midrule
prompt tokens a question & 1{,}827 / 2{,}642 / 3{,}438 / 4{,}940 & 2{,}224 / 3{,}282 / 4{,}241 / 5{,}761 & 1{,}771 / 2{,}639 / 3{,}502 / 5{,}121 \\
\bottomrule
\end{tabular}
\smallskip

\begin{tabular}{lll}
\toprule
 & MultiHop-RAG news, $n = 2{,}255$ & QASC, $n = 926$ \\
\midrule
\multicolumn{3}{l}{\emph{Chain@5, five-pipeline mean}} \\
KNIT's ten & $17.32$ & $28.96$ \\
graph stage 15, same call & $19.57$ & $29.46$ \\
graph stage 20, same call & $19.89$ & $28.86$ \\
30-passage reranker & $18.80$ & $27.95$ \\
\midrule
\multicolumn{3}{l}{\emph{Paired difference, points}} \\
15 $-$ ten & $\mathbf{+2.24}$ \ci{+1.69}{+2.80} & $+0.50$ \ci{-0.37}{+1.36} \\
20 $-$ ten & $\mathbf{+2.57}$ \ci{+1.87}{+3.27} & $-0.11$ \ci{-1.25}{+1.04} \\
15 $-$ reranker & $\mathbf{+0.76}$ \ci{+0.10}{+1.43} & $\mathbf{+1.51}$ \ci{+0.32}{+2.72} \\
20 $-$ reranker & $\mathbf{+1.09}$ \ci{+0.51}{+1.68} & $+0.91$ \ci{-0.06}{+1.88} \\
\midrule
prompt tokens a question & 1{,}922 / 2{,}758 / 3{,}593 / 5{,}240 & 476 / 637 / 798 / 1{,}120 \\
\bottomrule
\end{tabular}
\end{table}

Table~\ref{tab:j-two-by-two} crosses the graph stage with the reading call on all 25 pairs.

\begin{table}[htbp]
\centering
\footnotesize
\setlength{\tabcolsep}{4pt}
\caption{\textbf{The two stages crossed.} Per corpus, the effect of the graph stage alone and after the reading call, the effect of the call on the Top-10 and after the graph stage, and their interaction, in Chain@5 points with intervals; bold marks an interval that excludes zero. KNIT is the graph stage followed by the call; the call alone is run on the pipeline's Top-10. The interaction is the effect of the call after the graph stage minus its effect on the Top-10 alone, which equals the same difference for the graph stage; a negative value means the two overlap. The decomposition is exploratory: it was defined after the cells it combines were read.}
\label{tab:j-two-by-two}
\begin{tabular}{llll}
\toprule
Contrast & MuSiQue & 2WikiMultihopQA & HotpotQA \\
\midrule
graph stage alone $-$ Top-5 & $\mathbf{+6.92}$ \ci{+5.86}{+8.00} & $\mathbf{+5.96}$ \ci{+5.10}{+6.86} & $\mathbf{+7.14}$ \ci{+6.10}{+8.20} \\
KNIT $-$ graph stage alone & $\mathbf{+3.68}$ \ci{+2.66}{+4.70} & $\mathbf{+5.92}$ \ci{+5.10}{+6.78} & $\mathbf{+6.54}$ \ci{+5.60}{+7.50} \\
call on Top-10 $-$ Top-5 & $\mathbf{+6.40}$ \ci{+5.38}{+7.42} & $\mathbf{+6.80}$ \ci{+5.96}{+7.66} & $\mathbf{+10.52}$ \ci{+9.48}{+11.58} \\
KNIT $-$ call on Top-10 & $\mathbf{+4.20}$ \ci{+3.26}{+5.16} & $\mathbf{+5.08}$ \ci{+4.36}{+5.84} & $\mathbf{+3.16}$ \ci{+2.48}{+3.84} \\
interaction & $\mathbf{-2.72}$ \ci{-3.74}{-1.70} & $\mathbf{-0.88}$ \ci{-1.64}{-0.12} & $\mathbf{-3.98}$ \ci{-4.98}{-3.00} \\
\bottomrule
\end{tabular}
\smallskip

\begin{tabular}{lll}
\toprule
Contrast & MultiHop-RAG news & QASC \\
\midrule
graph stage alone $-$ Top-5 & $\mathbf{+0.76}$ \ci{+0.28}{+1.25} & $\mathbf{+2.70}$ \ci{+1.68}{+3.76} \\
KNIT $-$ graph stage alone & $\mathbf{+4.83}$ \ci{+4.23}{+5.45} & $\mathbf{+1.43}$ \ci{+0.22}{+2.61} \\
call on Top-10 $-$ Top-5 & $\mathbf{+5.33}$ \ci{+4.72}{+5.95} & $\mathbf{+4.17}$ \ci{+3.07}{+5.29} \\
KNIT $-$ call on Top-10 & $+0.27$ \ci{-0.23}{+0.76} & $-0.04$ \ci{-1.02}{+0.93} \\
interaction & $-0.50$ \ci{-1.06}{+0.06} & $\mathbf{-2.74}$ \ci{-3.89}{-1.60} \\
\bottomrule
\end{tabular}
\end{table}

\section{Downstream, at the frozen configuration}
\label{app:downstream}

The reader results behind Table~\ref{tab:downstream} are the frozen configuration measured at two reader sizes, 72B as the primary and 7B for the direction of the reader-size
trend, on every MuSiQue pipeline (Figure~\ref{fig:app-reader}); the 72B reader accuracy row of Table~\ref{tab:matrix} uses the same 72B reader on every corpus.

\begin{table}[!htbp]
\centering
\caption{\small\textbf{Downstream contrasts.} PropRAG on MuSiQue unless a row says otherwise; $n = 1{,}000$ with MuSiQue's two halves pooled, paired per question, reader 72B and judge 32B unless stated. $n_{10}$ counts the questions only the first arm answers correctly and $n_{01}$ those only the second does; the interval is Tango's score interval, and bold marks a significant one; a $p$ below $10^{-3}$ is printed as a bound. RS = reading stage, GS = graph stage, KNIT = GS + RS, EM = exact match; token F1 agrees with exact match on every row it was computed for.}
\label{tab:downstream}
\scriptsize
\setlength{\tabcolsep}{1pt}
\begin{tabular}{l l l}
\toprule
Contrast, metric & $\Delta$ [95\% CI] & $n_{10}/n_{01}$, $p$ \\
\midrule
\multicolumn{3}{l}{\emph{Primary}} \\
KNIT (GS + RS, 32B judge) vs.\ Top-5, EM & $\mathbf{+3.90}$ \ci{+1.83}{+6.05} & 77/38, $<\!10^{-3}$ \\
\quad KNIT vs.\ GS, EM & $\mathbf{+2.30}$ \ci{+0.20}{+4.45} & 69/46, $0.040$ \\
\quad GS vs.\ Top-5, EM & $+1.60$ \ci{-0.09}{+3.35} & 45/29, $0.081$ \\
\midrule
\multicolumn{3}{l}{\emph{Secondary}} \\
KNIT vs.\ Top-5, EM, Dense & $\mathbf{+4.40}$ \ci{+2.27}{+6.61} & 83/39, $<\!10^{-4}$ \\
\quad GS vs.\ Top-5, EM, Dense & $\mathbf{+3.80}$ \ci{+2.03}{+5.69} & 62/24, $<\!10^{-4}$ \\
\quad KNIT vs.\ GS, EM, Dense & $+0.60$ \ci{-1.30}{+2.52} & 49/43, $0.602$ \\
Provence (rerank head) vs.\ Top-5, EM & $\mathbf{-7.90}$ \ci{-10.48}{-5.41} & 46/125, $<\!10^{-4}$ \\
Set-Encoder vs.\ Top-5, EM, median draw & $\mathbf{-10.70}$ \ci{-13.27}{-8.26} & 33/140, $<\!10^{-4}$ \\
\bottomrule
\end{tabular}
\end{table}

\subsection{KNIT at the reader}
\label{app:k-knit}

\begin{figure}[t]
\centering
\includegraphics[width=\textwidth]{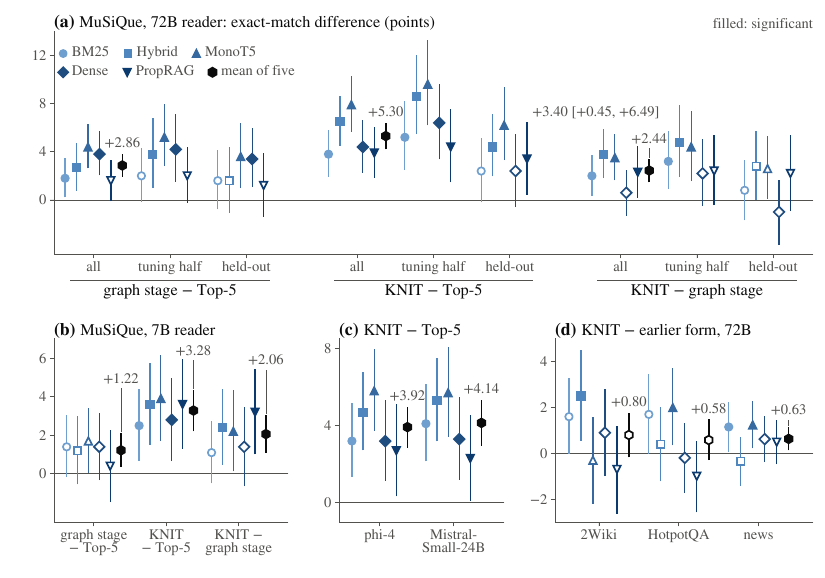}
\caption{\small\textbf{KNIT at the reader.} Exact-match differences in points, paired per question (the benchmark's token-overlap accuracy on news), with the 95\% score interval; filled marks are significant, and the hexagon is the five-pipeline mean with its question-level bootstrap interval. (a) MuSiQue at the 72B reader: the graph stage over the Top-5, KNIT over the Top-5 and KNIT over the graph stage, on all 1{,}000 questions, on the tuning half, on which the configuration was chosen, and on the held-out half. (b) The same three contrasts at the 7B reader, on all 1{,}000. (c) KNIT over the Top-5 on MuSiQue under phi-4 and Mistral-Small-24B. (d) KNIT over the earlier form of its reading stage at the 72B reader; KNIT over the Top-5 on these corpora is Figure~\ref{fig:app-cells}d.}
\label{fig:app-reader}
\end{figure}

Each pipeline's Top-5, graph-stage and KNIT selections were read by the same reader under the same
prompt, answer budget and greedy decoding, on one card class. Figure~\ref{fig:app-reader} shows MuSiQue at the 72B and 7B readers, two readers from other model families, and KNIT against the earlier form of its reading stage on 2WikiMultihopQA, HotpotQA and news at 72B; Figure~\ref{fig:app-cells}d shows KNIT against the Top-5 at the 72B reader on every corpus.

Over the five MuSiQue pipelines
the two-stage gain rises by $0.87$ exact-match points per natural-log unit of reader parameters
between 7B and 72B [$0.33$, $1.41$], the graph stage's own gain by $0.70$ [$0.29$, $1.12$], a slope that does not depend on the reading stage's form, and the
reading stage's increment by $0.16$ [$-0.34$, $+0.68$], an interval that covers zero. Two reader sizes give a direction, not a trend.

At the 72B reader, KNIT's five passages are $3.60$ exact-match points above PropRAG's own top ten [$+1.48$,
$+5.80$], while the pipeline's ten are $0.30$ above its five [$-1.71$, $+2.32$].

Every reader cell of the frozen configuration ran on one card class (NVIDIA A40, four cards per allocation, fp16
weights sharded across them), because a change of card class was measured here to change up to 7 of 1{,}000 raw generations (36 of 15{,}000 over fifteen arms). Every reader value here, except those of Table~\ref{tab:k-order}, uses the selector's own passage order. Passage order is a nuisance factor a set selection cannot fix. Under the earlier configuration, shuffling the order in which the passages reach the reader took the primary contrast of that configuration's reader study to $+1.70$ [$-0.15$, $+3.60$], not significant. That contrast is the two-stage form over the Top-5 at the 72B reader. At the frozen configuration we reran the main reader contrast with each question's five passages in three seeded random orders, with the rule for reading it written before the runs (Table~\ref{tab:k-order}). Averaged over the orders, KNIT's gain over the Top-5 is $+4.63$ [$+3.64$, $+5.65$] over the five pipelines, against $+5.30$ in the selector's own order. The gain is significant on all five pipelines and in each order alone.

\begin{table}[htbp]
\centering
\scriptsize
\setlength{\tabcolsep}{3pt}
\caption{\textbf{The reader gain under shuffled passage order.} MuSiQue, 72B reader, $n = 1{,}000$ questions per pipeline, frozen configuration. Each question's five passages, from the Top-5 and from KNIT, reach the reader in three seeded random orders. Exact match in \%, averaged over the three orders; then KNIT minus the Top-5. Over the three orders, a question counts as answered when it is answered in at least two of them, with the score interval (bold: exact McNemar $p < 0.05$); the five-pipeline row is the mean of the order-averaged differences, with a question-level cluster-bootstrap interval (bold: it excludes zero). Then the difference in each order alone, and in the selector's own order.}
\label{tab:k-order}
\begin{tabular}{lrrlrrrr}
\toprule
 & & & \multicolumn{5}{c}{KNIT $-$ Top-5, exact-match points} \\
\cmidrule(l){4-8}
Pipeline & Top-5 & KNIT & three orders & order 0 & order 1 & order 2 & own order \\
\midrule
BM25 & $18.63$ & $22.10$ & $\mathbf{+3.3}$ \ci{+1.42}{+5.27} & $\mathbf{+3.9}$ & $\mathbf{+3.6}$ & $\mathbf{+2.9}$ & $\mathbf{+3.80}$ \\
Hybrid & $23.80$ & $30.23$ & $\mathbf{+5.5}$ \ci{+3.39}{+7.72} & $\mathbf{+6.9}$ & $\mathbf{+6.6}$ & $\mathbf{+5.8}$ & $\mathbf{+6.50}$ \\
MonoT5 & $26.83$ & $33.20$ & $\mathbf{+7.0}$ \ci{+4.80}{+9.32} & $\mathbf{+7.6}$ & $\mathbf{+5.7}$ & $\mathbf{+5.8}$ & $\mathbf{+7.90}$ \\
Dense & $32.10$ & $35.87$ & $\mathbf{+3.7}$ \ci{+1.61}{+5.87} & $\mathbf{+4.8}$ & $\mathbf{+3.1}$ & $\mathbf{+3.4}$ & $\mathbf{+4.40}$ \\
PropRAG & $38.87$ & $42.00$ & $\mathbf{+3.4}$ \ci{+1.37}{+5.51} & $\mathbf{+3.4}$ & $\mathbf{+3.2}$ & $\mathbf{+2.8}$ & $\mathbf{+3.90}$ \\
\midrule
mean, five & $28.05$ & $32.68$ & $\mathbf{+4.63}$ \ci{+3.64}{+5.65} & $\mathbf{+5.32}$ & $\mathbf{+4.44}$ & $\mathbf{+4.14}$ & $\mathbf{+5.30}$ \\
\bottomrule
\end{tabular}
\end{table}

The main reader is Qwen2.5-72B-Instruct and the judge is Qwen2.5-32B-Instruct, one model
family, so the downstream reading could be measuring that family's tokenizer and alignment.

Two open-weight readers from other
families, Mistral-Small-24B-Instruct~\citep{mistral-2025-small3} and phi-4~\citep{abdin-2024-phi4},
answer from the same stored selections under the same system message, greedy decoding and SQuAD
exact-match scorer. Each message is rendered through the checkpoint's own chat template, so the rendered prompt differs between readers by construction; every contrast is KNIT's selection minus the pipeline's own Top-5 within one reader, and no contrast between readers is computed. These are checks beside the main reader: they replace no number and enter no pooled statistic of the body. The judge was not varied: it is the 32B model of the main reader's family throughout.

\paragraph{Chain completion and the reader's answer.} Table~\ref{tab:k-chain-worth} joins,
question by question, the chain completion of the Top-5 and of KNIT with the reader's correctness
under each. On the Wikipedia corpora the reader answers $54$ to $66\%$ of the questions whose chain the
Top-5 completes and $14$ to $33\%$ of the rest (2WikiMultihopQA's PropRAG, whose Top-5 completes $83\%$
of chains, is the exception, at $58.5$ against $48.5$), so on 14 of the 15 Wikipedia pairs a completed chain goes with $26$ to $44$ more exact-match points. Across the Wikipedia corpora the questions whose chain KNIT
completes or breaks carry $63$ to $93\%$ of the exact-match gain on thirteen of the fifteen cells; on PropRAG's
two cells outside MuSiQue the unchanged-chain questions take back most or all of what the completed
ones add. On news the order reverses. The reader answers $77$ to $79\%$ of the questions whose chain is
incomplete and $70$ to $73\%$ of those the Top-5 completes. The questions whose chain KNIT completes
are answered at about the same rate before and after, and almost
the whole of the small news gain comes from questions whose chain status did not change. On news,
whether the annotated chunks are read together is not what decides the reader's answer. Most news questions can be answered with a yes or a no. By the benchmark's own question types, 1{,}343 of the 2{,}255 are comparison or temporal questions with that answer.

\begin{table}[!htbp]
\centering
\scriptsize
\setlength{\tabcolsep}{3pt}
\caption{\textbf{Chain completion and the 72B reader's answer.} For each cell of Table~\ref{tab:matrix} read at the 72B reader: chain completion and reader accuracy (exact match on Wikipedia, the benchmark's token-overlap accuracy on news, accuracy on QASC's eight-way questions) under the pipeline's own Top-5 and under KNIT; the reader's accuracy under the Top-5 on the questions whose chain the Top-5 completes and on those it does not; the number of questions whose chain KNIT completes and the Top-5 does not, and the reverse; and, of the chains KNIT completes, the share the reader had already answered under the Top-5 and the share it answers with the chain. Percentages are of questions; the completes and breaks columns are counts.}
\label{tab:k-chain-worth}
\resizebox{\ifdim\width>\linewidth\linewidth\else\width\fi}{!}{\begin{tabular}{lrrrrrrrr}
\toprule
Pipeline & Chain@5 & reader & \multicolumn{2}{c}{reader, Top-5, chain} & \multicolumn{2}{c}{chains KNIT} & \multicolumn{2}{c}{of those completed, answered} \\
& Top-5$\to$KNIT & Top-5$\to$KNIT & complete & incomplete & completes & breaks & before & after \\
\midrule
\multicolumn{9}{l}{\emph{MuSiQue}, $n = 1{,}000$} \\
BM25 & 10.3{$\to$}19.9 & 18.8{$\to$}22.6 & 56.3 & 14.5 & 97 & 1 & 23.7 & 52.6 \\
Hybrid & 20.7{$\to$}36.1 & 24.2{$\to$}30.7 & 54.1 & 16.4 & 166 & 12 & 24.1 & 55.4 \\
MonoT5 & 24.9{$\to$}40.0 & 27.3{$\to$}35.2 & 55.4 & 18.0 & 170 & 19 & 25.9 & 57.1 \\
Dense & 38.2{$\to$}46.9 & 31.9{$\to$}36.3 & 55.5 & 17.3 & 134 & 47 & 14.9 & 44.8 \\
PropRAG & 53.9{$\to$}58.1 & 39.2{$\to$}43.1 & 56.0 & 19.5 & 100 & 58 & 27.0 & 57.0 \\
\midrule
\multicolumn{9}{l}{\emph{2WikiMultihopQA}, $n = 1{,}000$} \\
BM25 & 32.8{$\to$}44.1 & 40.5{$\to$}44.0 & 65.2 & 28.4 & 113 & 0 & 23.9 & 49.6 \\
Hybrid & 41.4{$\to$}56.4 & 42.0{$\to$}49.0 & 61.6 & 28.2 & 150 & 0 & 12.0 & 48.0 \\
MonoT5 & 44.2{$\to$}57.0 & 41.7{$\to$}47.7 & 59.5 & 27.6 & 130 & 2 & 10.0 & 49.2 \\
Dense & 51.1{$\to$}62.4 & 45.7{$\to$}49.9 & 58.5 & 32.3 & 117 & 4 & 9.4 & 44.4 \\
PropRAG & 83.1{$\to$}92.1 & 56.8{$\to$}57.8 & 58.5 & 48.5 & 95 & 5 & 50.5 & 70.5 \\
\midrule
\multicolumn{9}{l}{\emph{HotpotQA}, $n = 1{,}000$} \\
BM25 & 49.6{$\to$}79.0 & 49.1{$\to$}57.2 & 65.3 & 33.1 & 302 & 8 & 41.4 & 66.6 \\
Hybrid & 73.9{$\to$}88.9 & 54.6{$\to$}60.4 & 66.0 & 22.2 & 159 & 9 & 26.4 & 57.9 \\
MonoT5 & 74.5{$\to$}91.6 & 55.5{$\to$}62.0 & 64.6 & 29.0 & 172 & 1 & 32.6 & 65.7 \\
Dense & 89.4{$\to$}94.6 & 60.4{$\to$}62.6 & 65.0 & 21.7 & 64 & 12 & 25.0 & 59.4 \\
PropRAG & 94.9{$\to$}96.6 & 62.2{$\to$}61.7 & 64.1 & 27.5 & 34 & 17 & 32.4 & 52.9 \\
\midrule
\multicolumn{9}{l}{\emph{news}, $n = 2{,}255$} \\
BM25 & 11.8{$\to$}17.1 & 76.7{$\to$}77.6 & 72.7 & 77.2 & 157 & 39 & 72.0 & 74.5 \\
Hybrid & 13.6{$\to$}19.6 & 77.6{$\to$}77.6 & 72.2 & 78.5 & 190 & 53 & 75.3 & 76.3 \\
MonoT5 & 11.5{$\to$}15.9 & 77.1{$\to$}78.3 & 70.4 & 77.9 & 141 & 43 & 78.0 & 78.0 \\
Dense & 10.1{$\to$}16.5 & 78.0{$\to$}78.4 & 71.8 & 78.6 & 167 & 21 & 74.9 & 75.4 \\
PropRAG & 11.6{$\to$}17.5 & 77.1{$\to$}78.8 & 72.5 & 77.7 & 180 & 48 & 73.9 & 76.1 \\
\midrule
\multicolumn{9}{l}{\emph{QASC}, $n = 926$} \\
BM25 & 13.7{$\to$}21.0 & 90.3{$\to$}89.3 & 99.2 & 88.9 & 73 & 6 & 90.4 & 95.9 \\
Hybrid & 23.7{$\to$}28.6 & 89.7{$\to$}90.4 & 98.2 & 87.1 & 84 & 38 & 88.1 & 98.8 \\
MonoT5 & 27.1{$\to$}32.8 & 89.5{$\to$}89.2 & 97.6 & 86.5 & 104 & 51 & 88.5 & 98.1 \\
Dense & 31.7{$\to$}32.9 & 90.5{$\to$}90.3 & 98.3 & 86.9 & 78 & 67 & 92.3 & 96.2 \\
PropRAG & 28.0{$\to$}29.5 & 90.6{$\to$}90.0 & 98.5 & 87.6 & 78 & 64 & 91.0 & 94.9 \\
\bottomrule
\end{tabular}}
\end{table}

\subsection{The analysis file}
\label{app:k-analysis-file}

The downstream grid is named in one analysis file. Its sha256 is \texttt{1d5b5ec4\ldots44e02}, and the reader scripts take their thresholds from it.

The file fixes two pipelines, and on them it fixes two further things. The first is the primary contrast: KNIT (both stages) against the Top-5 at the 72B reader in exact match, paired McNemar at
$n = 1{,}000$, which the frozen configuration puts at $+3.90$ [$+1.83$, $+6.05$] on PropRAG
(Table~\ref{tab:downstream}). The second is how each outcome is to be interpreted.

The same file fixes a reader-size test in advance: the per-tier gain of the reading stage over the graph
stage, its slope across $\log$ reader size, and an interaction term. The frozen configuration's slope above
covers zero, so the data do not show that the reading stage's gain depends on the reader's size. The interaction
term, which would test whether the reading stage needs an LLM at least as capable as the reader, is not evaluated
at the frozen configuration.

The non-Qwen reader the analysis file names has licence-gated weights and was not run, so the file's
check of the reader-size test in a second model family has no cell, and every series of reader sizes
it governs uses one model family; two ungated readers from
other families are shown in Figure~\ref{fig:app-reader}c.

\subsection{The released plug-ins at the reader}
\label{app:plugins-downstream}

The two released plug-ins were read at the 72B reader on PropRAG in the top-$k$ truncation's position, their
depth-30 selections (Appendix~\ref{app:plugins}; Set-Encoder at its median draw) against the pipeline's
own Top-5 on the same 1{,}000 questions under the reader conditions of
Section~\ref{app:k-knit}; only Provence's reranking head is read, since its sentence-level
pruner cannot move a passage-id metric.

\subsection{A family-wise reading of the printed exact-match contrasts}
\label{app:multiplicity}

The family is
Table~\ref{tab:downstream}'s eight MuSiQue contrasts. Under Holm's family-wise bound at $0.05$ five of the
eight survive; the other three are PropRAG's reading-stage step ($p = 0.040$, significant on its own test but not at the family-wise bound of $0.05/3$) and two contrasts not significant on their own tests, PropRAG's graph stage alone and Dense's reading-stage step.

\section{The two corpora outside Wikipedia}
\label{app:nonwiki}

\begin{figure}[t]
\centering
\includegraphics[width=\textwidth]{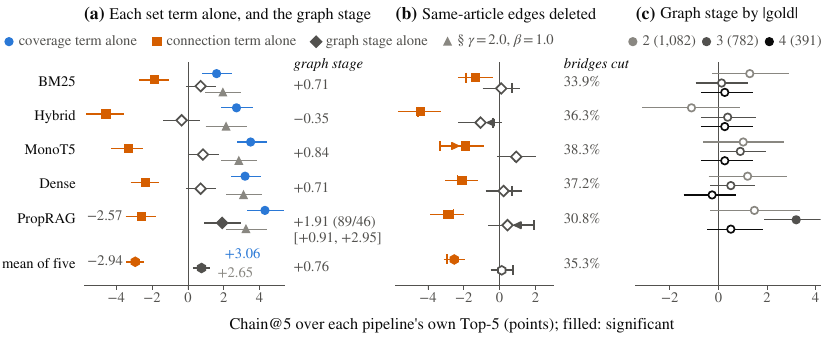}
\caption{\small\textbf{On news the two set terms move in opposite directions, and deleting same-article edges does not change that.} Chain@5 over each pipeline's own Top-5 at the frozen configuration (MultiHop-RAG, $n = 2{,}255$), with the 95\% score interval; filled marks are significant. (a) The coverage term alone and the connection term alone; the frozen graph stage alone, its values at the right (PropRAG's with its interval and discordant split); and the same stage at $\gamma = 2.0$, $\beta = 1.0$ (\S), shown for comparison only. (b) Every bridge edge whose two pool rows share a normalised title deleted: each series runs from a tick, with every edge kept, to a mark with its interval, without those edges; the share of bridges cut is at the right. (c) The frozen graph stage by gold cardinality, with each stratum's question count; a mark at the end of its interval is a stratum whose discordant questions all fall one way. Hexagons are five-pipeline means with question-level bootstrap intervals; the coverage and \S{} means are printed without one. Table~\ref{tab:m-mask-pooled} gives what the mask moves, pooled.}
\label{fig:news-terms}
\end{figure}

Three of the paper's five corpora are built on Wikipedia. The other two are: a corpus of science facts, read in
Section~\ref{app:qasc}, and a news
collection~\citep{tang-2024-multihoprag}, re-chunked at 100 words with $12\%$ overlap: 12{,}389
passages at a mean of $97.2$ words over 609 articles, and 2{,}255 questions with gold passages. The benchmark
ships no proposition graph and a capitalised-span entity index is not what the Wikipedia rows
read, so a graph was extracted here with the same builder, prompt and extraction tier, giving
87{,}236 propositions, 61{,}631 entities and 153{,}184 incidences over those passages; the rows
below read it. Every question carries 2 to 4 gold rows, so the $|\mathrm{gold}| \le 5$
primary stratum the analysis file names is the whole question set and Chain@5 is attainable
everywhere; the uncapped control that file also asks for, Chain@$|\mathrm{gold}|$, is not defined
for an unordered five-passage set, and the $|\mathrm{gold}|$ strata of
Figure~\ref{fig:news-terms}c stand in for it, a departure from that file as written.

The rule for this corpus is in its analysis file. The graph stage alone is significantly up on PropRAG, run over the graph extracted here, at $+1.91$ \ci{+0.91}{+2.95} on an 89/46 discordant split from a Top-5 of
$11.62$. The four graph-less pipelines are at $+0.71$, $-0.35$, $+0.84$ and $+0.71$, every interval covering zero
(Figure~\ref{fig:app-cells}b).

\noindent
The marks labelled $\S$ in Figure~\ref{fig:news-terms}a re-read the same cells at $\gamma = 2.0$,
$\beta = 1.0$. Under the
frozen configuration PropRAG is significant on news and no graph-less news pipeline
is; under the $\S$ tuple all four
graph-less news pipelines are significant; the same constants leave PropRAG on MuSiQue not significant (Table~\ref{tab:e-candidates}).

\subsection{The mechanism, measured by the arms the analysis file names}
\label{app:nonwiki-mechanism}

The analysis file fixes two arms and one diagnostic. The gain available here is the coverage term's, net of a connection term that is significantly down on all five pipelines (Figure~\ref{fig:news-terms}). Raising the connection weight and halving the coverage weight, which is what the frozen configuration does relative to the earlier-constants candidate ($\gamma = 2.0$, $\beta = 1.0$), moves the four graph-less cells from significant to not significant.

\emph{The comparison the graph stage actually makes fails.} The diagnostic reads four of the five pipelines: BM25, Hybrid, MonoT5 and Dense. A selection only ever compares passages within one question, and there the mean within-question AUC of the edge weight separating gold pairs from the rest is below $0.5$ on five of their eight pipeline-by-depth cells.

\emph{A question's strongest bridge is a gold pair below chance.} One fixed pool is read first:
the top 20 passages by TF-IDF cosine for each of the 2{,}255 questions, 428{,}450 pairs in all. In
the pool of a question with two or more gold passages, gold-gold pairs are $0.7\%$ of the pairs, and on the proposition graph such a question's strongest
bridge is a gold pair $0.2\%$ of the time. That is a lift of $0.33$ over the prior (computed before rounding), and the lift is
below $1$ on each of the four pipelines at every depth ($0.29$ to $0.90$). The same lift is $1.43$ on the capitalised-span
substrate and $13.91$ on MuSiQue's proposition graph.

\emph{The strongest bridge is a same-article pair most of the time.} On the fixed pool, replacing
the capitalised-span entity index with the proposition graph moves the share of questions whose
strongest bridge is a same-article pair from $71.7\%$ to $68.3\%$, and the pooled AUC from $0.546$
to $0.573$. The same edge builder on MuSiQue's proposition graph over PropRAG's pools gives
$25.4\%$ and $0.702$, on a different corpus and pool. The reason is in the corpus: $96.2\%$ of the gold pairs of the fixed pool are
cross-article ($95.0$ to $96.5\%$ across the eight pipeline cells), while overlapping 100-word
windows of one article repeat its names. Adjacent chunks are therefore bridged $80.0\%$ of the
time, and $34.5\%$ of all bridged pairs sit inside one article against $3.8\%$ of gold pairs.

\paragraph{Every passage has propositions.} All
12{,}389 passages carry at least one proposition (mean $7.04$, median $7$) and no gold row of any
question lacks one, so the failure is not an extraction hole.

\paragraph{Scope of the diagnostic.} This is a property of the corpus and graph pair
measured here, not of the extraction step alone: the entity substrate was replaced, the
question-entity exclusion was widened by aliases, and the same-article concentration survived
both. A different chunking is not measured, and the $80.0\%$ adjacency figure follows directly from the $12\%$ overlap of these chunks. On the one pipeline the graph stage lifts,
the coverage term carries the gain against a connection term at
$-2.57$ on its own. The deletion test of Appendix~\ref{app:deletion} has no cell on this corpus: MultiHop-RAG
carries no hop labels, so neither the antecedent nor the dependent hop is defined here, and we cannot test for a positive excess on news, which would have argued against coverage transferring while connection does not.

\paragraph{The same-article concentration is not what costs the connection term its points.} The
measurements above hold at the frozen depth; the next one tests whether they explain the cost. Deleting every bridge edge whose two pool rows carry the same normalised title cuts a mean of $35.3\%$ of a pipeline's bridges, confirming the $34.5\%$ above at this depth, and moves the connection-only arm's selection on more than half the questions. The term is still significantly down on all five pipelines (Figure~\ref{fig:news-terms}b) and the recovery covers zero (Table~\ref{tab:m-mask-pooled}). What the mask does cost is the full graph stage's
one significant news gain: PropRAG's $+1.91$ falls to an interval covering zero and the pooled
stage changes by $-0.64$ \ci{-1.13}{-0.16}, so the same-article edges carry something the full stage
uses. The same mask on MuSiQue cuts a far smaller share of that corpus's bridges and moves its full graph stage by $-0.34$ \ci{-0.80}{+0.12}, about as far as the mask moves news's connection-only arm ($+0.41$ \ci{-0.02}{+0.83}) and in the other direction; neither interval excludes zero, so
the mask is not repairing news selectively. This run is exploratory: it was designed after the rows
above were read, and it replaces no number of the frozen configuration.

\begin{table}[htbp]
\centering\scriptsize\setlength{\tabcolsep}{3pt}
\caption{\textbf{What the same-article mask moves, pooled.} Chain@5 pooled over the five pipelines with the question-level bootstrap; the coverage-only arm, which leaves out the connection term, is a check on the masked run, and bold marks an interval excluding zero.}
\label{tab:m-mask-pooled}
\begin{tabular}{llll}
\toprule
Corpus and arm & masked $-$ unmasked, pooled & selections moved & bridges cut \\
\midrule
news, connection only & $+0.41$ \ci{-0.02}{+0.83} & 1{,}330--1{,}622 of 2{,}255 & $30.8$--$38.3\%$ \\
news, full graph stage & $\mathbf{-0.64}$ \ci{-1.13}{-0.16} & 1{,}277--1{,}535 of 2{,}255 & $30.8$--$38.3\%$ \\
news, coverage only (check) & $+0.04$ \ci{-0.00}{+0.08} & 2--23 of 2{,}255 & $30.8$--$38.3\%$ \\
MuSiQue, full graph stage & $-0.34$ \ci{-0.80}{+0.12} & 187--208 of 1{,}000 & $7.0$--$8.5\%$ \\
\bottomrule
\end{tabular}
\end{table}

\subsection{A science corpus}
\label{app:qasc}

QASC~\citep{khot-2020-qasc} is the second corpus outside Wikipedia, and unlike the news collection it
is made of single sentences. Each of its grade-school science questions is annotated with the two
facts whose composition answers it. We read all 926 validation questions. The benchmark's retrieval
corpus of 17 million sentences is out of reach for a graph that costs one LLM call per passage, so the
corpus here is closed: the 7{,}671 distinct facts the training and validation questions are annotated
with, $8.95$ words on average, none with a title. The query is the question text alone; the eight
answer choices go to the reader only. Gold is the two annotated facts, so Chain@5 asks for both among
the five selected, as on the other corpora. The graph was extracted with the builder, prompt and
extraction tier of the news graph and holds 10{,}206 propositions and 7{,}298 entities; with no
titles, the title bonus of the relevance term fires on no passage. How the results would be
read was written into the analysis file before the corpus was assembled: every question, the frozen
configuration, KNIT against each pipeline's own Top-5 as the primary contrast, the graph stage alone
and the control below as secondary contrasts, and how each outcome would be read. Nothing was
tuned on this corpus. Table~\ref{tab:q-qasc} gives every cell. KNIT is significantly above the Top-5 on BM25, Hybrid and
MonoT5 and lowers no pipeline. On Dense and PropRAG, whose own Top-5 are the two highest on this
corpus, its gain is not significant. The graph
stage alone gains $+2.70$ \ci{+1.68}{+3.76}, significantly on the same three pipelines, and here the
connection term carries it: run alone it gains $+1.75$ \ci{+0.73}{+2.79} and the coverage term
$+0.93$ \ci{+0.52}{+1.36}, both significant.

\begin{table}[!htbp]
\centering
\scriptsize
\setlength{\tabcolsep}{3pt}
\renewcommand{\ci}[2]{{[$#1$, $#2$]}}
\caption{\textbf{The science corpus under the frozen configuration.} QASC, all 926 validation questions over 7{,}671 single-sentence facts; Chain@5 asks for both annotated facts among the five selected. Paired differences with the score interval at $\alpha = 0.05$; $n_{10}/n_{01}$ is questions won by the first-named arm and the reverse; bold marks a significant difference. Upper table: the graph stage alone and KNIT, each against the pipeline's own Top-5. Lower table: what the reading stage adds to the graph stage's five; the control, which is the same call with the same instruction over the pipeline's own top ten; KNIT against that control. Single-term arms, five-pipeline means over Top-5: connection only $\mathbf{+1.75}$ \ci{+0.73}{+2.79}, coverage only $\mathbf{+0.93}$ \ci{+0.52}{+1.36}.}
\label{tab:q-qasc}
\resizebox{\ifdim\width>\linewidth\linewidth\else\width\fi}{!}{\begin{tabular}{lrrrlrrlr}
\toprule
Pipeline & cov@30 & Top-5 & graph stage & $\Delta$ over Top-5 [95\% CI] & $n_{10}/n_{01}$ & KNIT & $\Delta$ over Top-5 [95\% CI] & $n_{10}/n_{01}$ \\
\midrule
BM25 & 28.51 & 13.71 & 17.93 & $\mathbf{+4.21}$ \ci{+2.72}{+5.93} & 48/9 & 20.95 & $\mathbf{+7.24}$ \ci{+5.53}{+9.21} & 73/6 \\
Hybrid & 58.96 & 23.65 & 26.67 & $\mathbf{+3.02}$ \ci{+1.32}{+4.86} & 48/20 & 28.62 & $\mathbf{+4.97}$ \ci{+2.67}{+7.35} & 84/38 \\
MonoT5 & 63.61 & 27.11 & 30.24 & $\mathbf{+3.13}$ \ci{+1.09}{+5.26} & 62/33 & 32.83 & $\mathbf{+5.72}$ \ci{+3.13}{+8.39} & 104/51 \\
Dense & 68.03 & 31.75 & 33.48 & $+1.73$ \ci{-0.19}{+3.70} & 49/33 & 32.94 & $+1.19$ \ci{-1.37}{+3.77} & 78/67 \\
PropRAG & 64.90 & 27.97 & 29.37 & $+1.40$ \ci{-0.34}{+3.20} & 40/27 & 29.48 & $+1.51$ \ci{-1.02}{+4.07} & 78/64 \\
\midrule
mean, five & & & & $\mathbf{+2.70}$ \ci{+1.68}{+3.76} & & & $\mathbf{+4.13}$ \ci{+2.76}{+5.49} & \\
\bottomrule
\end{tabular}}
\\[5pt]
\resizebox{\ifdim\width>\linewidth\linewidth\else\width\fi}{!}{\begin{tabular}{llrl}
\toprule
Pipeline & \stk{KNIT over the}{graph stage alone} & control & \stk{KNIT over}{the control} \\
\midrule
BM25 & $\mathbf{+3.02}$ \ci{+1.66}{+4.59} & 19.44 & $+1.51$ \ci{+0.05}{+3.07} \\
Hybrid & $+1.94$ \ci{-0.11}{+4.05} & 28.40 & $+0.22$ \ci{-1.76}{+2.19} \\
MonoT5 & $\mathbf{+2.59}$ \ci{+0.30}{+4.94} & 31.43 & $+1.40$ \ci{-0.74}{+3.58} \\
Dense & $-0.54$ \ci{-2.88}{+1.79} & 33.15 & $-0.22$ \ci{-2.17}{+1.73} \\
PropRAG & $+0.11$ \ci{-2.26}{+2.48} & 32.61 & $\mathbf{-3.13}$ \ci{-5.26}{-1.09} \\
\midrule
mean, five & $\mathbf{+1.43}$ \ci{+0.22}{+2.61} & & $-0.04$ \ci{-1.02}{+0.93} \\
\bottomrule
\end{tabular}}
\end{table}

\begin{figure}[ht]
\centering
\includegraphics[width=\textwidth]{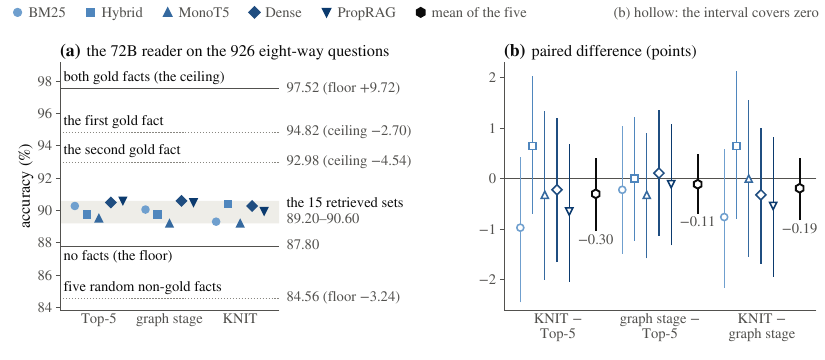}
\caption{\small\textbf{On QASC the reader's knowledge, not the selection, sets the accuracy.} (a) Accuracy of the 72B reader on all 926 eight-way questions with no facts (the floor), five random non-gold facts, one gold fact (the first or the second) and both (the ceiling), and under each of the fifteen retrieved five-fact sets (the Top-5, the graph stage and KNIT on five pipelines), drawn as levels without intervals inside the grey band they span. Each reference line prints its accuracy and, except the floor, its paired difference from the floor or the ceiling; all four differences exclude zero (95\% score interval). (b) Paired differences between the three retrieved sets on each pipeline, 95\% score intervals, the hexagon the mean of the five: none excludes zero. The reader answers each question with one letter under greedy decoding, and a reply that names no letter counts as wrong (at most $0.11\%$ of a cell); every arm uses the same prompt, which admits an empty list of facts, and the five random facts are drawn from the corpus excluding the two gold facts with one fixed seed.}
\label{fig:app-qasc-reader}
\end{figure}

\paragraph{What the connection term reads here.} The bridge diagnostic of Section~\ref{app:nonwiki-mechanism}, run
with the same instrument, puts this corpus on MuSiQue's side. At the frozen depth of 30 a question
has one gold pair among the 435 pairs of its pool, a prior of $0.23\%$. Its strongest bridge is that
pair $6.0\%$ of the time, a lift of $26.1$ over the prior, from $13.0$ on PropRAG to $67.6$ on BM25; the
same lift is $13.91$ on MuSiQue and $0.33$ on news. The mean within-question AUC of the edge weight
separating the gold pair from the rest is $0.692$ ($0.679$ to $0.726$ by pipeline), where on news it is
below $0.5$ on five of eight cells. Only questions whose two gold facts are both in the pool enter, as on
the other corpora: 2{,}630 of the 4{,}630 pipeline-question pairs, from 264 questions on BM25 to 630
on Dense. On the 220 questions for which every pipeline retains both facts the lift still runs from
$19.8$ (PropRAG) to $75.1$ (BM25), so the spread across pipelines is not a difference in which
questions are read.  With every title empty, its same-article rows are not defined on this
corpus and are not reported.

\paragraph{The shortlist does not repeat its Wikipedia advantage here.} Against the same call over the pipeline's own
top ten, KNIT does not differ significantly on four pipelines and is significantly behind on PropRAG, by $3.13$ points
\ci{-5.26}{-1.09}, at a five-pipeline
mean of $-0.04$ \ci{-1.02}{+0.93} (Table~\ref{tab:q-qasc}).

\paragraph{At the reader.} Figure~\ref{fig:app-qasc-reader} shows the 72B reader on all five pipelines,
three five-fact sets each. Its accuracy on the eight-way questions lies between $89.20$ and $90.60\%$
on every one of the fifteen sets, whose chain completion runs from $13.71$ to $33.48$: on this corpus
the reader's accuracy does not follow which of these fifteen sets it is given. KNIT minus the Top-5 is $-0.30$
\ci{-1.04}{+0.41} pooled and is not significant on any pipeline; neither stage's own step is. The
reader was given the five facts and the eight choices under a prompt frozen before any reader
ran.

\paragraph{The reader's floor and ceiling.} Why the fifteen sets sit so close together is answered by
four further runs of the same reader under the same prompt, with the reading of every outcome written
before they ran (Figure~\ref{fig:app-qasc-reader}a). With no facts at all the reader answers $87.80\%$ of the questions, the floor, and with both gold facts $97.52\%$, the ceiling; both gold facts add $9.72$ points to that floor and one gold fact alone $2.7$ to $4.5$ points less than both, while the five-fact sets hold both on $13.7$ to $33.5\%$ of questions and their three other facts cost accuracy, as the random sets show. The fifteen retrieved sets stand $1.4$ to $2.8$ points above the floor and $6.9$ to $8.3$ below the ceiling. Every accuracy above is measured against the $87.80$ floor.

\paragraph{Chain completion and the reader's answer on this corpus.} Where both gold facts are among the
Top-5 the reader answers $97.6$ to $99.2\%$ of the questions; where they are not, $86.5$ to $88.9\%$,
the no-facts floor (Table~\ref{tab:k-chain-worth}). Of the $73$ to $104$ chains KNIT
completes on each pipeline, the reader had already answered $88.1$ to $92.3\%$ under the Top-5, and it
answers $94.9$ to $98.8\%$ with both facts: $+0.3$ to $+1.1$ points over the corpus. KNIT also drops a
gold fact the Top-5 held on $6$ to $67$ questions, which costs up to $0.6$ points, and on the questions
whose chain status does not change its other passages cost $0.1$ to $1.4$ points, as the random-fact
sets of Figure~\ref{fig:app-qasc-reader}a would predict. That is where the chain-level gain is spent.

\section{The in-house pipelines}
\label{app:inhouse}

Every table in the body is read on the five pipelines every stage of which is published. Five
further pipelines were built here: four in-house retrieval configurations retrieving over the
released proposition index~\citep{xu-2026-evireform}, and one a reciprocal rank
fusion~\citep{cormack-2009-rrf} of PropRAG with the strongest of those four. Table~\ref{tab:d-ten} gives the frozen configuration's gain on each of the ten pipelines.

\paragraph{The five in-house pipelines.} \textbf{Graph-A, Graph-B, Graph-C} and \textbf{Graph-D} are the four
in-house configurations, ordered by their own bare Chain@5 on MuSiQue ($24.3$, $40.5$, $42.2$,
$42.3$); \textbf{Fusion} is the reciprocal rank fusion of PropRAG with Graph-D (bare $49.2$).
The graph stage's bridge matrix reads the index built here on all five, whatever index
the pipeline retrieved over, on MuSiQue as on the transfer corpora.

\begin{table}[htbp]
\centering
\scriptsize
\caption{The frozen configuration is significantly up on ten of the ten pipelines. ``Top-5'' names the pipeline's own top-5 of its own 30-wide pool; ``Graph stage'' replaces that Top-5
and changes nothing else; $\Delta$ is paired per question. Per-pipeline intervals are
Tango's score intervals, the Mean rows' are the question-level cluster bootstrap,
\textsc{sig} marks a significant contrast (MuSiQue, $n = 1{,}000$).}
\label{tab:d-ten}
\begin{tabular}{llrrrl}
\toprule
& Pipeline & Top-5 & Graph stage & $\Delta$ & 95\% CI \\
\midrule
\multirow{5}{*}{\rotatebox{90}{\scriptsize published}}
 & BM25    & 10.3 & 16.3 & $+6.00$ \textsc{sig} & [$+4.58$, $+7.71$] \\
 & Hybrid  & 20.7 & 29.1 & $+8.40$ \textsc{sig} & [$+6.64$, $+10.41$] \\
 & MonoT5  & 24.9 & 34.2 & $+9.30$ \textsc{sig} & [$+7.27$, $+11.52$] \\
 & Dense   & 38.2 & 45.7 & $+7.50$ \textsc{sig} & [$+5.56$, $+9.62$] \\
 & PropRAG & 53.9 & 57.3 & $+3.40$ \textsc{sig} & [$+1.35$, $+5.53$] \\
\midrule
\multirow{5}{*}{\rotatebox{90}{\scriptsize in-house}}
 & Graph-A & 24.3 & 35.5 & $+11.20$ \textsc{sig} & [$+9.04$, $+13.55$] \\
 & Graph-B & 40.5 & 45.0 & $+4.50$ \textsc{sig} & [$+2.36$, $+6.72$] \\
 & Graph-C & 42.2 & 44.7 & $+2.50$ \textsc{sig} & [$+0.97$, $+4.14$] \\
 & Graph-D & 42.3 & 48.2 & $+5.90$ \textsc{sig} & [$+3.83$, $+8.09$] \\
 & Fusion  & 49.2 & 51.5 & $+2.30$ \textsc{sig} & [$+0.40$, $+4.27$] \\
\midrule
 & Mean, published five & 29.60 & 36.52 & $+6.92$ \textsc{sig} & [$+5.86$, $+8.00$] \\
 & Mean, in-house five & 39.70 & 44.98 & $+5.28$ \textsc{sig} & [$+4.00$, $+6.58$] \\
 & Mean, all ten & 34.65 & 40.75 & $+6.10$ \textsc{sig} & [$+5.13$, $+7.08$] \\
\bottomrule
\end{tabular}
\end{table}

\paragraph{Where results depend on the ten-pipeline population.} Table~\ref{tab:matrix}, the reader-level contrasts and the tuning-budget comparison use the five published pipelines; results pooled over ten pipelines say so where they appear. The unreachable share of
Section~\ref{sec:limits} is 35.52\% of 10{,}000 pipeline--question pairs over ten pipelines.

\section{The instrument}
\label{app:instrument}

\paragraph{The resolution rule.} For a single cell the instrument is the exact two-sided McNemar
test with Tango's 95\% score interval for a difference of paired proportions~\citep{tango-1998-equivalence}. Tango's interval is the set of differences $\Delta$ that the score test does not reject, with $n_d = n_{10}+n_{01}$ random rather than fixed. Its endpoints are asymptotic, not exact, and are not confined to $\pm 100\,n_d/n$. Pooled
quantities are read instead under the question-level cluster bootstrap. A contrast is significant,
or resolved, when its interval excludes zero and, for a single cell, the exact test also gives $p < 0.05$.
Tango's interval excludes zero exactly when McNemar's uncorrected statistic $|n_{10}-n_{01}|/\sqrt{n_{10}+n_{01}}$ exceeds $1.96$. No discordant split with $n_d \le 5{,}000$ and $p < 0.05$ has an interval covering zero, so for a single cell the exact test decides. Over an exhaustive grid of 36{,}900 $(n, n_{10}, n_{01})$ cells, the interval excludes zero on 570 cells where $p \ge 0.05$. We also computed a rescaled Clopper--Pearson interval for single pairs; no significance call differs between it and Tango's.

\paragraph{Dependence between pipelines, and the absolute level.} \emph{The sign-flip test of the mean gain}, which Section~\ref{sec:transport} cites, keeps the dependence between pipelines. Its statistic is the mean over pipelines of each pipeline's mean per-question paired difference, the graph stage's Chain@5 minus the Top-5's on MuSiQue's $1{,}000$ questions. Its null draws one sign per question and applies it to every pipeline at once, so the dependence between pipelines that share a first stage is kept, and the $p$-value is the share of $2{,}000{,}000$ such draws whose statistic is at least the observed one; no draw reached it on any of the pipeline sets below, which bounds $p$ by $5\times10^{-7}$ throughout. Read the same way on the five published pipelines, KNIT's two-stage gain of $+10.60$ is also beyond every draw. \emph{The joint sign test}, under the same per-question null, asks instead whether every pipeline's mean gain is positive, and it fails on one pipeline set, the one Table~\ref{tab:matrix} is read on. At $2{,}000{,}000$ draws its values are $0.01153$ over ten pipelines and $0.03804$ over the six pipelines that took no part in choosing the earlier configuration (all but Dense, PropRAG, Graph-B and Graph-D); over the five published pipelines it is $0.055$, above $0.05$, and $0.130$ when those five are collapsed to their three independent sources. It discards magnitude, and at five pipelines its nominal floor is $0.031$. A count of significant pipelines is descriptive and not a test, since it treats correlated pipelines as separate evidence. The interval this paper reports for the ten-pipeline mean is the question-level cluster bootstrap, which comes out at
$[+5.13, +7.08]$ around $+6.10$ at the frozen configuration (Appendix~\ref{app:budget}).

\emph{The absolute Chain@5 differs from a published value of the same corpus}. This paper's
PropRAG bare chunk-exact Chain@5 is $53.90$ against $33.8$~\citep{lau-2026-catrag} at the same
metric, $k$ and question count, and our implementation's BM25 is at $10.30$ against that table's
$6.4$. Every contrast here is a within-pipeline paired delta, and no delta's validity depends on the absolute Chain@5, though its size depends on the headroom that level leaves and the level-reset finding is indexed on absolute Chain@5 itself (Section~\ref{sec:reversal} and Appendix~\ref{app:plugins}). The difference
is real and it tracks the pool: the same comparison reports PropRAG Recall@5 at $61.8$ where our
implementation has $78.33$, and BM25 alone spreads $11.9$ points across four published papers on this corpus~\citep{gutierrez-2025-hipporag2,wang-2025-proprag,xu-2026-evireform,lau-2026-catrag}.

\end{document}